%% file: p.tex
\documentclass[dvipsnames]{article}

\usepackage{sty/iclr2027/iclr2027_conference,times}
\iclrfinalcopy

\usepackage[utf8]{inputenc} 
\usepackage[T1]{fontenc}    
\usepackage{hyperref}       
\usepackage{url}            
\usepackage{booktabs}       
\usepackage{longtable}      
\usepackage{graphicx}       
\usepackage{amsfonts}       
\usepackage{nicefrac}       
\usepackage{microtype}      
\usepackage{xcolor}         

\usepackage{subfigure} 
\usepackage{multirow}
\usepackage{makecell}
\usepackage{algorithm}
\usepackage[noend]{algpseudocode}
\usepackage{seqsplit}
\usepackage{minibox}
\usepackage{booktabs}       
\usepackage{amsfonts}       
\usepackage{nicefrac}       
\usepackage{amssymb}
\usepackage{enumitem} 
\usepackage{wrapfig}

\usepackage{tikz}
\usetikzlibrary{shapes,backgrounds,arrows,fit,calc,patterns}

\usepackage{adjustbox}
\usepackage{arydshln}

\input{tools/cmds}
\input{tools/cmds_math}
\title{\PONIX{}: Pseudo-Task-Free Continual\\Adaptation of Vision-Language-Action Models}
\author{%
  Minseok Kim
  \\
  CSE
  \\
  POSTECH
  \\
  \texttt{minseokk@postech.ac.kr} \\
  \And
  Sangdon Park
  \\
  GSAI \& CSE
  \\
  POSTECH
  \\
  \texttt{sangdon@postech.ac.kr} 
}

\begin{document}

\maketitle
\begin{NoHyper}
\end{NoHyper}

\input{figures/tikz-common}

\input{abstract}
\input{intro}
\input{rel}
\input{prob}
\input{method}
\input{exp}
\input{conc}

\clearpage
\input{ack}

\bibliographystyle{sty/iclr2027/iclr2027_conference}
\bibliography{ref/benchmark,ref/robot_cl,ref/robot_other,ref/vla,ref/tfcl,ref/others}

\clearpage
\input{apdx}


\end{document}

%% file: tools/cmds.tex
\newcommand{\CodeComment}[1]{\texttt{\textcolor{red}{// #1}}}

\newcommand{\PONIX}{\textsf{PONIX}}

\usepackage{pifont}
\newcommand{\cmark}{{\color{ForestGreen}\ding{51}}} 
\newcommand{\xmark}{{\color{red}\ding{55}}} 

\newcommand{\para}[1]{\textbf{#1}}

%% file: tools/cmds_math.tex
\usepackage{amsmath} 
\usepackage{bm} 
\usepackage{bbm} 
\usepackage{amsthm}
\usepackage{mathtools}

\newcommand{\ep}{\varepsilon}
\renewcommand{\epsilon}{\ep}

\makeatletter
\@ifundefined{proposition}{%
    
}{}
\@ifundefined{definition}{%
}{}
\@ifundefined{lemma}{%
    
}{}
\@ifundefined{corollary}{%
    \newtheorem{corollary}{Corollary}
}{}
\@ifundefined{theorem}{%
    
}{}
\@ifundefined{corollary}{%
    
}{}
\@ifundefined{assumption}{%
    
}{}
\@ifundefined{problem}{%
    
}{}
\@ifundefined{problem*}{%
    \newtheorem*{problem*}{Problem}
}{}
\@ifundefined{claim}{%
    
}{}
\@ifundefined{example}{%
    
}{}
\@ifundefined{implication}{%
    
}{}
\@ifundefined{remark*}{%
    \newtheorem*{remark*}{Remark}
}{}
\makeatother

\newtheorem{innercustomgeneric}{\customgenericname}
\providecommand{\customgenericname}{}
\newcommand{\newcustomtheorem}[2]{%
  \newenvironment{#1}[1]
  {%
   \renewcommand\customgenericname{#2}%
   \renewcommand\theinnercustomgeneric{##1}%
   \innercustomgeneric
  }
  {\endinnercustomgeneric}
}
\newcustomtheorem{customclaim}{Claim}

\providecommand{\realnum}					{\mathbb{R}}

\def\d{\mathbf{d}}

\def\i{\mathbf{i}}
\def\i{\mathbf{j}}

\def\n{\mathbf{n}}

\def\p{\mathbf{p}}

\def\s{\mathbf{s}}

\def\x{\mathbf{x}}
\def\y{\mathbf{y}}

\def\Zs{\mathcal{{Z}}}

%% file: figures/tikz-common.tex
\usetikzlibrary{arrows.meta,calc,positioning,shapes.geometric,decorations.pathreplacing}
\definecolor{ptInk}{HTML}{263445}
\definecolor{ptMuted}{HTML}{647184}
\definecolor{ptLine}{HTML}{C6CED8}
\definecolor{ptPaper}{HTML}{F3F5F8}
\definecolor{ptBlue}{HTML}{2878B5}
\definecolor{ptOrange}{HTML}{C77824}
\definecolor{ptTeal}{HTML}{208577}
\definecolor{postechRed}{RGB}{166,25,85}
\definecolor{ptViolet}{HTML}{7951B0}
\definecolor{ptRose}{HTML}{B45379}
\tikzset{
  pt base/.style={font=\sffamily\fontsize{8}{10}\selectfont,text=ptInk,
    line width=.6pt,>=Latex, rounded corners=0pt},
  pt title/.style={font=\sffamily\bfseries\fontsize{9}{11}\selectfont,anchor=west},
  pt small/.style={font=\sffamily\fontsize{8}{9}\selectfont,text=ptMuted},
  pt box/.style={draw=ptLine,fill=white,rounded corners=3pt,align=center,inner sep=5pt},
  pt frozen/.style={pt box,fill=ptPaper},
  pt active/.style={pt box,draw=postechRed,fill=postechRed!8,line width=.9pt},
  pt arrow/.style={->,draw=ptInk,line width=.8pt},
  pt control/.style={->,draw=postechRed,dashed,line width=.8pt},
  pt panel/.style={draw=ptLine,fill=ptPaper!55,rounded corners=4pt},
  pt tag/.style={font=\sffamily\bfseries\fontsize{7}{8}\selectfont,inner sep=2pt},
  pt task point/.style={circle,inner sep=0pt,minimum size=3.5mm,
    text=white,font=\sffamily\fontsize{6}{6}\selectfont},
}
\ifdefined\pttaskpoint\else
  \DeclareRobustCommand{\pttaskpoint}[2]{%
    \raisebox{.5\fontcharht\font`X}{%
      \tikz[baseline=(point.center)]
        \node[pt task point,fill=#1] (point) {#2};%
    }%
  }
\fi
\providecommand{\ptbatch}[4]{%
  \begin{scope}[shift={(#1,#2)}]
    \draw[draw=#3!65,fill=#3!6,rounded corners=2pt] (0,0) rectangle (1.08,.58);
    \foreach \x in {.22,.54,.86} {
      \ifnum\pdfstrcmp{#4}{A}=0
        \node[circle,fill=#3,inner sep=0pt,minimum size=3.5mm,text=white,font=\sffamily\fontsize{6}{6}\selectfont] at (\x,.29) {A};
      \else\ifnum\pdfstrcmp{#4}{B}=0
        \node[rectangle,fill=#3,inner sep=0pt,minimum size=3.5mm,text=white,font=\sffamily\fontsize{6}{6}\selectfont] at (\x,.29) {B};
      \else\ifnum\pdfstrcmp{#4}{D}=0
        \node[diamond,fill=#3,inner sep=0pt,minimum size=4.4mm,text=white,font=\sffamily\fontsize{5}{5}\selectfont] at (\x,.29) {D};
      \else
        \node[regular polygon,regular polygon sides=3,fill=#3,inner sep=0pt,minimum size=4.8mm,text=white,font=\sffamily\fontsize{5}{5}\selectfont] at (\x,.28) {C};
      \fi\fi\fi
    }
  \end{scope}}
\providecommand{\ptmixed}[2]{%
  \begin{scope}[shift={(#1,#2)}]
    \draw[draw=ptLine,fill=white,rounded corners=2pt] (0,0) rectangle (1.08,.58);
    \node[circle,fill=ptBlue,inner sep=0pt,minimum size=3.5mm,text=white,font=\sffamily\fontsize{6}{6}\selectfont] at (.22,.29) {A};
    \node[rectangle,fill=ptOrange,inner sep=0pt,minimum size=3.5mm,text=white,font=\sffamily\fontsize{6}{6}\selectfont] at (.54,.29) {B};
    \node[regular polygon,regular polygon sides=3,fill=ptTeal,inner sep=0pt,minimum size=4.8mm,text=white,font=\sffamily\fontsize{5}{5}\selectfont] at (.86,.28) {C};
  \end{scope}}
\tikzset{pics/pt robot/.style args={#1}{code={
  \draw[draw=ptLine,fill=white,rounded corners=2pt] (-1.25,-.64) rectangle (1.25,.68);
  \draw[ptMuted] (-1.05,-.35)--(1.05,-.35);
  \draw[ptMuted,line width=2.4pt,line cap=round] (-.9,-.32)--(-.78,.13)--(-.33,.4)--(.12,.06);
  \foreach \p in {(-.78,.13),(-.33,.4)} \fill[ptInk] \p circle (.055);
  \draw[ptInk,line width=.9pt] (.02,.03)--(.02,-.13) (.22,.03)--(.22,-.13);
  \ifnum\pdfstrcmp{#1}{mug}=0
    \draw[ptBlue,fill=ptBlue!12] (.02,-.12) rectangle (.28,-.32);
    \draw[ptBlue] (.28,-.16) arc[start angle=90,end angle=-90,x radius=.08,y radius=.065];
    \draw[ptMuted] (.57,-.33) rectangle (1.03,.48);
    \draw[ptMuted] (.57,.05)--(1.03,.05);
    \draw[->,ptBlue] (.32,-.03) to[bend left=20] (.76,.17);
  \else
    \draw[fill=ptOrange!30,draw=ptOrange] (-.02,-.29) rectangle (.39,-.18);
    \draw[<->,ptOrange] (.46,-.17)--(.98,-.17);
    \draw[ptOrange!65] (.5,-.3)--(.7,-.3) (.8,-.29)--(.97,-.29);
  \fi
}}}

%% file: abstract.tex
\begin{abstract}
Vision-language-action (VLA) models must continually adapt to new tasks
while preserving previously learned capabilities.
Robotic demonstrations are typically collected in a task-directed manner,
grouping demonstrations of the same task, but maintaining globally
consistent task identities imposes an additional
coordination burden.
Motivated by this collection structure, we formulate
\emph{pseudo-task-free continual learning} (PTFCL), where the stream retains
within-batch task homogeneity and temporal persistence while task
identities and boundary signals are withheld.
We introduce \PONIX{} (Pseudo-task-free ONline Inferred eXperts), a simple, exemplar-free method that leverages pretrained VLA representations for variance-aware expert routing and batch homogeneity to guide expert expansion.
On LIBERO and Meta-World with GR00T, $\pi_0$, and SmolVLA, \PONIX{}
achieves competitive task-acquisition success and sustained performance under PTFCL
compared with oracle-task-ID adaptation.
\PONIX{} also achieves higher overall performance than reservoir experience
replay without retaining exemplars.
Under paraphrased task revisitation, \PONIX{} recognizes recurring tasks and
achieves higher overall performance than the baselines.
On a real robot, \PONIX{} learns and retains manipulation skills while
separating distinct tasks with identical instructions and recognizing
recurring tasks under unchanged or paraphrased instructions.
Project page: \url{https://bigmbigk.github.io/ponix}
\end{abstract}

%% file: intro.tex
\section{Introduction}
\label{sec:intro}


Vision-language-action (VLA) models show promising results in robotic
manipulation~\citep{openvla,pi0,groot}.
As new demonstrations arrive, these policies must acquire new behaviors
while retaining earlier capabilities.
Many continual robot learning methods rely on oracle task identities or
task-boundary signals. Supplying such task information requires globally
consistent task IDs across demonstration collections, imposing additional
coordination burdens.
Instruction annotation alone need not identify tasks: different wording can express
the same latent task, while identical wording can refer to distinct tasks
depending on the environment.

Typically, demonstrations are collected in a task-directed manner,
with repeated demonstrations of one task forming a task homogeneous collection.
Sampling within collections provides within-batch task homogeneity;
processing them consecutively provides temporal persistence.
We formulate \emph{pseudo-task-free continual learning} (PTFCL) around
this structure. The setting is pseudo-task-free because task identities and
boundary signals are withheld while the task structure is assumed.

\PONIX{} (Pseudo-task-free ONline Inferred eXperts) is a simple, exemplar-free method that routes inputs to experts using a pretrained VLA's multimodal representations and online statistics.
Variance-aware similarity selects an expert, while a unanimous expansion criterion exploits batch homogeneity to determine when to expand. PONIX requires neither task identities nor task-boundary signals.

We evaluate three VLAs in simulation and on a real robot.
\PONIX{} achieves acquisition and sustained performance competitive with
oracle-task-ID adaptation, outperforming reservoir replay without retaining exemplars.
Under paraphrased revisitation, \PONIX{} correctly reuses existing experts in all but
one case, where it allocates an additional expert.
Real-robot experiments show retention, task separation despite shared instructions,
and reuse across instruction variants.

Our contributions are threefold:
    (1) We formulate \textbf{pseudo-task-free continual learning},
    retaining within-batch task homogeneity and
    temporal persistence while withholding task identities and task-boundary signals.
    (2) We propose \textbf{\PONIX{}}, which routes and expands action-side
    adaptation experts using multimodal representations and online statistics,
    without retained exemplars under PTFCL.
    (3) We evaluate \PONIX{} across \textbf{three VLA architectures,
    simulation benchmarks, and real-world tasks}, studying acquisition,
    retention, expert reuse, routing sensitivity, and computational overhead.

%% file: rel.tex
\section{Related Work}\label{sec:rel}
\vspace{-1ex}

\paragraph{Continual robot learning.}
Continual learning (CL) balances plasticity to learn new tasks and stability to
retain previously acquired knowledge~\citep{ewc,si}.
LIBERO~\citep{libero} is a benchmark for lifelong robot manipulation.
Meta-World~\citep{metaworld} is a multi-task and meta-learning benchmark whose
manipulation tasks can also be sequenced for CL.
\emph{Parameter isolation and adaptation} limit interference through
adapters, skill decoders, or separate
experts~\citep{tail,iscil,sdp,dmpel,skillscrafter,orthoskillvla,clare}.
\emph{Skill sharing and policy expansion} reuse acquired skills or expand
policy capacity as new tasks
arrive~\citep{lotus,iscil,sdp,dmpel,skillscrafter,orthoskillvla,clare}.
\emph{Replay} mitigates forgetting by storing demonstrations, interactions,
or encoded representations~\citep{lotus,dmpel,mlr,forgetmenot,crlvla,lifelongrft}.

These methods rely on supplied task identities or boundary signals, requiring
consistent task identification across a stream of robotic
demonstrations.
\emph{Task identity} is an oracle-provided task label used for module
selection or replay organization~\citep{tail,sdp,mlr}.
Explicit subgoal identities also organize skill retrieval~\citep{iscil}.
\emph{Task boundaries} indicate task changes and guide adaptation,
expansion, or replay-buffer updates~\citep{tail,sdp,iscil,lotus,dmpel,mlr,skillscrafter,orthoskillvla,clare,forgetmenot,crlvla,lifelongrft}.
\emph{Exemplars} support demonstration or interaction
rehearsal~\citep{lotus,forgetmenot,crlvla,lifelongrft}, whereas
\citet{dmpel} and \citet{mlr} store encoded exemplars for
latent replay or routing distillation.
\citet{simplerecipeworks} study continual reinforcement without
explicit task information or retained exemplars, but use in-domain 
warm-up to obtain initial success.
\PONIX{} addresses continual imitation learning,
without supplied task information or retained exemplars.

\paragraph{Expert routing and continual adaptation.}
Conventional sparse mixture-of-experts (MoE) models optimize conditional
computation under offline, i.i.d.\ training, without explicitly addressing
retention under distribution shifts~\citep{sparsemoe,switch}.
Continual adaptation can combine learned adapter
routing with shift-triggered expansion~\citep{sema}, or consolidate
orthogonally initialized LoRA updates through merging~\citep{slao};
both approaches use task-boundary signals.
Theoretical work analyzes expert specialization in MoE-based CL~\citep{moecltheory}.
\PONIX{} routes and expands action-side LoRA experts without an additional router network.

\paragraph{Task-free continual learning.}
Task-free continual learning removes supplied task identity and task-boundary signals~\citep{tfcl}.
Parameter updates are regulated by uncertainty or estimated
parameter contribution~\citep{foovb,upgd}.
Exemplars are used to mitigate forgetting without task information~\citep{der,mir}.
Component expansion uses inferred assignments or distribution discrepancy
while retaining exemplars~\citep{cn-dpm,oddl}.
PTFCL assumes within-batch task homogeneity and temporal persistence,
motivated by task-directed demonstration collection.
Section~\ref{sec:problem} formalizes the setup.

%% file: prob.tex
\section{Pseudo-Task-Free Continual Learning}
\label{sec:problem}

\begin{figure}[h!]
  \centering
  \input{figures/pseudo-tfcl-d}
  \caption{\textbf{From demonstration collections to a pseudo-task-free stream.}
In typical robotic demonstration collection, data are grouped by intended task.
However, instructions do not uniquely determine task identity: collections $\mathcal C_1$ and $\mathcal C_2$ share task $A$ despite having different instructions, whereas $\mathcal C_3$ and $\mathcal C_4$ contain different tasks—$B$ and $C$, respectively—despite sharing the same instruction. Collection $\mathcal C_5$ revisits task $B$. \pttaskpoint{ptBlue}{A}, \pttaskpoint{ptOrange}{B}, and \pttaskpoint{ptTeal}{C} represent individual data points from tasks $A$, $B$, and $C$, respectively, and each small enclosing box represents a mini-batch. The learner receives only task-homogeneous mini-batches, without access to task or collection identities or boundary signals. Collection indices, task labels, and relationship annotations are included solely for illustration.}
  \label{fig:ptfcl}
\end{figure}
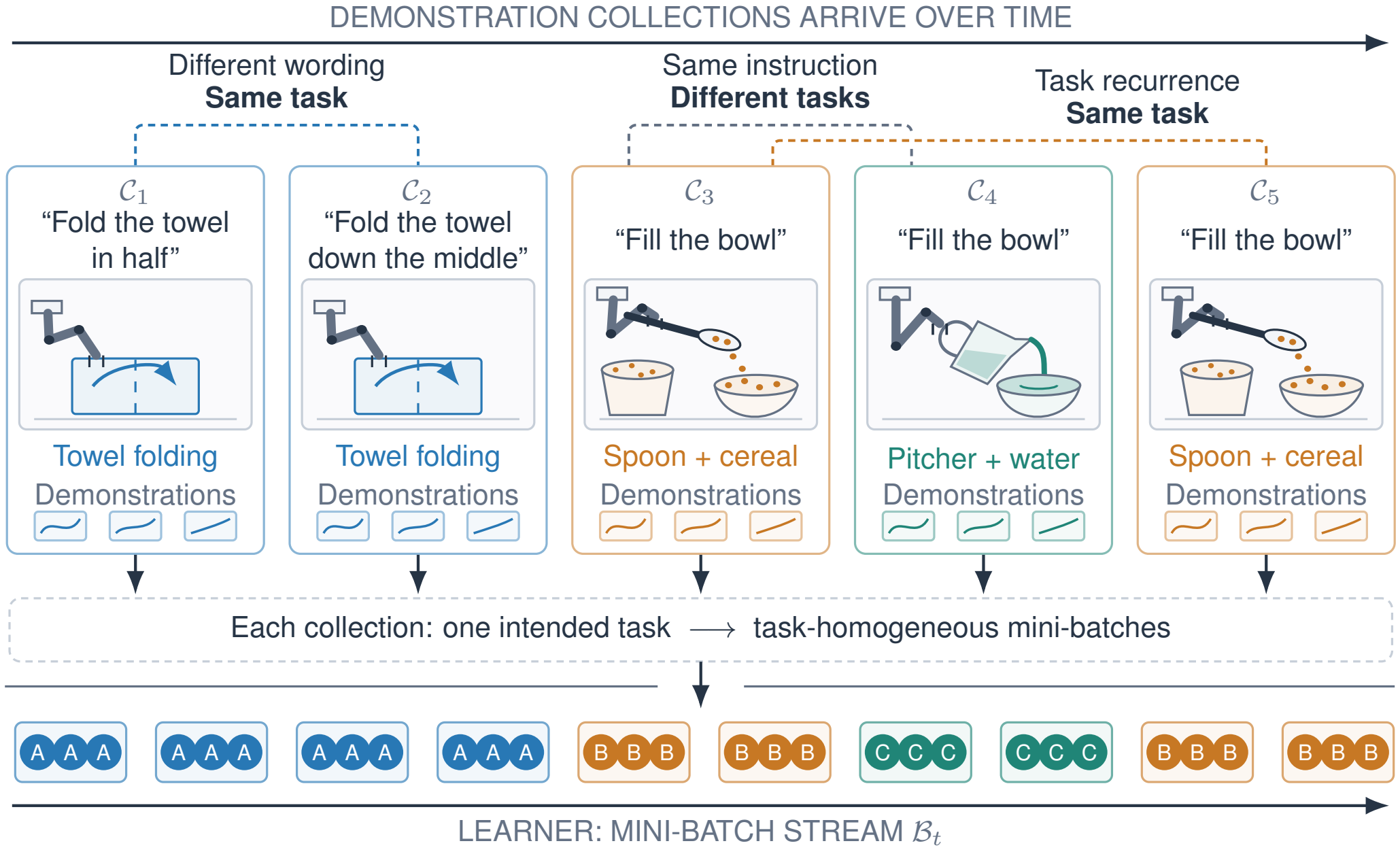

\subsection{Motivation}

\paragraph{Task ID management.}
Many existing continual robot learning methods rely on task information,
placing a burden on the data provider to maintain consistent task IDs
throughout a stream of independently acquired robotic demonstrations.
Establishing task identity from demonstrations requires interpreting
multimodal information, including language instructions and visual
observations, over the demonstration trajectory.
Existing robot annotation methods generate language descriptions and
temporally grounded annotations \citep{roboannotatorx, nils}.
However, language instructions alone do not uniquely identify tasks:
different instructions may describe the same task, while identical
instructions may refer to distinct tasks depending on the environmental
context (Figure~\ref{fig:ptfcl}).
Maintaining consistent IDs therefore requires semantic comparison across
demonstrations under a common criterion for task equivalence.
The differing task definitions adopted by existing robotic datasets
\citep{droid} suggest that enforcing \mbox{such a criterion would require
additional coordination.}

\paragraph{Task-homogeneous collections.}
An operator typically records repeated demonstrations of an intended
task, forming a collection of trajectories.
In crowdsourcing, individual contributors similarly record
repeated demonstrations of an intended task in their respective environments.
This collection process makes it natural to assume task homogeneity:
each collection contains demonstrations of one latent task.
Mini-batches sampled within a collection therefore inherit task homogeneity,
although their observations and execution stages may differ.
Maintaining this within-collection consistency does not require the
additional coordination needed to assign globally consistent task IDs.

\subsection{Formulation}

\paragraph{Assumptions.}
Motivated by this collection structure, we define PTFCL as
continual imitation learning from a stream of mini-batches
under two structural assumptions.
\emph{Within-batch task homogeneity} requires all examples in each
mini-batch to originate from the same latent task.
\emph{Temporal persistence} reflects the temporal continuity
also considered by \citet{tfcl}. In our setting, each demonstration
collection supplies multiple consecutive mini-batches before
the stream advances to the next collection.
These assumptions constrain the stream without providing
explicit task supervision.

\paragraph{Demonstration stream.}
We model each task $\mathcal{T}$ as a finite-horizon MDP
$\mathcal{M}_{\mathcal{T}}
=(\mathcal{S},\mathcal{A},k, r_{\mathcal{T}},
\rho_{\mathcal{T}}^0,H)$,
where $\mathcal{S}$ and $\mathcal{A}$ are shared state and action
spaces, $k$ is the transition kernel,
$r_{\mathcal{T}}$ is the reward function,
$\rho_{\mathcal{T}}^0$ is the initial-state distribution,
and $H$ is the horizon.
Each state includes the textual instruction.
Task identity depends on the underlying environment and objective;
instructions need not uniquely identify it.

Task-homogeneous demonstration collections
$\{\mathcal{C}_i\}_{i\geq1}$ arrive sequentially.
Each collection $\mathcal{C}_i$ is associated with a latent task
$\mathcal{T}_i\sim p_i(\mathcal{T})$.
The task distribution $p_i$ may shift over time.
Tasks may recur: $\mathcal{T}_i=\mathcal{T}_k$ is permitted
for $i\neq k$.
A collection boundary need not indicate a task change.

Each collection contains $N_i$ demonstration trajectories,
$\mathcal{C}_i=\{\bm{\tau}_i^n\}_{n=1}^{N_i}$.
A trajectory $\bm{\tau}=((s^h,a^h))_{h=1}^{H_{\bm{\tau}}}$
has length $H_{\bm{\tau}}\leq H$.
We model $\bm{\tau}_i^n\sim q_{\mathcal{T}_i}$,
where $q_{\mathcal{T}}$ denotes the distribution of demonstration
trajectories for task $\mathcal{T}$.
Demonstrations within a collection may vary in their initial
configurations and execution while sharing the same task.

The stream contains $L_i$ consecutive mini-batches of size $B$
from each collection $\mathcal{C}_i$, followed by batches from
$\mathcal{C}_{i+1}$.
Batches follow a fixed sampling distribution
$\mathcal{B}_{i,b}\sim P(\cdot\mid\mathcal{C}_i)$
for $b=1,\ldots,L_i$.
Each batch contains training examples extracted from trajectories
in $\mathcal{C}_i$, ensuring within-batch task homogeneity.
The durations $L_i$ may vary across collections and satisfy
$L_i\geq L_{\min}$, where $L_{\min}\geq2$ is an integer
specifying the minimum number of consecutive batches per collection.
We index the resulting stream globally as
$\mathcal{B}_t=\mathcal{B}_{i,b}$,
where $t=\sum_{k=1}^{i-1}L_k+b$.

\paragraph{Learner interface and objective.}
At step $t$, the learner receives the mini-batch
$\mathcal{B}_t$, containing policy inputs and their corresponding
demonstrated actions.
It is not supplied with the task identity $\mathcal{T}_i$,
collection identity $i$, collection-local batch index $b$,
or collection duration $L_i$.
The durations are determined by the data source.
Neither task-boundary nor collection-boundary indicators are
provided, and the number of distinct tasks is unknown.
Language instructions remain part of the policy inputs,
but are not assumed to provide globally consistent task identities.
The objective is to train a policy that learns incoming tasks
\mbox{while retaining performance on previously encountered tasks.}

%% file: figures/pseudo-tfcl-d.tex
\begin{tikzpicture}[pt base]
  \tikzset{
    pics/folding/.style={code={
      \draw[ptLine] (-.88,-.53)--(.88,-.53);
      \draw[ptBlue,fill=ptBlue!9,rounded corners=1pt]
        (-.55,-.48) rectangle (.55,.06);
      \draw[ptBlue,dashed] (0,-.48)--(0,.06);
      \draw[->,ptBlue,line width=.9pt] (-.37,-.21)
        to[bend left=55] (.36,-.21);
      \draw[ptMuted,fill=ptPaper] (-.9,.5) rectangle (-.64,.62);
      \draw[ptMuted,line width=2.5pt,line cap=round,line join=round]
        (-.76,.5)--(-.75,.24)--(-.49,.34)--(-.34,.09);
      \fill[ptInk] (-.75,.24) circle (.045);
      \fill[ptInk] (-.49,.34) circle (.045);
      \draw[ptInk] (-.4,.09)--(-.4,-.025) (-.28,.09)--(-.28,-.025);
    }},
    pics/cereal/.style args={#1}{code={
      \draw[ptLine] (-.88,-.53)--(.88,-.53);
      \begin{scope}[xshift=#1 cm]
        \draw[ptMuted,fill=ptOrange!8] (-.86,-.05)--(-.79,-.49)--(-.31,-.49)--(-.24,-.05);
        \draw[ptMuted,fill=ptOrange!12] (-.55,-.05) ellipse (.31 and .09);
        \foreach \x/\y in {-.74/-.05,-.6/-.01,-.42/-.07,-.52/-.1}
          \fill[ptOrange] (\x,\y) circle (.025);
      \end{scope}
      \draw[ptMuted,fill=ptPaper] (-.9,.63) rectangle (-.64,.75);
      \draw[ptMuted,line width=2.5pt,line cap=round,line join=round]
        (-.76,.63)--(-.78,.3)--(-.51,.55)--(-.4,.47);
      \fill[ptInk] (-.78,.3) circle (.045);
      \fill[ptInk] (-.51,.55) circle (.045);
      \draw[ptInk,line width=2pt,line cap=round] (-.64,.48)--(.05,.27);
      \draw[ptInk,line width=.7pt]
        (-.46,.48)--(-.46,.37) (-.34,.45)--(-.34,.34);
      \draw[ptInk,fill=ptPaper,rotate around={-18:(.16,.24)}]
        (.16,.24) ellipse (.19 and .085);
      \foreach \x/\y in {.13/.25,.23/.22,.28/.08,.36/-.04}
        \fill[ptOrange] (\x,\y) circle (.03);
      \draw[ptMuted,fill=ptOrange!6] (.12,-.2)
        .. controls (.18,-.61) and (.75,-.61) .. (.84,-.2);
      \draw[ptMuted,fill=ptOrange!12] (.48,-.2) ellipse (.36 and .1);
      \foreach \x/\y in {.24/-.2,.38/-.16,.51/-.22,.66/-.19}
        \fill[ptOrange] (\x,\y) circle (.03);
    }},
    pics/pitcher/.style={code={
      \draw[ptLine] (-.88,-.53)--(.88,-.53);
      \draw[ptMuted,fill=ptPaper] (-.9,.63) rectangle (-.64,.75);
      \draw[ptMuted,line width=2.5pt,line cap=round,line join=round]
        (-.76,.63)--(-.76,.18)--(-.5,.51)--(-.38,.4);
      \fill[ptInk] (-.76,.18) circle (.045);
      \fill[ptInk] (-.5,.51) circle (.045);
      \begin{scope}[shift={(0,.13)},scale=.78,rotate=-28]
        \draw[ptMuted,line width=.9pt] (-.23,.17)
          .. controls (-.62,.35) and (-.64,-.29) .. (-.22,-.19);
        \draw[ptMuted,fill=ptTeal!8] (-.23,.3)--(.24,.3)--(.4,.38)
          --(.3,.08)--(.23,-.34)--(-.23,-.34)--cycle;
        \path[fill=ptTeal!30] (-.19,-.08)--(.25,.08)--(.2,-.29)--(-.19,-.29)--cycle;
      \end{scope}
      \draw[ptInk,line width=.7pt]
        (-.44,.4)--(-.44,.29) (-.32,.4)--(-.32,.29);
      \draw[ptTeal,line width=1.5pt,line cap=round] (.414,.245)
        .. controls (.55,.16) and (.52,.02) .. (.53,-.13);
      \draw[ptMuted,fill=ptTeal!6] (.12,-.2)
        .. controls (.18,-.61) and (.75,-.61) .. (.84,-.2);
      \draw[ptMuted,fill=ptTeal!25] (.48,-.2) ellipse (.36 and .1);
      \draw[ptTeal] (.32,-.2) arc[start angle=180,end angle=360,x radius=.16,y radius=.035];
    }}
  }
  \draw[pt arrow] (.15,8.85)--(13.55,8.85);
  \node[pt small,anchor=south] at (6.85,8.87)
    {DEMONSTRATION COLLECTIONS ARRIVE OVER TIME};
  \draw[ptBlue,line width=.75pt,rounded corners=2pt,dash pattern=on 2pt off 1.5pt]
    (1.35,7.65)--(1.35,8.05)--(4.1,8.05)--(4.1,7.65);
  \node[pt small,align=center,anchor=south,text=ptInk] at (2.725,8.09)
    {Different wording\\\textbf{Same task}};
  \draw[ptMuted,line width=.75pt,rounded corners=2pt,dash pattern=on 2pt off 1.5pt]
    (6.15,7.65)--(6.15,8.05)--(8.9,8.05)--(8.9,7.65);
  \node[pt small,align=center,anchor=south,text=ptInk] at (7.525,8.09)
    {Same instruction\\\textbf{Different tasks}};
  \draw[ptOrange,line width=.75pt,rounded corners=2pt,dash pattern=on 2pt off 1.5pt,
    preaction={draw=white,line width=3pt,solid}]
    (7.55,7.65)--(7.55,7.9)--(12.35,7.9)--(12.35,7.65);
  \node[pt small,align=center,anchor=south,text=ptInk] at (11.1,7.94)
    {Task recurrence\\\textbf{Same task}};
  \foreach \x/\i/\col in {1.35/1/ptBlue,4.1/2/ptBlue,6.85/3/ptOrange,9.6/4/ptTeal,12.35/5/ptOrange} {
    \draw[pt box,draw=\col!55] (\x-1.25,3.88) rectangle (\x+1.25,7.65);
    \node[pt small] at (\x,7.4) {$\mathcal C_{\i}$};
    \draw[ptLine,fill=ptPaper!45,rounded corners=2pt]
      (\x-1.13,5.09) rectangle (\x+1.13,6.55);
    \node[pt small] at (\x,4.46) {Demonstrations};
    \foreach \d/\n in {-.73/1,0/2,.73/3} {
      \draw[draw=\col!45,fill=\col!5,rounded corners=1pt]
        (\x+\d-.25,4.01) rectangle (\x+\d+.25,4.29);
      \draw[\col,line width=.65pt] (\x+\d-.19,4.08)
        .. controls (\x+\d-.1,{4.32-.07*\n}) and (\x+\d+.08,{3.95+.07*\n})
        .. (\x+\d+.19,4.22);
    }
    \draw[pt arrow] (\x,3.87)--(\x,3.48);
  }
  \node[align=center] at (1.35,6.94) {``Fold the towel\\in half''};
  \foreach \x in {6.85,9.6,12.35}
    \node[align=center] at (\x,6.94) {``Fill the bowl''};
  \node[align=center] at (4.1,6.94) {``Fold the towel\\down the middle''};
  \pic[xscale=1.12] at (1.35,5.72) {folding};
  \pic[xscale=1.12] at (4.1,5.72) {folding};
  \pic[xscale=1.12] at (6.85,5.72) {cereal=0};
  \pic[xscale=1.12] at (9.6,5.72) {pitcher};
  \pic[xscale=1.12] at (12.35,5.72) {cereal=.12};
  \foreach \x/\label/\col in {
    1.35/{Towel folding}/ptBlue,4.1/{Towel folding}/ptBlue,
    6.85/{Spoon + cereal}/ptOrange,9.6/{Pitcher + water}/ptTeal,
    12.35/{Spoon + cereal}/ptOrange}
    \node[pt small,text=\col] at (\x,4.81) {\label};
  \begin{scope}[yshift=.36cm]
  \node[pt box,fill=white,dash pattern=on 2pt off 1.5pt,
    minimum width=13.45cm,minimum height=.58cm] at (6.85,2.78)
    {Each collection: one intended task $\;\longrightarrow\;$ task-homogeneous mini-batches};
  \draw[ptMuted,solid] (.08,2.23)--(6.43,2.23) (7.27,2.23)--(13.6,2.23);
  \draw[pt arrow] (6.85,2.47)--(6.85,2.01);
  \foreach \i/\col/\task in {0/ptBlue/A,1/ptBlue/A,2/ptBlue/A,3/ptBlue/A,4/ptOrange/B,5/ptOrange/B,6/ptTeal/C,7/ptTeal/C,8/ptOrange/B,9/ptOrange/B} {
    \begin{scope}[shift={({.18+1.37*\i},1.3)}]
      \draw[draw=\col!65,fill=\col!6,rounded corners=2pt]
        (0,0) rectangle (1.08,.58);
      \foreach \x in {.22,.54,.86}
        \node[pt task point,fill=\col]
          at (\x,.29) {\task};
    \end{scope}
  }
  \draw[pt arrow] (.15,1.07)--(13.55,1.07);
  \node[pt small,anchor=north,inner ysep=0pt] (ptlearner) at (6.85,.94)
    {LEARNER: MINI-BATCH STREAM $\mathcal B_t$};
  \end{scope}
  \pgfresetboundingbox
  \path[use as bounding box] (0,0 |- ptlearner.south) rectangle (13.7,9.25);
\end{tikzpicture}

%% file: method.tex
\section{\PONIX{}: Pseudo-task-free ONline Inferred eXperts}
\label{sec:method}

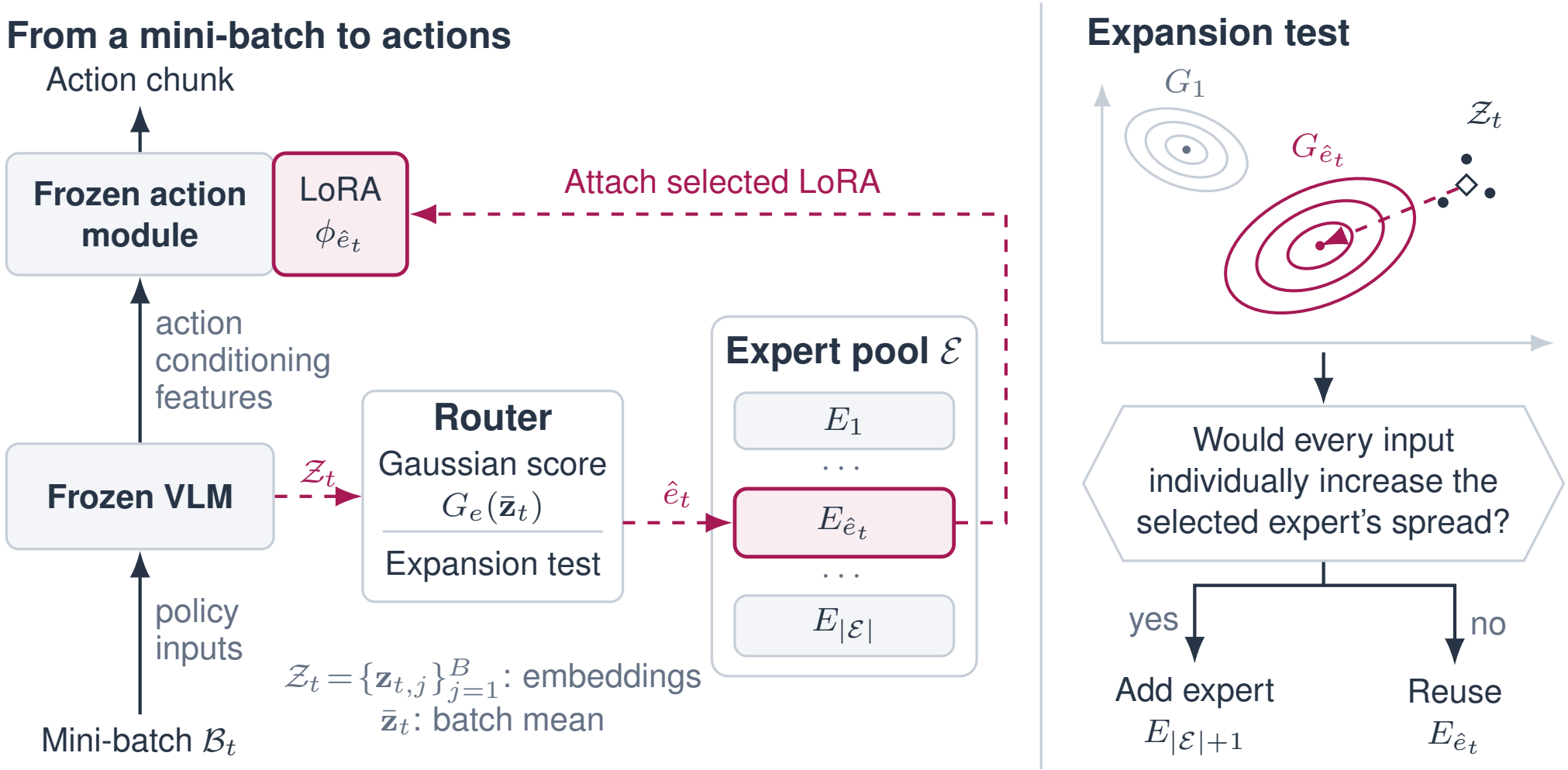
\begin{figure}[h!]
  \centering
  \input{figures/ponix-e}
  \caption{\textbf{\PONIX{} overview.}
The left panel shows how an incoming mini-batch is routed. 
The right panel illustrates the spread-based decision to add
an expert or reuse the selected one. Gaussian contours depict routing
scores; they are not expansion thresholds.}
  \label{fig:ponix-overview}
\end{figure}

\PONIX{} is
an exemplar-free pseudo-task-free continual-learning method that uses 
the pretrained VLA's representations to route inputs among a growing pool of \emph{adaptation experts}. 
We consider VLA models comprising a pretrained vision-language model (VLM) backbone and an action module.
Each adaptation expert has its own
action-side LoRA parameters and routing statistics.
Routing and expansion require
neither oracle task identities nor task-boundary signals.
The learner must determine how to reuse and extend its
adaptation experts from incoming mini-batches while
preserving performance on previously encountered tasks.
\mbox{Algorithm~\ref{alg:ponix-func} and Figure~\ref{fig:ponix-overview} outline the online training of \PONIX{}.}

\begin{algorithm}[H]
    \caption{Online Training of \PONIX{}}
    \label{alg:ponix-func}
    \small
    \begin{algorithmic}[1]
        \Require Pretrained VLA; LoRA configuration;
        fixed mini-batch size $B$; scatter prior $\lambda>0$
        \Require Incoming mini-batch
            $\mathcal{B}_t=\{(\mathbf{x}_{t,j},\mathbf{a}_{t,j})\}_{j=1}^{B}$,
            where $\mathbf{x}_{t,j}$ denotes the policy inputs and
            $\mathbf{a}_{t,j}$ the corresponding demonstrated action chunk
        \Statex \textbf{Adaptation expert:}
            $E_e=(\boldsymbol{\mu}_e,\mathbf{S}_e,n_e,\phi_e)\in\mathcal{E}$,
            where $\boldsymbol{\mu}_e$ is the centroid,
            $\mathbf{S}_e$ is the accumulated coordinate-wise scatter
            including the initialization prior $\lambda$,
            $n_e$ counts assigned input presentations,
            and $\phi_e$ denotes the action-side LoRA parameters.
        \State Freeze pretrained parameters; initialize an empty expert pool $\mathcal{E}\gets\varnothing$
        \For{$t=1,2,\ldots$}
            \State Receive $\mathcal{B}_t$ without task or collection identities or boundary signals
            \State \CodeComment{Compute routing embeddings and batch scatter}
            \State $(\{\mathbf{z}_{t,j}\}_{j=1}^{B},\mathbf{Q}_t)\gets
                \Call{Encode}{\{\mathbf{x}_{t,j}\}_{j=1}^{B}}$
                \Comment{Embeddings and scatter}
            \If{$\mathcal{E}=\varnothing$}
                \State \CodeComment{If the expert pool is empty, initialize a new expert}
                \State $(\mathcal{E}, \hat{e}_t)\gets\Call{InitializeANewExpert}{\mathcal{E},\lambda}$
                    \Comment{Eq.~\eqref{eq:ponix-initialization}}
            \Else
                \State \CodeComment{Select the most compatible expert from the existing pool}
                \State $\hat{e}_t\gets\Call{SelectExpert}{\mathcal{E}, \bar{\mathbf{z}}_t}$
                    \Comment{Eq.~\eqref{eq:ponix-routing}}
                \State \CodeComment{Spread-based expansion test}
                \State $\rho_{\hat{e}_t}\gets\Call{Spread}{\mathbf{S}_{\hat{e}_t},n_{\hat{e}_t}}$
                    \Comment{Eq.~\eqref{eq:ponix-spread}}
                \For{$j=1,\ldots,B$} \Comment{Use the same pre-batch statistics}
                    \State $\rho_{\hat{e}_t}^{+}(\mathbf{z}_{t,j})\gets
                        \Call{ProspectiveSpread}{\mathbf{z}_{t,j},\boldsymbol{\mu}_{\hat{e}_t},\mathbf{S}_{\hat{e}_t},n_{\hat{e}_t}}$
                        \Comment{Eq.~\eqref{eq:ponix-prospective-spread}}
                \EndFor
                \If{$\rho_{\hat{e}_t}^{+}(\mathbf{z}_{t,j})>\rho_{\hat{e}_t}$ for all $j\in\{1,\ldots,B\}$}
                    \State \CodeComment{If all inputs would increase the spread of the selected expert, add a new expert and select it}
                    \State $(\mathcal{E}, \hat{e}_t)\gets\Call{InitializeANewExpert}{\mathcal{E},\lambda}$
                    \Comment{Eq.~\eqref{eq:ponix-initialization}}
                \EndIf
            \EndIf
            \State \CodeComment{Update the selected expert's statistics}
            \State $E_{\hat{e}_t}\gets\Call{UpdateStats}{E_{\hat{e}_t},\bar{\mathbf{z}}_t,\mathbf{Q}_t,B}$
                \Comment{Eq.~\eqref{eq:ponix-update}}
            \State \CodeComment{Update the selected expert's LoRA parameters from the loss on $\mathcal{B}_t$}
            \State $\phi_{\hat{e}_t}\gets\Call{UpdateLoRAParameters}{\mathcal{B}_t,\phi_{\hat{e}_t}}$
        \EndFor
    \end{algorithmic}
\end{algorithm}

\subsection{Gaussian-Kernel Expert Routing}
\label{sec:ponix-routing}

Expert routing should account for both proximity to an expert and the
variability of its assigned inputs.
Euclidean distance alone ignores this variability.
We therefore use a Gaussian kernel that incorporates the coordinate-wise
variance of multimodal routing embeddings assigned to each expert.

At step $t$, the learner receives a mini-batch
$\mathcal{B}_t=\{(\mathbf{x}_{t,j},\mathbf{a}_{t,j})\}_{j=1}^{B}$
under the setting in Section~\ref{sec:problem},
where $\mathbf{x}_{t,j}$ denotes the policy inputs and
$\mathbf{a}_{t,j}$ the corresponding demonstrated action chunk.
For each input $\mathbf{x}_{t,j}$, we take hidden states from a chosen layer,
average valid tokens within each selected modality,
and $\ell_2$-normalize each modality vector before concatenation.
This produces a \emph{routing embedding}
$\mathbf{z}_{t,j}\in\mathbb{R}^{D}$.
The \emph{batch routing embedding} is
$\bar{\mathbf{z}}_t=B^{-1}\sum_{j=1}^{B}\mathbf{z}_{t,j}$.
The VLM pass used for action conditioning also provides the hidden
states for routing, so extracting routing embeddings requires no additional
VLM forward pass.

We maintain an expert pool as a set $\mathcal{E}$, with experts
indexed by $e=1,\ldots,|\mathcal{E}|$.
Each adaptation expert is defined by
$E_e=(\boldsymbol{\mu}_e,\mathbf{S}_e,n_e,\phi_e)$,
where $\boldsymbol{\mu}_e\in\realnum^D$ denotes the expert centroid,
$\mathbf{S}_e\in\realnum^D$ is the accumulated coordinate-wise scatter
including an initialization prior $\lambda$, $n_e$ counts assigned
inputs, and $\phi_e$ denotes the action-side LoRA parameters.
The \emph{expert variance} is derived as
$\mathbf{v}_e=\mathbf{S}_e/n_e$.
We score the compatibility of the batch routing embedding with
each of the $|\mathcal{E}|$ existing experts using a Gaussian-kernel,
and select the expert $\hat{e}_t$ with the highest score:
\begin{equation}
    G_e(\bar{\mathbf{z}}_t)
    =
    \exp\!\left(
        -\frac{1}{2D}\sum_{d=1}^{D}
        \frac{(\bar{z}_{t,d}-\mu_{e,d})^2}{v_{e,d}}
    \right),
    \qquad
    \hat{e}_t
    =
    \operatorname*{arg\,max}_{1\leq e\leq|\mathcal{E}|}
    G_e(\bar{\mathbf{z}}_t).
    \label{eq:ponix-routing}
\end{equation}

After routing and the expansion decision described in
Section~\ref{sec:ponix-expansion}, the selected
expert's statistics are updated using the moment-merging formula
of \citet{chan1982}.
Define the batch scatter as
$\mathbf{Q}_t=\sum_{j=1}^{B}
(\mathbf{z}_{t,j}-\bar{\mathbf{z}}_t)^{\odot 2}$,
where $\odot 2$ denotes element-wise squaring.
To distinguish the statistics before and after processing
$\mathcal{B}_t$, we use superscripts $(t)$ and $(t+1)$,
respectively. Elsewhere, the time index is omitted for clarity.
For the selected expert $e=\hat{e}_t$, with
$\boldsymbol{\delta}_t=\bar{\mathbf{z}}_t-\boldsymbol{\mu}_e^{(t)}$,
the updates are
\begin{equation}
        n_e^{(t+1)} = n_e^{(t)}+B,\quad
        \boldsymbol{\mu}_e^{(t+1)} = \boldsymbol{\mu}_e^{(t)} +\frac{B}{n_e^{(t+1)}}\boldsymbol{\delta}_t,\quad
        \mathbf{S}_e^{(t+1)} = \mathbf{S}_e^{(t)}+\mathbf{Q}_t+\frac{n_e^{(t)}B}{n_e^{(t+1)}}\boldsymbol{\delta}_t^{\odot 2}.
    \label{eq:ponix-update}
\end{equation}
The statistics of all unselected experts remain unchanged.
Counts include repeated input presentations during optimization. 
Expert routing and statistics updates require only the
accumulated statistics and the current mini-batch.
\PONIX{} maintains no replay buffer of demonstrations or
embeddings from previous collections, enabling exemplar-free
continual adaptation.

\subsection{Spread-Based Expert Expansion}
\label{sec:ponix-expansion}
Because Gaussian-kernel routing always selects an existing expert, even when
none represents the incoming batch well, the learner must decide online when
to create a new one.
\PONIX{} bases this decision on whether each input in the batch would
individually increase the selected expert's spread, without a separate
novelty threshold.

For this test, we summarize the expert variance $\mathbf{v}_e$ by the
\emph{expert spread}, defined as its root-mean-square standard deviation:
\begin{equation}
    \rho_e
    =\sqrt{\frac{1}{D}\sum_{d=1}^{D}v_{e,d}}
    =\sqrt{\frac{\|\mathbf{S}_e\|_1}{Dn_e}}.
    \label{eq:ponix-spread}
\end{equation}
Using Welford's single-input update~\citep{welford}, the
\emph{prospective spread} of an expert $e$ after hypothetically
incorporating an input embedding $\mathbf{z}$ is
\begin{equation}
    \rho_e^{+}(\mathbf{z})
    =
    \sqrt{
        \frac{
            \|\mathbf{S}_e\|_1
            +\frac{n_e}{n_e+1}
             \|\mathbf{z}-\boldsymbol{\mu}_e\|_2^2
        }{D(n_e+1)}
    }.
    \label{eq:ponix-prospective-spread}
\end{equation}
Equivalently, expansion requires every example in the task-homogeneous batch to lie outside the selected expert's effective radius. A few outliers therefore cannot trigger a new expert.
The test may also create a new expert for a task when the current batch differs substantially from earlier batches of that task.
The radius is determined by the expert's statistics, without a separate novelty threshold.

On expansion, we initialize the new expert $E_{|\mathcal{E}|+1}$
with zero count and centroid and a \emph{scatter prior} $\lambda$:
\begin{equation}
    n_{|\mathcal{E}|+1} = 0,\qquad
    \boldsymbol{\mu}_{|\mathcal{E}|+1} = \mathbf{0},\qquad
    \mathbf{S}_{|\mathcal{E}|+1} = \lambda\mathbf{1}.
    \label{eq:ponix-initialization}
\end{equation}
The current mini-batch is then incorporated using
Eq.~\eqref{eq:ponix-update}.
We then add the new expert to the pool,
$\mathcal{E}\leftarrow\mathcal{E}\cup\{E_{|\mathcal{E}|+1}\}$,
increasing its size by one.
The first mini-batch initializes the empty pool in the same
way. The prior's contribution to each variance
coordinate decays as $\lambda/n_e$.

\subsection{Expert Adaptation and Inference}
\label{sec:ponix-adaptation}

Here we describe the forward computation and parameter updates for the selected adaptation expert.

Each adaptation expert uses separate LoRA~\citep{lora} parameters,
adapting each action-side weight matrix as
$W_e=W_0+\frac{\alpha}{r}\mathbf{B}_e\mathbf{A}_e$,
where $W_0$ is frozen, $r$ is the adapter rank, and $\alpha$
controls scaling.
New experts receive freshly initialized adapters.
After routing and any expansion, we update only the selected
expert's LoRA parameters $\phi_{\hat{e}_t}$ using the base policy's
objective on the current mini-batch.
All pretrained parameters and the LoRA parameters of
unselected experts remain fixed.

At inference, \PONIX{} applies the same Gaussian-kernel
routing rule to select an existing expert, without expanding the pool or updating routing statistics.

%% file: figures/ponix-e.tex
\begin{tikzpicture}[pt base]
  \node[pt title] (flowtitle) at (.08,7.65) {From a mini-batch to actions};
  \node[pt title] (expansiontitle) at (9.3,7.65) {Expansion test};

  \begin{scope}[yshift=.3cm]
  \node[pt frozen,minimum width=2.28cm,minimum height=.9cm] (vlm)
    at (1.35,3.41) {\textbf{Frozen VLM}};
  \node[pt frozen,minimum width=2.28cm,minimum height=1.04cm] (action)
    at (1.35,5.82) {\textbf{Frozen action}\\\textbf{module}};
  \node[align=center,inner sep=3pt] (chunk)
    at (1.35,6.97) {Action chunk};
  \draw[pt arrow] (vlm)--node[right,pt small,align=left]{action\\conditioning\\features}(action);
  \draw[pt arrow] (action)--(chunk);

  \node[pt active,minimum width=1.14cm,minimum height=1.04cm,inner sep=3pt]
    (adapter) at (3.06,5.82) {LoRA\\$\phi_{\hat e_t}$};

  \begin{scope}[yshift=.25cm]
  \draw[pt box] (3.25,2.26) rectangle (5.47,4.06);
  \node[pt title,anchor=center] at (4.36,3.835) {Router};
  \node[align=center] at (4.36,3.235)
    {Gaussian score\\$G_e(\bar{\mathbf z}_t)$};
  \draw[ptLine] (3.42,2.86)--(5.30,2.86);
  \node[align=center] at (4.36,2.56)
    {Expansion test};
  \draw[pt control] (vlm.east)--node[above,pt small,inner sep=2pt,text=postechRed] {$\Zs_t$}(3.25,3.16);
  \node[pt small,align=center] at (4.36,1.45) {$\Zs_t\!=\!\{\mathbf z_{t,j}\}_{j=1}^{B}$: embeddings\\$\bar{\mathbf z}_t$: batch mean};

  \draw[pt panel,fill=white] (6.23,1.625) rectangle (8.49,4.695);
  \node[pt title,anchor=center] at (7.36,4.375) {Expert pool $\mathcal E$};
  \node[pt frozen,minimum width=1.87cm,minimum height=.48cm,inner sep=3pt]
    at (7.36,3.805) {$E_1$};
  \node[pt active,minimum width=1.87cm,minimum height=.58cm,inner sep=3pt]
    (chosen) at (7.36,2.935) {$E_{\hat e_t}$};
  \node[pt small,inner sep=0pt] at (7.36,3.395) {$\cdots$};
  \node[pt small,inner sep=0pt] at (7.36,2.475) {$\cdots$};
  \node[pt frozen,minimum width=1.87cm,minimum height=.48cm,inner sep=3pt]
    at (7.36,2.055) {$E_{|\mathcal E|}$};
  \draw[pt control] (5.47,2.935)--node[above,pt small,text=postechRed] {$\hat e_t$}(chosen.west);
  \end{scope}

  \draw[pt control] (chosen.east)--(8.74,3.185)--(8.74,5.82)--(adapter.east);
  \node[pt small,text=postechRed,fill=white,inner sep=2pt]
    at (6.32,6.1) {Attach selected LoRA};

  \begin{scope}[yshift=.4cm]
  \begin{scope}[yshift=-.60cm]
  \draw[->,draw=ptLine] (9.56,4.92)--(13.42,4.92);
  \draw[->,draw=ptLine] (9.56,4.92)--(9.56,7.14);
  \foreach \s in {1,.67,.34} {
    \draw[ptLine,rotate around={-20:(10.28,6.57)}]
      (10.28,6.57) ellipse ({.54*\s} and {.32*\s});
    \draw[postechRed,line width=.75pt,rotate around={25:(11.42,5.75)}]
      (11.42,5.75) ellipse ({.86*\s} and {.49*\s});
  }
  \fill[ptMuted] (10.28,6.57) circle (.035);
  \fill[postechRed] (11.42,5.75) circle (.04);
  \node[pt small] at (10.28,7.14) {$G_1$};
  \node[pt small,text=postechRed,anchor=south] at (11.42,6.30) {$G_{\hat e_t}$};
  \foreach \x/\y in {12.47/6.12,12.67/6.49,12.87/6.2}
    \fill[ptInk] (\x,\y) circle (.046);
  \node[diamond,draw=ptInk,fill=white,inner sep=0pt,minimum size=1.8mm]
    (mean) at (12.67,6.27) {};
  \node[pt small,text=ptInk] at (12.83,6.87) {$\Zs_t$};
  \draw[pt control] (mean)--(11.42,5.75);
  \end{scope}

  \draw[draw=ptLine,fill=white]
    (9.74,3.78)--(13.16,3.78)--(13.5,3.12)--(13.16,2.46)--
    (9.74,2.46)--(9.4,3.12)--cycle;
  \node[align=center,inner sep=3pt,minimum width=4.1cm,minimum height=1.32cm]
    (test) at (11.45,3.12)
    {Would every input\\individually increase the\\selected expert's spread?};
  \draw[pt arrow] (11.45,4.24)--(test.north);
  \node[align=center,minimum width=1.8cm,minimum height=.82cm,inner sep=3pt]
    (new) at (10.35,1.13) {Add expert\\$E_{|\mathcal E|+1}$};
  \node[align=center,minimum width=1.8cm,minimum height=.82cm,inner sep=3pt]
    (reuse) at (12.57,1.13) {Reuse\\$E_{\hat e_t}$};
  \draw[pt arrow] (test.south)--(11.45,2.25)--(10.35,2.25)--node[left,pt small]{yes}(new.north);
  \draw[pt arrow] (11.45,2.25)--(12.57,2.25)--node[right,pt small]{no}(reuse.north);
  \end{scope}
  \end{scope}
  \node[align=center,inner sep=3pt,anchor=south] (batch)
    at (1.35,0 |- new.south) {Mini-batch $\mathcal B_t$};
  \draw[ptLine] (9.04,0 |- batch.south)--(9.04,0 |- expansiontitle.north);
  \draw[pt arrow] (batch)--node[right,pt small,align=left]{policy\\inputs}(vlm);
\end{tikzpicture}

%% file: exp.tex
\section{Experiments}\label{sec:exp}

\subsection{Experimental Setup}
\label{sec:exp-setup}

\paragraph{Benchmarks and policies.}
We evaluate three pretrained VLAs (GR00T~\citep{groot}, $\pi_0$~\citep{pi0}, and SmolVLA~\citep{smolvla}) on LIBERO~\citep{libero} and Meta-World~\citep{metaworld}.
LIBERO has four 10-task suites and we follow \citet{smolvla} in grouping Meta-World tasks by difficulty (28, 11, 6, and 5 tasks).
Using SmolVLA, we additionally study paraphrased task revisitation on LIBERO and real-robot manipulation on an SO-101 arm.

\begin{wraptable}{r}{0.48\textwidth}
\vspace{-\intextsep}
\centering\small
\caption{Task information and exemplar use.}
\label{tab:baseline-access}
\setlength{\tabcolsep}{3pt}
\begin{tabular}{@{}lccc@{}}
\toprule
Method & ID free & Boundary free & Exemplar free \\
\midrule
TAIL & \xmark & \xmark & \cmark \\
RER & \cmark & \cmark & \xmark \\
Seq & \cmark & \cmark & \cmark \\
\PONIX{} & \cmark & \cmark & \cmark \\
\bottomrule
\end{tabular}
\par\smallskip
\end{wraptable}

\paragraph{Methods.}
We compare \PONIX{} with oracle-task-ID TAIL~\citep{tail}, reservoir
experience replay (RER), and sequential adaptation (Seq).
Table~\ref{tab:baseline-access} summarizes their task information and
exemplar use.
All methods update the frozen pretrained VLA using LoRA~\citep{lora}.
Unless otherwise specified, all \PONIX{} experiments use
$\lambda=0.1$ and routing embeddings from the first VLM layer.
TAIL maintains a separate adapter for each task and uses oracle task
identity for adapter selection.
RER updates one shared adapter using a buffer of
5,000 examples maintained by reservoir sampling; its replay mechanism requires neither
task identities nor boundary signals.
Seq updates one shared adapter using only the current collection.
Appendix~\ref{app:clare} reports comparison with CLARE~\citep{clare} including the setup and results.

\paragraph{Evaluation metrics.}
We report success rate (SR), negative backward transfer (NBT),
and area under the success-rate curve (AUC).
Higher SR and AUC and lower NBT indicate better performance.
Formal definitions are given in Appendix~\ref{app:metrics}.
We report means and sample standard deviations across seeds where available;
seed types and evaluation budgets are specified for each experiment.

\subsection{Continual Adaptation on Simulation Benchmarks}
\input{tables/main-results}
\textit{Can \PONIX{} approach oracle-task-ID performance in acquisition
and retention without task identities, boundary signals, or exemplars?}
We evaluate
all three VLAs on the four LIBERO suites and
Meta-World's four difficulty groups.
Appendix~\ref{app:main} provides the setup details, and complete per-task results.
The performance results in Table~\ref{tab:main-results} and routing
results in Appendix~\ref{app:main} support three findings.
All averages below weight backbone--suite combinations equally.
\textbf{(1) Acquisition and sustained performance are competitive with oracle TAIL.}
Across all 24 settings, \PONIX{} achieves mean SR of 67.9\% and AUC
of 66.9\%, compared with 66.4\% and 66.4\% for TAIL.
On LIBERO, both methods have near-zero mean NBT; on Meta-World,
\PONIX{} has higher mean AUC (57.2\% versus 55.8\%) but also higher
NBT (3.7 points versus approximately zero).
\textbf{(2) Higher performance than exemplar replay in most settings with lower storage requirements.}
\PONIX{} exceeds RER's AUC in 21 of 24 settings, with a mean gain of
10.8 percentage points. Mean SR improves from 62.8\% to 67.9\%,
while mean NBT decreases from 8.5 to 1.9 points.
\PONIX{} uses only 1.7\% of the mean persistent tensor storage
estimated for our RER implementation with a 5,000-example 
replay buffer (177.3 versus 10,363.3~MiB, including adapters and
router statistics where applicable;
Table~\ref{tab:app-memory-comparison}).
\textbf{(3) Routing is perfect except on Meta-World Hard.}
The routing results in Appendix~\ref{app:main} show that \PONIX{}
routes each task to its corresponding expert without cross-task
assignments in 21 of 24 settings, with one expert per task.
On Meta-World Hard, all three backbones allocate five experts for six
tasks, coinciding with a mean NBT of 14.6 percentage points across backbones.

\subsection{Task Revisitation under Paraphrased Instructions}
\label{sec:exp-revisit}
\input{tables/split-results}
\textit{Can \PONIX{} recognize recurring tasks under noisy instruction labeling?}
Without coordination to assign consistent task IDs across demonstration
collections, different contributors may describe the same task differently.
We simulate this setting using SmolVLA on LIBERO: each task's demonstrations
are divided into two disjoint groups of whole trajectories, presented in two
passes through the same task order. The second visit uses a paraphrased
instruction, yielding 20 collections covering ten underlying tasks per suite.
Each visit receives 2,500 training updates.
Here, TAIL uses the instruction as its task label and selects adapters by that label.
RER, Seq, and \PONIX{} follow the same stream.
Appendix~\ref{app:split} provides the protocol details and detailed per-task
performance and expert-routing results.
We additionally report FWT, which averages acquisition success over all visits,
whereas SR uses each task's last visit (Appendix~\ref{app:metrics}).
Table~\ref{tab:split-results} supports three findings.
All averages below weight the four suites equally.
\textbf{(1) Expert reuse persists under instruction variation.}
TAIL allocates 20 adapters per suite because the paraphrased instructions
are treated as new tasks, whereas \PONIX{} averages 10.25 experts for ten
underlying tasks. Thus, its expert pool largely tracks
underlying tasks rather than instruction labels.
\textbf{(2) Acquisition benefits from recognizing recurrence.}
\PONIX{} achieves mean SR of
61.7\% versus 50.1\% for TAIL. Its mean FWT is also higher (61.6\% versus 56.5\%).
Against RER, \PONIX{} improves mean SR by
8.3 percentage points.
\textbf{(3) Reuse preserves sustained performance.}
\PONIX{} achieves mean AUC of 60.8\%, compared with 58.6\% for TAIL,
46.1\% for RER, and 9.0\% for Seq. Its mean NBT is 0.3 percentage points,
compared with 1.9, 6.9, and 47.7 points, respectively.
These results support recurrence discovery and continued adaptation when
instruction wording does not provide a consistent task identity.

\subsection{Real-Robot Continual Adaptation}
\label{sec:exp-real}
\textit{Can \PONIX{} distinguish and revisit real-robot tasks despite shared
or changing instructions?}
We evaluate \PONIX{} on an SO-101 arm with SmolVLA across four tasks:
placing a pen into a cup (\emph{pen}), placing a tape dispenser into a bowl
(\emph{tape1}), sliding open a box to place an orange inside (\emph{orange}),
and opening a bowl's lid to place a tape roll inside (\emph{tape2}).
Each collection is trained for 5,000 steps and each seen collection is evaluated with 20 trials after each training stage.

\begin{wrapfigure}{R}{0.5\textwidth}
\centering
\includegraphics[width=\linewidth]{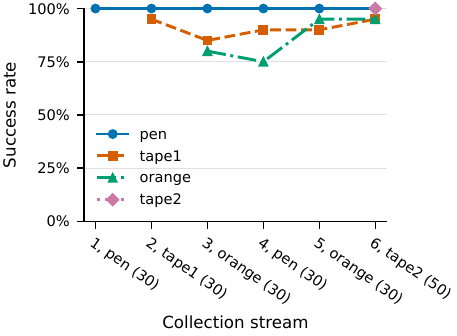}
\caption{\textbf{Real-robot task success after each collection.}
Each curve combines trials for the same task across instruction variants;
x-axis labels identify the task just trained, with demonstration counts in parentheses.}
\label{fig:real-success}
\end{wrapfigure}

The six-collection stream in Figure~\ref{fig:real-success} varies revisit
intervals and tests distinct tasks sharing an instruction, as well as
recurring tasks with changed or unchanged instructions.
Appendix~\ref{app:real} provides the experimental settings, success criteria,
full trial outcomes, and training-route logs.

\PONIX{} separates tape1 and tape2 into different experts despite their
identical instruction. It also reuses the pen expert in collection 4,
where we paraphrase the instruction from collection 1, and the orange
expert when that task recurs with the same instruction.
These routing decisions support successful physical execution:
pen success remains 100\% across both instruction variants, while orange
success improves from 75\% before revisitation to 95\% afterward.
Final success reaches 95--100\% for every latent task
(Figure~\ref{fig:real-success}).
Table~\ref{tab:app-real-sr} reports all collection-level results.
These results support continual adaptation on a real robot with expert
separation and reuse beyond instruction.

\subsection{Ablation Studies}
\label{sec:exp-ablation}
\textit{How do modality, hyperparameters, and routing design affect task discovery?}
To analyze routing behavior, we follow the training procedure for routing
and expert allocation while keeping the LoRA parameters frozen.
We report initialized expert counts and task-normalized conflict $C$:
zero indicates no conflict, and one equals a full task's worth of conflicting
assignments. Results are mean $\pm$ standard deviation over three seeds;
Appendix~\ref{app:routing-analysis} defines $C$ and details the protocol.

\begin{figure}[t]
\centering
\begin{minipage}[t]{0.48\textwidth}
\vspace{0pt}\centering
\includegraphics[width=\linewidth]{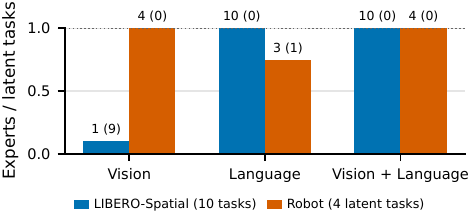}
\caption{\textbf{SmolVLA modality ablation ($\lambda=0.1$).}
Labels show initialized expert count (task-normalized conflict $C$).
Both modalities yield one expert per task with $C=0$ in both settings.
Robot revisits share latent-task identities; all three seeds agree.}
\label{fig:ablation-results}
\end{minipage}\hfill
\begin{minipage}[t]{0.48\textwidth}
\vspace{0pt}\centering\small
\makeatletter\def\@captype{table}\makeatother
\caption{\textbf{Scatter-prior sensitivity:} initialized expert count
(task-normalized conflict $C$). Results match across all three backbones
and \\$\lambda\in\{0.01,0.05,0.1,0.2\}$.}
\label{tab:main-lambda}
\setlength{\tabcolsep}{3pt}
\begin{tabular}{@{}lr@{}}
\toprule
Suite (tasks) & All listed $\lambda$ \\
\midrule
LIBERO-10 (10) & $10\pm0$ ($0\pm0$) \\
LIBERO-Spatial (10) & $10\pm0$ ($0\pm0$) \\
LIBERO-Object (10) & $10\pm0$ ($0\pm0$) \\
LIBERO-Goal (10) & $10\pm0$ ($0\pm0$) \\
MW Easy (28) & $28\pm0$ ($0\pm0$) \\
MW Medium (11) & $11\pm0$ ($0\pm0$) \\
MW Hard (6) & $5\pm0$ ($1\pm0$) \\
MW Very Hard (5) & $5\pm0$ ($0\pm0$) \\
\bottomrule
\end{tabular}
\end{minipage}
\end{figure}

\paragraph{Modality.}
Combining vision and language achieves perfect routing on LIBERO-Spatial
and the robot stream: one expert per latent task, zero conflict, and correct
reuse on robot revisits (Figure~\ref{fig:ablation-results}). Single modalities
fail in at least one setting. Tables~\ref{tab:app-modality-groot_keep}--\ref{tab:app-modality-smolvla}
report the full simulation results.

\para{Scatter-prior sensitivity.}
All backbones retain the same expert counts and conflicts across
$\lambda\in\{0.01,0.05,0.1,0.2\}$, including the Meta-World Hard conflict 
(Table~\ref{tab:main-lambda}).

\para{Batch-size sensitivity.}
Batch sizes from 64 to 512 preserve expert counts with negligible changes
in task-normalized conflict (Table~\ref{tab:main-batch}).

\para{Euclidean-distance routing.}
ED routing is sensitive to its distance threshold $\tau$.
Small thresholds produce excess experts and large thresholds merge tasks,
with suitable ranges varying by backbone (Table~\ref{tab:main-ed}).
In contrast, \PONIX{} is stable across the tested $\lambda$ range.

\begin{table}[t]
\centering
\begin{minipage}[t]{0.48\textwidth}
\vspace{0pt}\centering\small
\caption{\textbf{Batch-size sensitivity ($\lambda=0.1$):} initialized expert count
(task-normalized conflict $C$), for batches 64--512 across all three backbones.
$\dagger$: mean and standard deviation round to zero (both below
$0.001$); exact values are in
Appendix~\ref{app:routing-analysis}.}
\label{tab:main-batch}
\setlength{\tabcolsep}{3pt}
\begin{tabular}{@{}lr@{}}
\toprule
Suite (tasks) & All batch sizes \\
\midrule
LIBERO-10 (10) & $10\pm0$ ($0\pm0$) \\
LIBERO-Spatial (10) & $10\pm0$ ($0\pm0$)$\dagger$ \\
LIBERO-Object (10) & $10\pm0$ ($0\pm0$) \\
LIBERO-Goal (10) & $10\pm0$ ($0\pm0$) \\
MW Easy (28) & $28\pm0$ ($0\pm0$) \\
MW Medium (11) & $11\pm0$ ($0\pm0$) \\
MW Hard (6) & $5\pm0$ ($1\pm0$) \\
MW Very Hard (5) & $5\pm0$ ($0\pm0$) \\
\bottomrule
\end{tabular}
\end{minipage}\hfill
\begin{minipage}[t]{0.48\textwidth}
\vspace{0pt}\centering\small
\caption{\textbf{ED routing:} number of initialized experts on four LIBERO suites
(ten tasks each). Threshold sensitivity varies by backbone.}

\label{tab:main-ed}
\setlength{\tabcolsep}{2.5pt}
\begin{tabular}{@{}llrrrr@{}}
\toprule
Suite & Backbone & \multicolumn{4}{c}{Distance threshold $\tau$} \\
\cmidrule(lr){3-6}
 & & 0.01 & 0.05 & 0.1 & 0.2 \\
\midrule
\multirow{3}{*}{10} & GR00T & $\geq100$ & 10 & 10 & 10 \\
 & $\pi_0$ & 10 & 10 & 6 & 1 \\
 & SmolVLA & $\geq100$ & 10 & 10 & 10 \\
\midrule
\multirow{3}{*}{Spatial} & GR00T & $\geq100$ & 10 & 10 & 4 \\
 & $\pi_0$ & 10 & 6 & 1 & 1 \\
 & SmolVLA & $\geq100$ & 10 & 10 & 8 \\
\midrule
\multirow{3}{*}{Object} & GR00T & $\geq100$ & 10 & 10 & 9 \\
 & $\pi_0$ & 10 & 10 & 1 & 1 \\
 & SmolVLA & $\geq100$ & 10 & 10 & 10 \\
\midrule
\multirow{3}{*}{Goal} & GR00T & $\geq100$ & 10 & 10 & 9 \\
 & $\pi_0$ & 10 & 10 & 8 & 2 \\
 & SmolVLA & $\geq100$ & 10 & 10 & 10 \\
\bottomrule
\end{tabular}
\end{minipage}
\end{table}

\subsection{Computational Overhead}
\label{sec:exp-compute}

\textit{How much computation does \PONIX{} add?}
We benchmark \PONIX{} on SmolVLA and $\pi_0$ with one and ten experts over three
repetitions against a single-LoRA baseline without routing.
Averaging equally across these settings, \PONIX{} reduces training latency
by 12.2\% through its more efficient split execution path.
Inference latency increases by 3.9\% on average but varies
substantially across repetitions. Separately profiled routing costs remain
stable, averaging 4.4\,ms per action chunk.
Appendix~\ref{app:compute} reports the full results and execution-path analysis.

%% file: tables/main-results.tex
\begin{table}[!ht]
\centering

\begingroup\small
\setlength{\tabcolsep}{3pt}
\renewcommand{\arraystretch}{1.25}
\setlength{\arrayrulewidth}{0.2pt}
\begin{adjustbox}{max width=\linewidth}
\begin{tabular}{@{}clcccc@{\hspace{8pt}}cccc@{\hspace{8pt}}cccc@{\hspace{8pt}}cccc@{}}
\toprule
\multirow[c]{3}{*}[-1.2ex]{Model} & \multicolumn{1}{c}{\multirow[c]{3}{*}[-1.2ex]{Method}} & \multicolumn{16}{c}{LIBERO} \\
\cmidrule(lr){3-18}
 & & \multicolumn{4}{c}{10} & \multicolumn{4}{c}{Spatial} & \multicolumn{4}{c}{Object} & \multicolumn{4}{c}{Goal} \\
\cmidrule(lr){3-6} \cmidrule(lr){7-10} \cmidrule(lr){11-14} \cmidrule(lr){15-18}
 & & SR $\uparrow$ & NBT $\downarrow$ & AUC $\uparrow$ & $|\mathcal{E}|\,\downarrow$ & SR $\uparrow$ & NBT $\downarrow$ & AUC $\uparrow$ & $|\mathcal{E}|\,\downarrow$ & SR $\uparrow$ & NBT $\downarrow$ & AUC $\uparrow$ & $|\mathcal{E}|\,\downarrow$ & SR $\uparrow$ & NBT $\downarrow$ & AUC $\uparrow$ & $|\mathcal{E}|\,\downarrow$ \\
\midrule
\multirow[c]{4}{*}[-0.6ex]{GR00T} & \textcolor[gray]{0.45}{TAIL} & \textcolor[gray]{0.45}{66.1 \textpm{} 2.0} & \textcolor[gray]{0.45}{\textbf{-0.3 \textpm{} 0.5}} & \textcolor[gray]{0.45}{66.4 \textpm{} 1.7} & \textcolor[gray]{0.45}{10} & \textcolor[gray]{0.45}{81.2 \textpm{} 0.5} & \textcolor[gray]{0.45}{\textbf{-0.9 \textpm{} 0.3}} & \textcolor[gray]{0.45}{81.9 \textpm{} 0.8} & \textcolor[gray]{0.45}{10} & \textcolor[gray]{0.45}{\textbf{95.4 \textpm{} 1.3}} & \textcolor[gray]{0.45}{0.2 \textpm{} 0.2} & \textcolor[gray]{0.45}{\textbf{95.2 \textpm{} 1.3}} & \textcolor[gray]{0.45}{10} & \textcolor[gray]{0.45}{\textbf{92.5 \textpm{} 0.3}} & \textcolor[gray]{0.45}{0.5 \textpm{} 0.6} & \textcolor[gray]{0.45}{92.1 \textpm{} 0.3} & \textcolor[gray]{0.45}{10} \\
\noalign{\vskip2pt}
\cdashline{2-18}[1pt/2pt]
\noalign{\vskip2pt}
 & RER & 74.1 \textpm{} 1.2 & 7.1 \textpm{} 0.5 & 68.4 \textpm{} 0.8 & 1 & 83.3 \textpm{} 1.9 & 7.9 \textpm{} 1.9 & 77.2 \textpm{} 0.6 & 1 & 92.7 \textpm{} 0.2 & 7.3 \textpm{} 0.3 & 86.7 \textpm{} 0.2 & 1 & 84.3 \textpm{} 0.3 & 5.7 \textpm{} 1.5 & 79.8 \textpm{} 0.9 & 1 \\
 & Seq & \textbf{80.9 \textpm{} 1.4} & 72.9 \textpm{} 1.1 & 22.7 \textpm{} 0.7 & 1 & 86.5 \textpm{} 1.0 & 77.7 \textpm{} 1.0 & 25.3 \textpm{} 0.2 & 1 & 93.8 \textpm{} 1.4 & 73.3 \textpm{} 1.3 & 36.6 \textpm{} 0.3 & 1 & 86.1 \textpm{} 0.8 & 80.1 \textpm{} 0.9 & 23.5 \textpm{} 0.2 & 1 \\
 & \PONIX{} & 70.5 \textpm{} 1.0 & \textbf{-0.3 \textpm{} 1.0} & \textbf{70.6 \textpm{} 0.9} & 10 & \textbf{87.1 \textpm{} 1.3} & -0.2 \textpm{} 0.1 & \textbf{87.2 \textpm{} 1.3} & 10 & 94.0 \textpm{} 0.6 & \textbf{0.0 \textpm{} 0.0} & 94.0 \textpm{} 0.6 & 10 & 92.2 \textpm{} 1.4 & \textbf{0.0 \textpm{} 0.1} & \textbf{92.2 \textpm{} 1.4} & 10 \\
\midrule[0.25pt]
\addlinespace[2pt]
\multirow[c]{4}{*}[-0.6ex]{$\pi_0$} & \textcolor[gray]{0.45}{TAIL} & \textcolor[gray]{0.45}{60.8 \textpm{} 1.6} & \textcolor[gray]{0.45}{\textbf{-0.8 \textpm{} 0.2}} & \textcolor[gray]{0.45}{\textbf{61.3 \textpm{} 1.3}} & \textcolor[gray]{0.45}{10} & \textcolor[gray]{0.45}{74.9 \textpm{} 0.6} & \textcolor[gray]{0.45}{\textbf{0.4 \textpm{} 0.5}} & \textcolor[gray]{0.45}{\textbf{74.6 \textpm{} 1.1}} & \textcolor[gray]{0.45}{10} & \textcolor[gray]{0.45}{85.5 \textpm{} 2.0} & \textcolor[gray]{0.45}{\textbf{-0.5 \textpm{} 0.9}} & \textcolor[gray]{0.45}{86.0 \textpm{} 1.3} & \textcolor[gray]{0.45}{10} & \textcolor[gray]{0.45}{\textbf{91.9 \textpm{} 0.8}} & \textcolor[gray]{0.45}{0.1 \textpm{} 0.1} & \textcolor[gray]{0.45}{\textbf{91.9 \textpm{} 0.8}} & \textcolor[gray]{0.45}{10} \\
\noalign{\vskip2pt}
\cdashline{2-18}[1pt/2pt]
\noalign{\vskip2pt}
 & RER & 56.5 \textpm{} 2.0 & 21.6 \textpm{} 2.1 & 39.0 \textpm{} 0.8 & 1 & 68.0 \textpm{} 1.4 & 14.1 \textpm{} 0.8 & 56.8 \textpm{} 0.6 & 1 & 71.2 \textpm{} 0.5 & 16.3 \textpm{} 0.8 & 57.9 \textpm{} 0.1 & 1 & 82.5 \textpm{} 2.5 & 11.6 \textpm{} 0.7 & 73.0 \textpm{} 2.2 & 1 \\
 & Seq & 58.8 \textpm{} 0.9 & 51.1 \textpm{} 0.8 & 17.5 \textpm{} 0.5 & 1 & \textbf{75.9 \textpm{} 0.8} & 69.8 \textpm{} 1.1 & 20.1 \textpm{} 0.4 & 1 & 88.7 \textpm{} 1.1 & 67.1 \textpm{} 1.0 & 36.7 \textpm{} 0.5 & 1 & 88.7 \textpm{} 1.3 & 81.1 \textpm{} 1.0 & 25.4 \textpm{} 0.6 & 1 \\
 & \PONIX{} & \textbf{61.0 \textpm{} 2.3} & -0.2 \textpm{} 0.1 & 61.1 \textpm{} 2.3 & 10 & 73.3 \textpm{} 0.8 & 1.0 \textpm{} 0.9 & 72.6 \textpm{} 0.7 & 10 & \textbf{89.1 \textpm{} 0.6} & 0.0 \textpm{} 0.0 & \textbf{89.1 \textpm{} 0.6} & 10 & 88.4 \textpm{} 2.1 & \textbf{0.0 \textpm{} 0.0} & 88.4 \textpm{} 2.1 & 10 \\
\midrule[0.25pt]
\addlinespace[2pt]
\multirow[c]{4}{*}[-0.6ex]{SmolVLA} & \textcolor[gray]{0.45}{TAIL} & \textcolor[gray]{0.45}{\textbf{48.3 \textpm{} 1.0}} & \textcolor[gray]{0.45}{\textbf{0.1 \textpm{} 0.4}} & \textcolor[gray]{0.45}{\textbf{48.3 \textpm{} 0.8}} & \textcolor[gray]{0.45}{10} & \textcolor[gray]{0.45}{\textbf{73.1 \textpm{} 1.4}} & \textcolor[gray]{0.45}{0.0 \textpm{} 0.0} & \textcolor[gray]{0.45}{\textbf{73.1 \textpm{} 1.4}} & \textcolor[gray]{0.45}{10} & \textcolor[gray]{0.45}{\textbf{76.7 \textpm{} 1.4}} & \textcolor[gray]{0.45}{\textbf{0.0 \textpm{} 0.0}} & \textcolor[gray]{0.45}{\textbf{76.7 \textpm{} 1.4}} & \textcolor[gray]{0.45}{10} & \textcolor[gray]{0.45}{76.2 \textpm{} 1.7} & \textcolor[gray]{0.45}{\textbf{0.0 \textpm{} 0.0}} & \textcolor[gray]{0.45}{76.2 \textpm{} 1.7} & \textcolor[gray]{0.45}{10} \\
\noalign{\vskip2pt}
\cdashline{2-18}[1pt/2pt]
\noalign{\vskip2pt}
 & RER & 33.7 \textpm{} 1.9 & 12.0 \textpm{} 2.1 & 23.7 \textpm{} 0.4 & 1 & 57.9 \textpm{} 1.2 & 13.9 \textpm{} 1.2 & 46.6 \textpm{} 0.6 & 1 & 59.7 \textpm{} 1.0 & 5.9 \textpm{} 2.1 & 55.3 \textpm{} 0.5 & 1 & 69.0 \textpm{} 1.1 & 9.0 \textpm{} 0.7 & 61.4 \textpm{} 0.8 & 1 \\
 & Seq & 41.7 \textpm{} 0.1 & 39.6 \textpm{} 0.7 & 8.8 \textpm{} 0.5 & 1 & 69.8 \textpm{} 0.8 & 65.2 \textpm{} 1.4 & 17.6 \textpm{} 0.1 & 1 & 66.5 \textpm{} 1.2 & 58.2 \textpm{} 1.1 & 21.8 \textpm{} 0.7 & 1 & 73.0 \textpm{} 2.2 & 70.8 \textpm{} 2.2 & 17.5 \textpm{} 0.5 & 1 \\
 & \PONIX{} & 47.3 \textpm{} 1.8 & 0.4 \textpm{} 0.7 & 47.1 \textpm{} 2.3 & 10 & 69.7 \textpm{} 1.0 & \textbf{-0.1 \textpm{} 0.1} & 69.8 \textpm{} 1.0 & 10 & 68.6 \textpm{} 1.2 & \textbf{0.0 \textpm{} 0.0} & 68.6 \textpm{} 1.2 & 10 & \textbf{79.5 \textpm{} 1.0} & \textbf{0.0 \textpm{} 0.2} & \textbf{79.5 \textpm{} 1.1} & 10 \\
\midrule
\addlinespace[3pt]
 & & \multicolumn{16}{c}{Meta-World} \\
\cmidrule(lr){3-18}
 & & \multicolumn{4}{c}{Easy} & \multicolumn{4}{c}{Medium} & \multicolumn{4}{c}{Hard} & \multicolumn{4}{c}{Very Hard} \\
\cmidrule(lr){3-6} \cmidrule(lr){7-10} \cmidrule(lr){11-14} \cmidrule(lr){15-18}
 & & SR $\uparrow$ & NBT $\downarrow$ & AUC $\uparrow$ & $|\mathcal{E}|\,\downarrow$ & SR $\uparrow$ & NBT $\downarrow$ & AUC $\uparrow$ & $|\mathcal{E}|\,\downarrow$ & SR $\uparrow$ & NBT $\downarrow$ & AUC $\uparrow$ & $|\mathcal{E}|\,\downarrow$ & SR $\uparrow$ & NBT $\downarrow$ & AUC $\uparrow$ & $|\mathcal{E}|\,\downarrow$ \\
\midrule
\multirow[c]{4}{*}[-0.6ex]{GR00T} & \textcolor[gray]{0.45}{TAIL} & \textcolor[gray]{0.45}{59.2 \textpm{} 0.2} & \textcolor[gray]{0.45}{0.2 \textpm{} 0.1} & \textcolor[gray]{0.45}{59.0 \textpm{} 0.2} & \textcolor[gray]{0.45}{28} & \textcolor[gray]{0.45}{22.3 \textpm{} 0.6} & \textcolor[gray]{0.45}{\textbf{-0.5 \textpm{} 0.5}} & \textcolor[gray]{0.45}{22.8 \textpm{} 0.8} & \textcolor[gray]{0.45}{11} & \textcolor[gray]{0.45}{41.8 \textpm{} 2.5} & \textcolor[gray]{0.45}{\textbf{-0.4 \textpm{} 0.1}} & \textcolor[gray]{0.45}{42.0 \textpm{} 2.7} & \textcolor[gray]{0.45}{6} & \textcolor[gray]{0.45}{30.0 \textpm{} 2.4} & \textcolor[gray]{0.45}{0.0 \textpm{} 0.9} & \textcolor[gray]{0.45}{30.0 \textpm{} 1.8} & \textcolor[gray]{0.45}{5} \\
\noalign{\vskip2pt}
\cdashline{2-18}[1pt/2pt]
\noalign{\vskip2pt}
 & RER & 65.7 \textpm{} 0.7 & \textbf{-3.3 \textpm{} 0.2} & \textbf{69.0 \textpm{} 0.7} & 1 & \textbf{35.5 \textpm{} 1.3} & 8.9 \textpm{} 1.4 & 30.1 \textpm{} 0.4 & 1 & 45.3 \textpm{} 1.2 & 8.8 \textpm{} 1.7 & 40.1 \textpm{} 2.1 & 1 & \textbf{44.0 \textpm{} 2.8} & \textbf{-8.0 \textpm{} 0.6} & \textbf{49.9 \textpm{} 2.5} & 1 \\
 & Seq & \textbf{72.5 \textpm{} 0.4} & 62.2 \textpm{} 0.3 & 17.9 \textpm{} 0.3 & 1 & 30.5 \textpm{} 1.5 & 27.1 \textpm{} 0.6 & 9.0 \textpm{} 1.0 & 1 & \textbf{51.1 \textpm{} 2.3} & 40.0 \textpm{} 2.0 & 25.2 \textpm{} 1.1 & 1 & 43.3 \textpm{} 1.7 & 22.8 \textpm{} 1.3 & 29.8 \textpm{} 1.1 & 1 \\
 & \PONIX{} & 64.2 \textpm{} 0.3 & 0.2 \textpm{} 0.1 & 64.1 \textpm{} 0.2 & 28 & 34.1 \textpm{} 3.1 & -0.4 \textpm{} 1.4 & \textbf{34.4 \textpm{} 2.4} & 11 & 50.8 \textpm{} 3.1 & 15.6 \textpm{} 1.7 & \textbf{43.0 \textpm{} 2.1} & 5 & 34.4 \textpm{} 4.3 & -0.9 \textpm{} 2.8 & 35.0 \textpm{} 3.5 & 5 \\
\midrule[0.25pt]
\addlinespace[2pt]
\multirow[c]{4}{*}[-0.6ex]{$\pi_0$} & \textcolor[gray]{0.45}{TAIL} & \textcolor[gray]{0.45}{80.9 \textpm{} 1.6} & \textcolor[gray]{0.45}{\textbf{-0.3 \textpm{} 0.4}} & \textcolor[gray]{0.45}{81.1 \textpm{} 1.2} & \textcolor[gray]{0.45}{28} & \textcolor[gray]{0.45}{43.6 \textpm{} 1.0} & \textcolor[gray]{0.45}{-0.4 \textpm{} 1.8} & \textcolor[gray]{0.45}{43.9 \textpm{} 2.2} & \textcolor[gray]{0.45}{11} & \textcolor[gray]{0.45}{\textbf{65.1 \textpm{} 3.0}} & \textcolor[gray]{0.45}{\textbf{0.7 \textpm{} 1.1}} & \textcolor[gray]{0.45}{\textbf{64.6 \textpm{} 3.5}} & \textcolor[gray]{0.45}{6} & \textcolor[gray]{0.45}{62.3 \textpm{} 1.0} & \textcolor[gray]{0.45}{0.3 \textpm{} 0.7} & \textcolor[gray]{0.45}{62.1 \textpm{} 1.3} & \textcolor[gray]{0.45}{5} \\
\noalign{\vskip2pt}
\cdashline{2-18}[1pt/2pt]
\noalign{\vskip2pt}
 & RER & 74.0 \textpm{} 0.8 & 11.7 \textpm{} 0.5 & 63.0 \textpm{} 0.8 & 1 & 45.9 \textpm{} 4.5 & 12.6 \textpm{} 3.7 & 36.2 \textpm{} 1.7 & 1 & 57.0 \textpm{} 2.7 & 8.5 \textpm{} 1.9 & 51.6 \textpm{} 1.9 & 1 & 56.8 \textpm{} 3.9 & 13.9 \textpm{} 2.0 & 46.3 \textpm{} 2.1 & 1 \\
 & Seq & 80.0 \textpm{} 1.0 & 71.4 \textpm{} 1.0 & 15.9 \textpm{} 0.3 & 1 & 47.2 \textpm{} 2.2 & 40.7 \textpm{} 1.7 & 13.0 \textpm{} 0.9 & 1 & 64.9 \textpm{} 2.2 & 55.5 \textpm{} 1.2 & 26.7 \textpm{} 1.5 & 1 & 59.6 \textpm{} 0.8 & 46.7 \textpm{} 1.1 & 29.0 \textpm{} 0.5 & 1 \\
 & \PONIX{} & \textbf{82.7 \textpm{} 1.1} & 0.2 \textpm{} 0.7 & \textbf{82.5 \textpm{} 0.5} & 28 & \textbf{55.0 \textpm{} 2.1} & \textbf{-0.5 \textpm{} 2.2} & \textbf{55.4 \textpm{} 3.4} & 11 & 59.3 \textpm{} 0.9 & 12.7 \textpm{} 1.7 & 53.5 \textpm{} 1.8 & 5 & \textbf{65.7 \textpm{} 2.8} & \textbf{0.1 \textpm{} 0.5} & \textbf{65.6 \textpm{} 3.0} & 5 \\
\midrule[0.25pt]
\addlinespace[2pt]
\multirow[c]{4}{*}[-0.6ex]{SmolVLA} & \textcolor[gray]{0.45}{TAIL} & \textcolor[gray]{0.45}{83.5 \textpm{} 0.4} & \textcolor[gray]{0.45}{\textbf{0.0 \textpm{} 0.2}} & \textcolor[gray]{0.45}{\textbf{83.5 \textpm{} 0.4}} & \textcolor[gray]{0.45}{28} & \textcolor[gray]{0.45}{57.0 \textpm{} 1.7} & \textcolor[gray]{0.45}{\textbf{-0.4 \textpm{} 1.2}} & \textcolor[gray]{0.45}{\textbf{57.4 \textpm{} 2.0}} & \textcolor[gray]{0.45}{11} & \textcolor[gray]{0.45}{\textbf{67.7 \textpm{} 7.9}} & \textcolor[gray]{0.45}{0.1 \textpm{} 1.3} & \textcolor[gray]{0.45}{\textbf{67.7 \textpm{} 7.5}} & \textcolor[gray]{0.45}{6} & \textcolor[gray]{0.45}{56.3 \textpm{} 2.2} & \textcolor[gray]{0.45}{0.4 \textpm{} 0.8} & \textcolor[gray]{0.45}{\textbf{56.0 \textpm{} 2.4}} & \textcolor[gray]{0.45}{5} \\
\noalign{\vskip2pt}
\cdashline{2-18}[1pt/2pt]
\noalign{\vskip2pt}
 & RER & 77.1 \textpm{} 1.3 & 2.4 \textpm{} 0.9 & 74.9 \textpm{} 0.7 & 1 & 55.5 \textpm{} 1.4 & 14.3 \textpm{} 2.1 & 43.9 \textpm{} 1.7 & 1 & 58.3 \textpm{} 4.2 & \textbf{-4.3 \textpm{} 1.3} & 62.3 \textpm{} 3.7 & 1 & \textbf{59.6 \textpm{} 2.9} & 6.4 \textpm{} 0.9 & 54.6 \textpm{} 2.3 & 1 \\
 & Seq & \textbf{83.7 \textpm{} 0.6} & 73.6 \textpm{} 0.6 & 17.6 \textpm{} 0.2 & 1 & \textbf{58.2 \textpm{} 0.7} & 52.0 \textpm{} 1.4 & 16.7 \textpm{} 0.2 & 1 & 63.8 \textpm{} 1.0 & 51.7 \textpm{} 1.5 & 28.9 \textpm{} 0.9 & 1 & 49.7 \textpm{} 1.6 & 41.6 \textpm{} 1.4 & 23.2 \textpm{} 1.0 & 1 \\
 & \PONIX{} & 83.1 \textpm{} 0.9 & 0.4 \textpm{} 0.4 & 82.8 \textpm{} 1.0 & 28 & 56.9 \textpm{} 2.9 & 2.2 \textpm{} 1.9 & 55.3 \textpm{} 1.2 & 11 & 67.0 \textpm{} 4.1 & 15.6 \textpm{} 1.7 & 59.1 \textpm{} 3.1 & 5 & 55.3 \textpm{} 1.3 & \textbf{-0.4 \textpm{} 0.8} & 55.6 \textpm{} 0.7 & 5 \\
\bottomrule
\end{tabular}\end{adjustbox}
\endgroup

\caption{\textbf{Continual-learning performance on LIBERO and Meta-World.} Cells report mean $\pm$ sample standard deviation across 3 evaluation seeds using the same trained checkpoints. SR and AUC are percentages; NBT is in percentage points. $|\mathcal{E}|$ is the final expert count. Gray rows denote TAIL, which uses oracle task identities. Bold indicates the best displayed mean for each performance metric within each backbone and suite, including ties. 
Final SR is reported in Table~\ref{tab:main-results-final-sr}.}
\label{tab:main-results}
\end{table}

%% file: tables/split-results.tex
\begin{table}[!ht]
\centering

\begingroup\small
\setlength{\tabcolsep}{3pt}
\renewcommand{\arraystretch}{1.25}
\setlength{\arrayrulewidth}{0.2pt}
\begin{adjustbox}{max width=\linewidth}

\begin{tabular}{@{}lccccc@{\hspace{8pt}}ccccc@{\hspace{8pt}}ccccc@{\hspace{8pt}}ccccc@{}}
\toprule
\multirow{2}{*}{Method} & \multicolumn{5}{c}{LIBERO-10} & \multicolumn{5}{c}{LIBERO-Spatial} & \multicolumn{5}{c}{LIBERO-Object} & \multicolumn{5}{c}{LIBERO-Goal} \\
\cmidrule(lr){2-6}\cmidrule(lr){7-11}\cmidrule(lr){12-16}\cmidrule(lr){17-21}
 & FWT $\uparrow$ & SR $\uparrow$ & NBT $\downarrow$ & AUC $\uparrow$ & $|\mathcal{E}|$ & FWT $\uparrow$ & SR $\uparrow$ & NBT $\downarrow$ & AUC $\uparrow$ & $|\mathcal{E}|$ & FWT $\uparrow$ & SR $\uparrow$ & NBT $\downarrow$ & AUC $\uparrow$ & $|\mathcal{E}|$ & FWT $\uparrow$ & SR $\uparrow$ & NBT $\downarrow$ & AUC $\uparrow$ & $|\mathcal{E}|$ \\
\midrule
TAIL & 29.9 & 20.6 & 2.8 & 32.8 & 20 & \textbf{69.3} & 68.6 & -0.5 & \textbf{70.3} & 20 & 60.7 & 51.6 & 3.5 & 63.3 & 20 & 66.0 & 59.4 & \textbf{1.7} & 68.2 & 20 \\
RER & 28.7 & 30.2 & 6.6 & 19.4 & 1 & 53.5 & 52.8 & 8.3 & 45.1 & 1 & 66.5 & \textbf{70.0} & 9.4 & 57.8 & 1 & 66.3 & 60.8 & 3.3 & 62.2 & 1 \\
Seq & 26.6 & 22.0 & 23.5 & 3.6 & 1 & 57.3 & 58.8 & 52.6 & 7.6 & 1 & 64.7 & 55.0 & 53.3 & 16.0 & 1 & 64.2 & 55.6 & 61.3 & 8.6 & 1 \\
\PONIX{} & \textbf{35.5} & \textbf{35.0} & \textbf{0.8} & \textbf{33.6} & 10 & 68.8 & \textbf{73.0} & \textbf{-2.4} & 68.8 & 10 & \textbf{66.7} & 65.8 & \textbf{1.2} & \textbf{65.2} & 10 & \textbf{75.4} & \textbf{73.0} & \textbf{1.7} & \textbf{75.4} & 11 \\
\bottomrule
\end{tabular}\end{adjustbox}
\endgroup
\caption{\textbf{Task revisitation under paraphrased instructions with SmolVLA.} FWT, SR, NBT, and AUC are reported on a percentage scale; $|\mathcal{E}|$ is the final expert count. TAIL uses instruction-based adapter identities. Bold marks the best displayed value for each performance metric, including ties.}
\label{tab:split-results}
\end{table}

%% file: conc.tex
\section{Conclusion} \label{sec:conc}
Motivated by typical task-directed demonstration collection, we formulated
pseudo-task-free continual learning, retaining within-batch
task homogeneity and temporal persistence while withholding task identities
and boundary signals. Our exemplar-free method, \PONIX{}, leverages the VLA's 
multimodal representations and online statistics to allocate and reuse
action-side LoRA experts. Across three VLAs on LIBERO and Meta-World, \PONIX{} achieves competitive acquisition and sustained performance relative to oracle-task-ID adaptation and higher overall performance than reservoir replay, without supplied task information, or retained exemplars.
Paraphrased task revisitation shows that \PONIX{} recognizes recurring
tasks and reuses their experts despite variation in instruction annotation.
Real-robot experiments further demonstrate successful acquisition and
retention of manipulation skills on a physical robot, while distinguishing
different tasks expressed by the same instruction.
Ablations support complementary visual and language
information and stable routing across the batch sizes and scatter
priors. On SmolVLA and $\pi_0$ with one and ten experts, \PONIX{}
reduces training latency by 12.2\% on average
through its split execution path relative to a single-LoRA baseline without
routing. At inference, additional routing latency averages
4.4\,ms per action chunk.

\paragraph{Limitations.}
Our policy-training experiments use a single random seed. We use multiple seeds for policy evaluation and routing ablations, but variability across independent training runs remains unexamined.
Physical validation is limited to an SO-101 arm with SmolVLA, leaving generalization to other
embodiments untested.
Broader training, embodiment, and stream evaluations are
directions for future work.

%% file: ack.tex
\section*{Acknowledgements}
This work was supported by Institute of Information \& communications Technology Planning \& Evaluation (IITP) and the National Research Foundation of Korea (NRF) grant, funded by the Korea government (MSIT) (RS-2019-II191906, Artificial Intelligence Graduate School Program (POSTECH) (5\%); RS-2024-00457882, National AI Research Lab Project (25\%); RS-2025-00560062 (35\%); RS-2026-25531812, Safety Shielding(35\%)).

%% file: apdx.tex
\appendix
\onecolumn
\setcounter{topnumber}{3}
\setcounter{bottomnumber}{3}
\setcounter{totalnumber}{3}
\input{appendix/settings}
\input{appendix/main}
\clearpage
\input{appendix/split}

\clearpage
\input{appendix/real}

\clearpage
\input{appendix/routing_analysis}

\input{appendix/compute}
\clearpage
\input{appendix/clare}

%% file: appendix/settings.tex
\section{Experimental Protocols and Metrics}
\label{app:settings}

\input{appendix/metrics}

\subsection{Training and Routing Configuration}
\label{app:configuration}
All runs use training seed 1000, one gradient-accumulation step, and a
constant learning rate without warm-up. \PONIX{}, TAIL, and Seq use batch
size 128; RER combines 64 current examples with up to 64 replay examples.
We freeze the pretrained
policy and train LoRA adapters with rank and scale both 16, without bias
adaptation or additional fully trained modules. Image augmentation and EMA
are disabled. Normalization statistics remain fixed throughout the stream.
Table~\ref{tab:app-optimization} gives backbone-specific settings; the
SmolVLA settings also apply to revisitation and the real robot.

\begin{table}[!htbp]
\centering\small
\caption{Optimization and policy settings. Each input contains one observation frame per camera.}
\label{tab:app-optimization}
\begin{tabular}{@{}lrrr@{}}\toprule
Setting & GR00T & $\pi_0$ & SmolVLA \\ \midrule
Learning rate & $2\times10^{-4}$ & $2\times10^{-3}$ & $2\times10^{-3}$ \\
AdamW $(\beta_1,\beta_2)$ & $(0.9,0.999)$ & $(0.9,0.95)$ & $(0.9,0.95)$ \\
AdamW $\epsilon$ & $10^{-8}$ & $10^{-8}$ & $10^{-8}$ \\
Weight decay & $10^{-5}$ & $10^{-2}$ & $10^{-10}$ \\
Gradient clipping norm & 1 & 1 & 10 \\
Policy image size & $256\times256$ & $224\times224$ & $512\times512$ \\
Generated action chunk & 40 & 50 & 50 \\
Simulation actions per replan & 10 & 10 & 10 \\
\bottomrule\end{tabular}
\end{table}

\paragraph{Adapter placement and preprocessing.}
SmolVLA and $\pi_0$ adapt the action expert's attention query/value projections,
action input/output projections, and action-time MLP.
GR00T N1.7 (3B) adapts action-head attention query/value projections,
timestep and output projections, and embodiment-specific action encoder/decoder.
SmolVLA and $\pi_0$ use mean/standard-deviation state and action normalization
and ten denoising steps. GR00T uses its embodiment-specific preprocessing
and base inference-step setting, retaining incomplete episode chunks.

\paragraph{Method-specific settings.}
\PONIX{} uses vision and language from the first retained VLM layer (index 0),
pooling all camera views, with scatter prior $\lambda=0.1$ and numerical
$\epsilon=10^{-6}$. Inference selects one expert without expansion or
statistics updates. \PONIX{} drops incomplete training batches; the baselines
retain them. Seq and RER maintain optimizer and scheduler state across
collections; TAIL resets both when initializing a new adapter. \PONIX{}
does not reset them at collection boundaries; its scheduler resets on expert
expansion, with the learning rate remaining constant. RER maintains a
5,000-example reservoir and samples up to 64 replay examples per update in
addition to its 64-example current batch. Neither its reservoir update nor its sampling uses task
identities or collection boundaries.

\paragraph{Evaluation seeds and plot conventions.}
Main simulation results use evaluation seeds 1000, 2000, and 3000 on the same
trained checkpoint sequence, with 50 episodes per task and checkpoint for
each seed. Curves show means and sample standard deviations; the bands
measure evaluation variability, not variability across independent training
runs. Revisitation uses evaluation seed 1000 with 50 episodes per task and
checkpoint. Tasks and experts are numbered from one in the appendix figures,
with expert indices following creation order. Training heatmaps show fractions
of routed mini-batches in 200-update intervals, recovered by differencing
cumulative selection counts. Final simulation heatmaps show fractions of
inference routing events, separately for each evaluation seed. Blue intensity
ranges from zero to one. No missing success rates are imputed.

%% file: appendix/metrics.tex
\subsection{Evaluation Metrics}
\label{app:metrics}
We report success rate (SR), negative backward transfer (NBT),
and normalized area under the success-rate curve (AUC).
We additionally define the visit-averaged acquisition measure (FWT) used
in the revisitation results below.
Our SR and NBT definitions follow \citet{forgetmenot}, extended to repeated task visits.
We consider a stream of $M$ collections covering $K$ distinct tasks.
Collection $\mathcal{C}_i$ contains
demonstrations of task $\mathcal{T}_i$.
The success rate on $\mathcal{T}_i$ after training through
$\mathcal{C}_j$ is denoted by $c_{i,j}\in[0,1]$.
The set
$\mathcal{L}=\{i:\mathcal{T}_i\ne\mathcal{T}_j\text{ for all }j>i\}$
contains the last-visit index for each distinct task, so $|\mathcal{L}|=K$.

\paragraph{Acquisition and forgetting.}
The remaining metrics are computed as follows:
\begin{equation}
    \mathrm{SR}=\frac{1}{K}\sum_{i\in\mathcal{L}}c_{i,i},\quad
    \mathrm{FWT}=\frac{1}{M}\sum_{i=1}^{M}c_{i,i},\quad
    \mathrm{NBT}=\frac{1}{M}\sum_{i=1}^{M-1}\frac{1}{M-i}\sum_{j=i+1}^{M}(c_{i,i}-c_{i,j}).
    \label{eq:exp-general-metrics}
\end{equation}
SR averages success after each distinct task's last visit,
whereas FWT averages success after every collection.
When no task is revisited, $M=K$ and $\mathrm{FWT}=\mathrm{SR}$.
Our FWT does not measure
zero-shot performance or the area under a within-task learning curve.
NBT measures the average drop in acquisition success at later checkpoints,
including revisits.
Negative values indicate improvement.
We also report the final number of experts, $|\mathcal{E}|$.

\paragraph{Normalized area under the curve.}
We adapt the AUC metric of \citet{libero} to evaluations performed only
at collection ends. Let
$\mathcal{F}=\{i:\mathcal{T}_i\ne\mathcal{T}_j\text{ for all }j<i\}$
contain the first-visit index for each distinct task, with $|\mathcal{F}|=K$.
We define
\begin{equation}
    \mathrm{AUC}
    =\frac{1}{K}\sum_{i\in\mathcal{F}}
      \frac{1}{M-i+1}\sum_{j=i}^{M}c_{i,j}.
    \label{eq:exp-auc}
\end{equation}
Each task's curve receives one unit of weight per collection-end
checkpoint, starting at its first acquisition checkpoint.
Dividing by $M-i+1$ normalizes its discrete area to $[0,1]$;
the outer average gives every distinct task equal weight.
Revisits contribute to the same task's curve without adding another
task to the outer average. When tasks appear only once, $M=K$ and
$\mathcal{F}=\{1,\ldots,K\}$.
This definition replaces LIBERO's within-task learning-curve term with
the observed acquisition success at the end of the first visit.
It measures acquisition and subsequent retention at collection boundaries,
without estimating unobserved within-task learning dynamics.
We report AUC on a percentage scale; higher is better.

%% file: appendix/main.tex
\section{Simulation Experiments}
\label{app:main}

\subsection{Data, Task Order, and Evaluation Budgets}
Each task receives 5,000 updates in one visit; methods share demonstrations
and task order within each suite. Every seen task is evaluated after each
collection. Table~\ref{tab:app-suite-budgets} reports demonstration counts and
evaluation budgets; task-order tables use the success curves' task indices.
\input{appendix/generated/suite_budgets}
\input{appendix/generated/task_orders}
\subsection{Per-Task Performance and Expert Routing}
Upper panels show all tasks, including Meta-World Easy's 28 tasks, for Seq,
RER, TAIL, and \PONIX{}: means and sample-standard-deviation bands over
evaluation seeds 1000, 2000, and 3000. Lower panels show \PONIX{} training
activation in 200-update intervals and final activation per seed. Blue denotes
assignment fractions from zero to one; expert identities remain specific to
each trained run.
\input{appendix/generated/main_figures}

\clearpage
\subsection{Final Success Rate}
\label{app:main-final-sr}
\input{tables/main-results-final-sr}
Table~\ref{tab:main-results-final-sr} reports success averaged equally over
all tasks in each suite after the final collection. Unlike acquisition SR
in Table~\ref{tab:main-results}, this metric evaluates all tasks using the
final policy, reflecting performance retained at the end of the stream.
Weighting all 24 backbone--suite combinations equally, \PONIX{} achieves
a mean final SR of 66.1\%, close to oracle TAIL's 66.4\% and
15.2 percentage points above RER's 50.9\%.
Thus, \PONIX{} retains final performance comparable to TAIL on average
while outperforming RER without storing exemplars.

%% file: appendix/generated/suite_budgets.tex
\begin{table}[!htbp]
\centering\small
\caption{Simulation budgets per backbone and method. Each task receives 5,000 updates; each seen task is evaluated in 50 episodes under each of three evaluation seeds after every collection.}\label{tab:app-suite-budgets}
\begin{tabular}{@{}lrrrr@{}}\toprule
Suite & Tasks & Demos & Updates & Eval. episodes \\ \midrule
LIBERO-10 & 10 & 379 & 50,000 & 8,250 \\
LIBERO-Spatial & 10 & 432 & 50,000 & 8,250 \\
LIBERO-Object & 10 & 454 & 50,000 & 8,250 \\
LIBERO-Goal & 10 & 428 & 50,000 & 8,250 \\
Meta-World Easy & 28 & 1396 & 140,000 & 60,900 \\
Meta-World Medium & 11 & 525 & 55,000 & 9,900 \\
Meta-World Hard & 6 & 296 & 30,000 & 3,150 \\
Meta-World Very Hard & 5 & 248 & 25,000 & 2,250 \\
\bottomrule\end{tabular}
\end{table}

%% file: appendix/generated/task_orders.tex
\begin{table}[!htbp]\centering\scriptsize
\caption{Task order for LIBERO. Indices restart within each suite.}
\begin{tabular}{@{}rp{.41\linewidth}rp{.41\linewidth}@{}}\toprule
\multicolumn{4}{l}{\textbf{LIBERO-10}} \\ \midrule
1 & put both the alphabet soup and the tomato sauce in the basket & 6 & pick up the book and place it in the back compartment of the caddy \\
2 & put both the cream cheese box and the butter in the basket & 7 & put the white mug on the plate and put the chocolate pudding to the right of the plate \\
3 & turn on the stove and put the moka pot on it & 8 & put both the alphabet soup and the cream cheese box in the basket \\
4 & put the black bowl in the bottom drawer of the cabinet and close it & 9 & put both moka pots on the stove \\
5 & put the white mug on the left plate and put the yellow and white mug on the right plate & 10 & put the yellow and white mug in the microwave and close it \\
\multicolumn{4}{l}{\textbf{LIBERO-Spatial}} \\ \midrule
1 & pick up the black bowl between the plate and the ramekin and place it on the plate & 6 & pick up the black bowl on the ramekin and place it on the plate \\
2 & pick up the black bowl next to the ramekin and place it on the plate & 7 & pick up the black bowl next to the cookie box and place it on the plate \\
3 & pick up the black bowl from table center and place it on the plate & 8 & pick up the black bowl on the stove and place it on the plate \\
4 & pick up the black bowl on the cookie box and place it on the plate & 9 & pick up the black bowl next to the plate and place it on the plate \\
5 & pick up the black bowl in the top drawer of the wooden cabinet and place it on the plate & 10 & pick up the black bowl on the wooden cabinet and place it on the plate \\
\multicolumn{4}{l}{\textbf{LIBERO-Object}} \\ \midrule
1 & pick up the alphabet soup and place it in the basket & 6 & pick up the tomato sauce and place it in the basket \\
2 & pick up the cream cheese and place it in the basket & 7 & pick up the butter and place it in the basket \\
3 & pick up the salad dressing and place it in the basket & 8 & pick up the milk and place it in the basket \\
4 & pick up the bbq sauce and place it in the basket & 9 & pick up the chocolate pudding and place it in the basket \\
5 & pick up the ketchup and place it in the basket & 10 & pick up the orange juice and place it in the basket \\
\multicolumn{4}{l}{\textbf{LIBERO-Goal}} \\ \midrule
1 & open the middle drawer of the cabinet & 6 & push the plate to the front of the stove \\
2 & put the bowl on the stove & 7 & put the cream cheese in the bowl \\
3 & put the wine bottle on top of the cabinet & 8 & turn on the stove \\
4 & open the top drawer and put the bowl inside & 9 & put the bowl on the plate \\
5 & put the bowl on top of the cabinet & 10 & put the wine bottle on the rack \\
\bottomrule\end{tabular}
\end{table}
\begin{table}[!htbp]\centering\scriptsize
\caption{Task order for Meta-World. Indices restart within each suite.}
\begin{tabular}{@{}rp{.41\linewidth}rp{.41\linewidth}@{}}\toprule
\multicolumn{4}{l}{\textbf{Meta-World Easy}} \\ \midrule
1 & Press a button & 15 & Press a handle down \\
2 & Press a button from the top & 16 & Press a handle down sideways \\
3 & Bypass a wall and press a button from the top & 17 & Pull a handle up \\
4 & Bypass a wall and press a button & 18 & Pull a handle up sideways \\
5 & Push a button on the coffee machine & 19 & Pull a lever down 90 degrees \\
6 & Rotate a dial 180 degrees & 20 & Slide a plate into a cabinet \\
7 & Close a door with a revolving joint & 21 & Get a plate from the cabinet \\
8 & Lock the door by rotating the lock clockwise & 22 & Get a plate from the cabinet sideways \\
9 & Open a door with a revolving joint & 23 & Slide a plate into a cabinet sideways \\
10 & Unlock the door by rotating the lock counter-clockwise & 24 & Reach a goal position \\
11 & Push and close a drawer & 25 & Bypass a wall and reach a goal \\
12 & Open a drawer & 26 & Push and close a window \\
13 & Rotate the faucet clockwise & 27 & Push and open a window \\
14 & Rotate the faucet counter-clockwise & 28 & Unplug a peg sideways \\
\multicolumn{4}{l}{\textbf{Meta-World Medium}} \\ \midrule
1 & Dunk the basketball into the basket & 7 & Insert a peg sideways \\
2 & Grasp the puck from one bin and place it into another bin & 8 & Bypass a wall and push a puck to a goal \\
3 & Grasp the cover and close the box with it & 9 & Kick a soccer into the goal \\
4 & Pull a mug from a coffee machine & 10 & Sweep a puck off the table \\
5 & Push a mug under a coffee machine & 11 & Sweep a puck into a hole \\
6 & Hammer a screw on the wall &  &  \\
\multicolumn{4}{l}{\textbf{Meta-World Hard}} \\ \midrule
1 & Pick up a nut and place it onto a peg & 4 & Pick and place a puck to a goal \\
2 & Insert the gripper into a hole & 5 & Push the puck to a goal \\
3 & Pick up a puck from a hole & 6 & Push the puck to a goal \\
\multicolumn{4}{l}{\textbf{Meta-World Very Hard}} \\ \midrule
1 & Pick and place a puck onto a shelf & 4 & Grasp a stick and push a box using the stick \\
2 & Pick a nut out of a peg & 5 & Pick a puck, bypass a wall and place the puck \\
3 & Grasp a stick and pull a box with the stick &  &  \\
\bottomrule\end{tabular}
\end{table}

%% file: appendix/generated/main_figures.tex
\begin{figure}[!htbp]
\centering
\includegraphics[width=\linewidth,height=0.255\textheight,keepaspectratio]{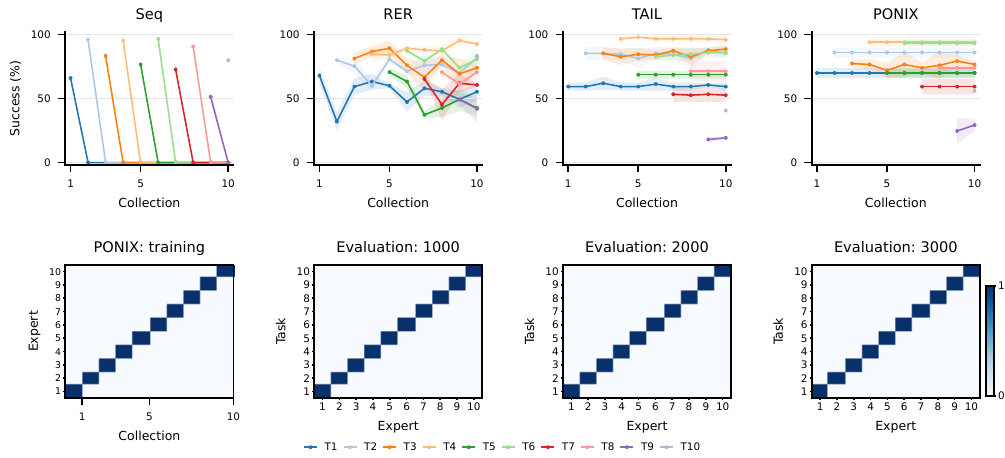}
\caption{\textbf{GR00T on LIBERO-10.}}\label{fig:app-main-groot-libero_10}
\end{figure}

\begin{figure}[!htbp]
\centering
\includegraphics[width=\linewidth,height=0.255\textheight,keepaspectratio]{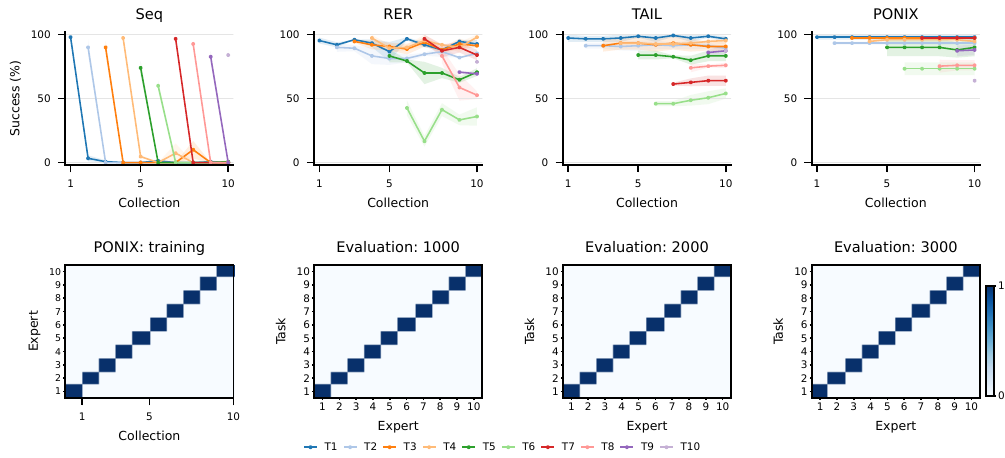}
\caption{\textbf{GR00T on LIBERO-Spatial.}}\label{fig:app-main-groot-libero_spatial}
\end{figure}

\begin{figure}[!htbp]
\centering
\includegraphics[width=\linewidth,height=0.255\textheight,keepaspectratio]{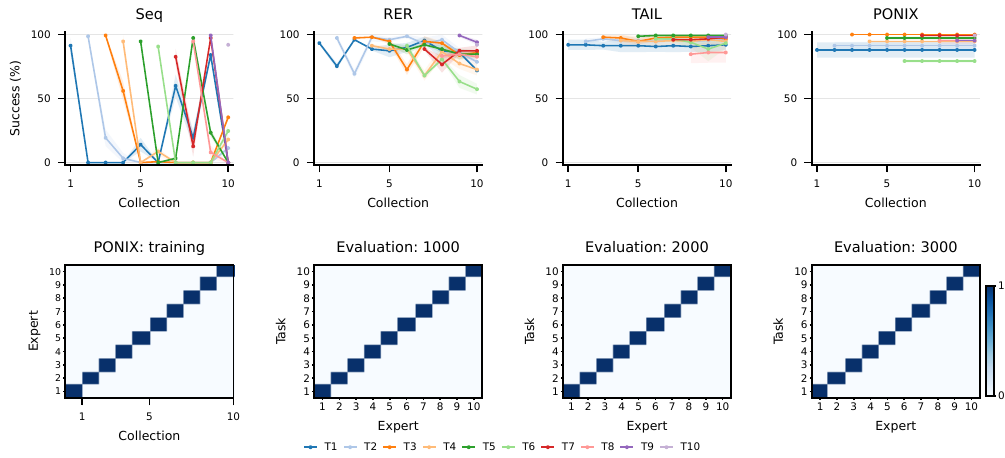}
\caption{\textbf{GR00T on LIBERO-Object.}}\label{fig:app-main-groot-libero_object}
\end{figure}

\begin{figure}[!htbp]
\centering
\includegraphics[width=\linewidth,height=0.255\textheight,keepaspectratio]{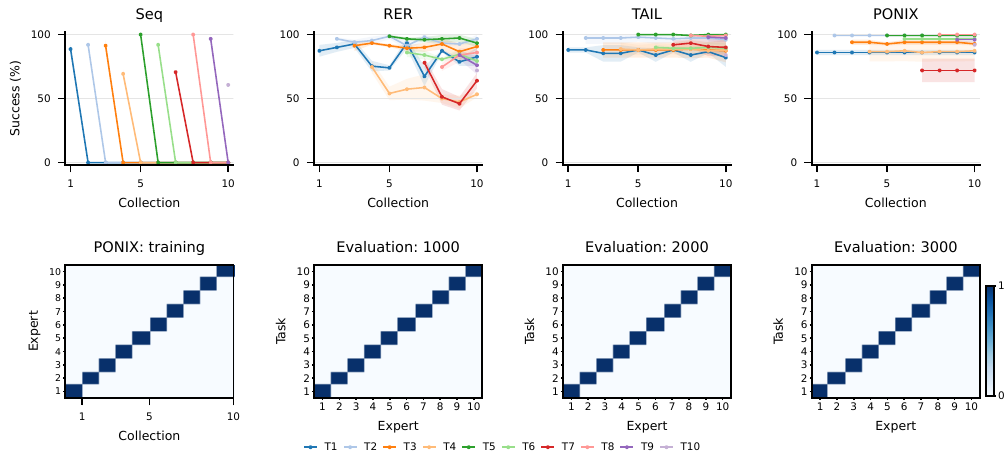}
\caption{\textbf{GR00T on LIBERO-Goal.}}\label{fig:app-main-groot-libero_goal}
\end{figure}

\begin{figure}[!htbp]
\centering
\includegraphics[width=\linewidth,height=0.255\textheight,keepaspectratio]{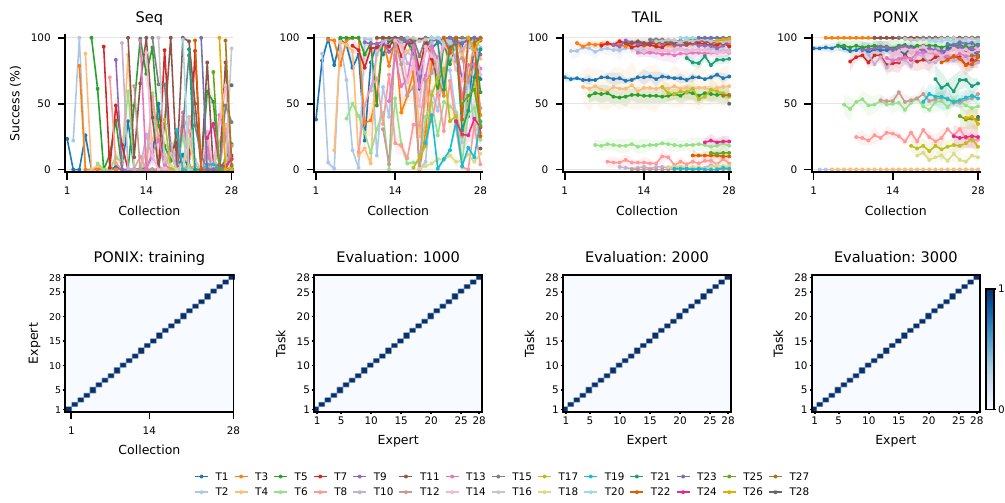}
\caption{\textbf{GR00T on Meta-World Easy.}}\label{fig:app-main-groot-easy}
\end{figure}

\begin{figure}[!htbp]
\centering
\includegraphics[width=\linewidth,height=0.255\textheight,keepaspectratio]{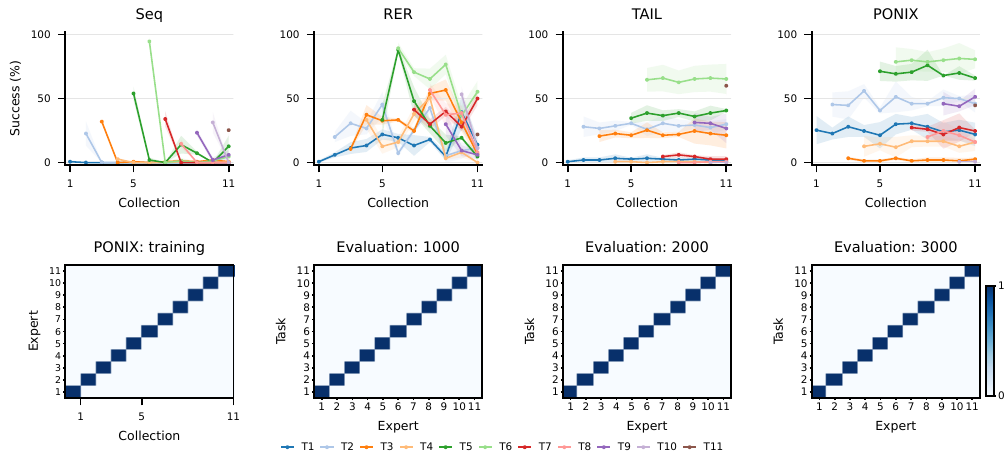}
\caption{\textbf{GR00T on Meta-World Medium.}}\label{fig:app-main-groot-medium}
\end{figure}

\begin{figure}[!htbp]
\centering
\includegraphics[width=\linewidth,height=0.255\textheight,keepaspectratio]{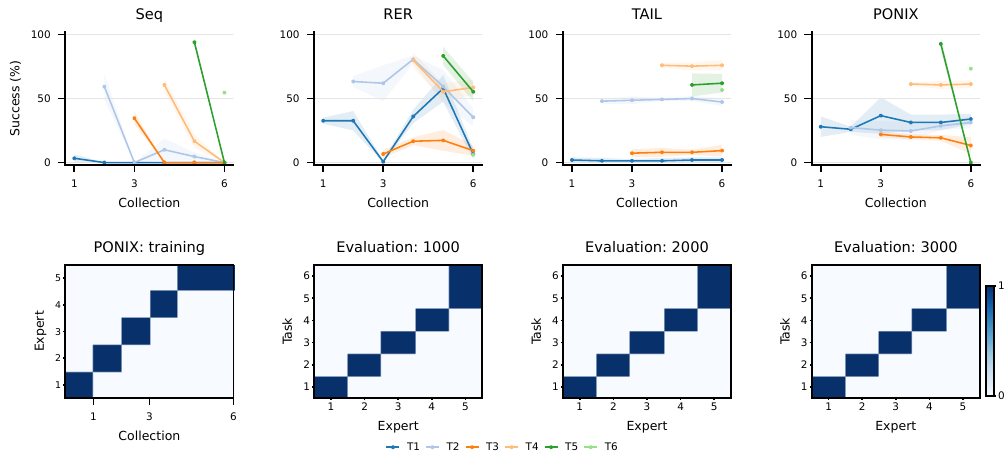}
\caption{\textbf{GR00T on Meta-World Hard.}}\label{fig:app-main-groot-hard}
\end{figure}

\begin{figure}[!htbp]
\centering
\includegraphics[width=\linewidth,height=0.255\textheight,keepaspectratio]{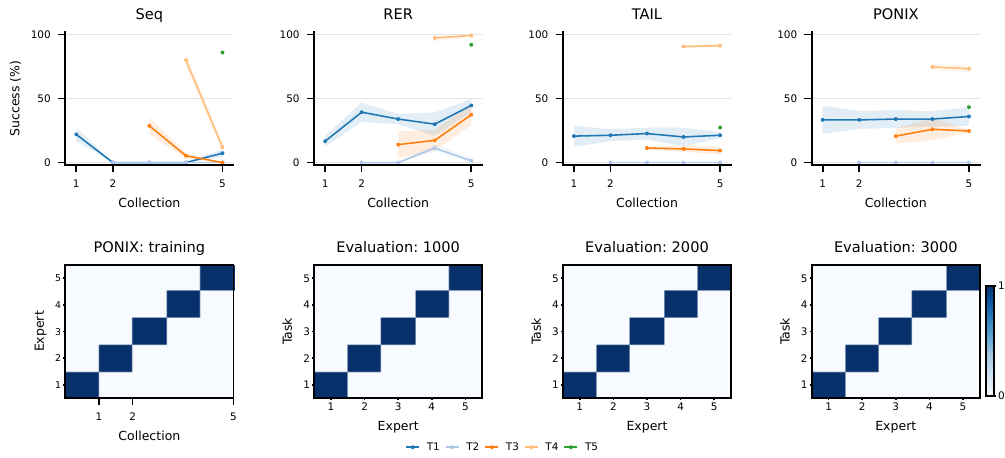}
\caption{\textbf{GR00T on Meta-World Very Hard.}}\label{fig:app-main-groot-very_hard}
\end{figure}

\begin{figure}[!htbp]
\centering
\includegraphics[width=\linewidth,height=0.255\textheight,keepaspectratio]{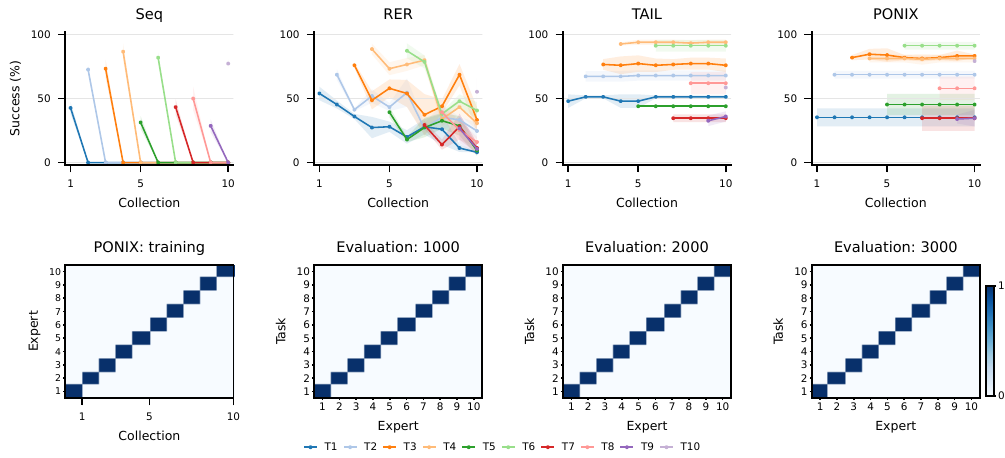}
\caption{\textbf{$\pi_0$ on LIBERO-10.}}\label{fig:app-main-pi0-libero_10}
\end{figure}

\begin{figure}[!htbp]
\centering
\includegraphics[width=\linewidth,height=0.255\textheight,keepaspectratio]{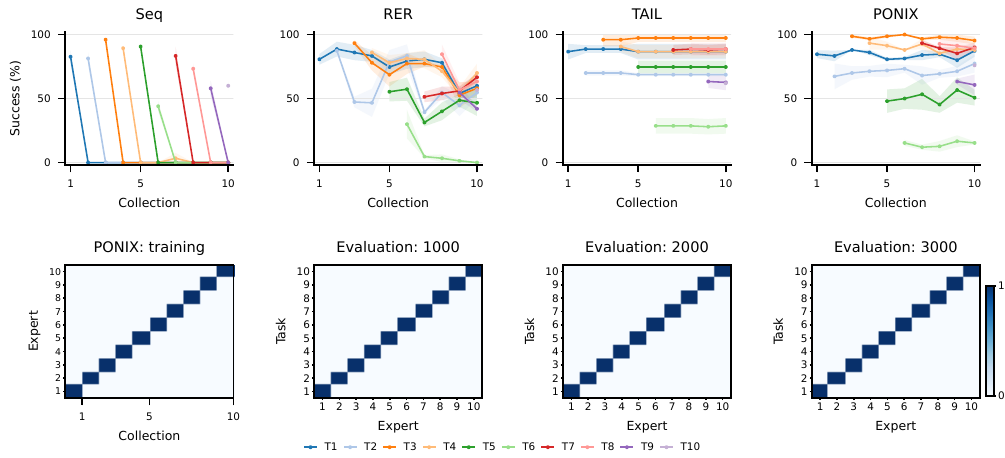}
\caption{\textbf{$\pi_0$ on LIBERO-Spatial.}}\label{fig:app-main-pi0-libero_spatial}
\end{figure}

\begin{figure}[!htbp]
\centering
\includegraphics[width=\linewidth,height=0.255\textheight,keepaspectratio]{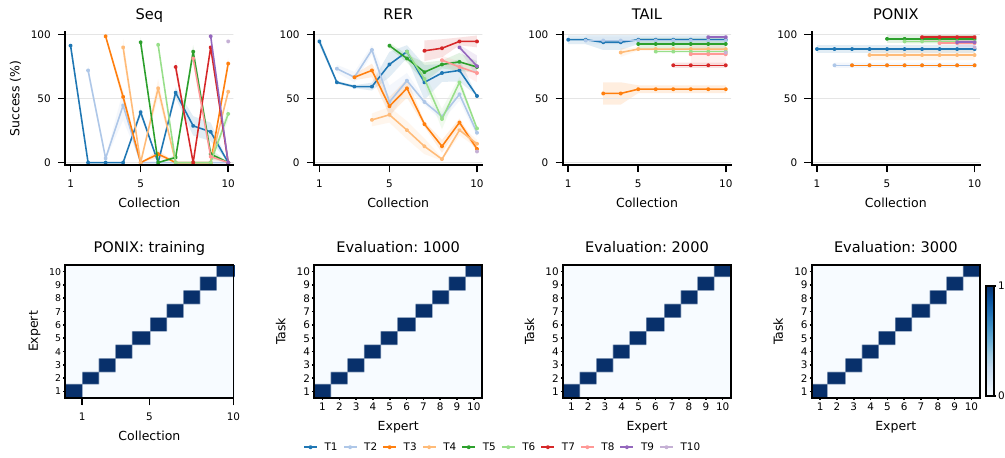}
\caption{\textbf{$\pi_0$ on LIBERO-Object.}}\label{fig:app-main-pi0-libero_object}
\end{figure}

\begin{figure}[!htbp]
\centering
\includegraphics[width=\linewidth,height=0.255\textheight,keepaspectratio]{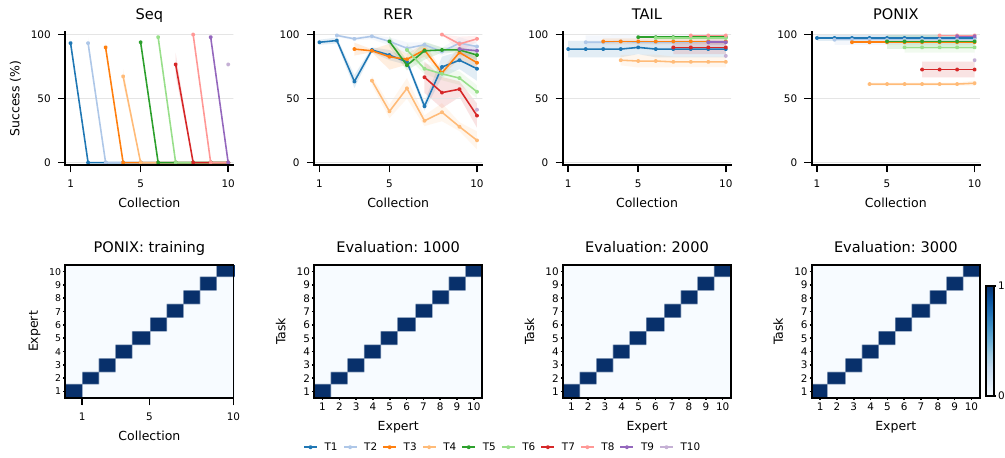}
\caption{\textbf{$\pi_0$ on LIBERO-Goal.}}\label{fig:app-main-pi0-libero_goal}
\end{figure}

\begin{figure}[!htbp]
\centering
\includegraphics[width=\linewidth,height=0.255\textheight,keepaspectratio]{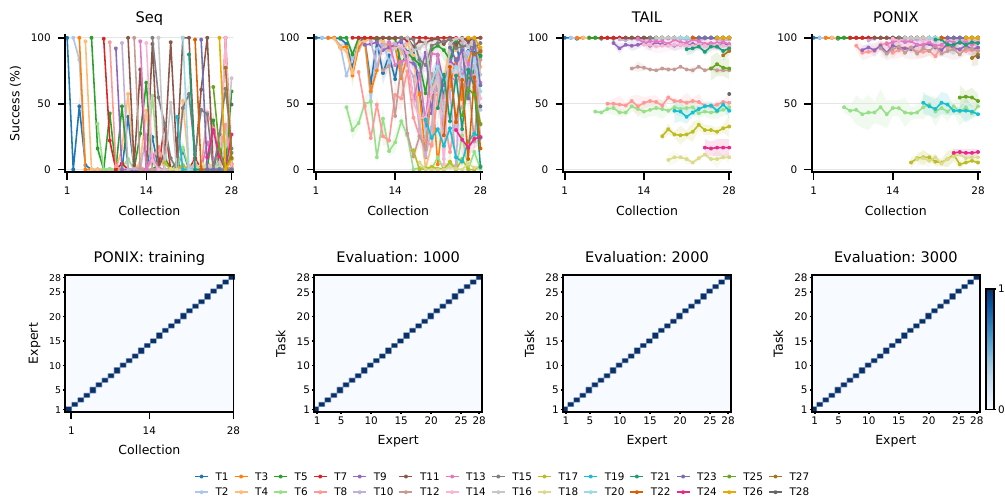}
\caption{\textbf{$\pi_0$ on Meta-World Easy.}}\label{fig:app-main-pi0-easy}
\end{figure}

\begin{figure}[!htbp]
\centering
\includegraphics[width=\linewidth,height=0.255\textheight,keepaspectratio]{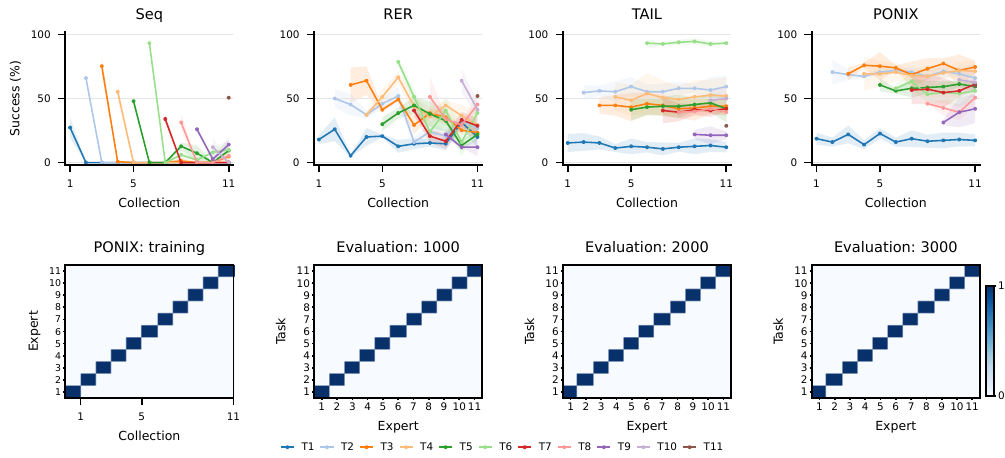}
\caption{\textbf{$\pi_0$ on Meta-World Medium.}}\label{fig:app-main-pi0-medium}
\end{figure}

\begin{figure}[!htbp]
\centering
\includegraphics[width=\linewidth,height=0.255\textheight,keepaspectratio]{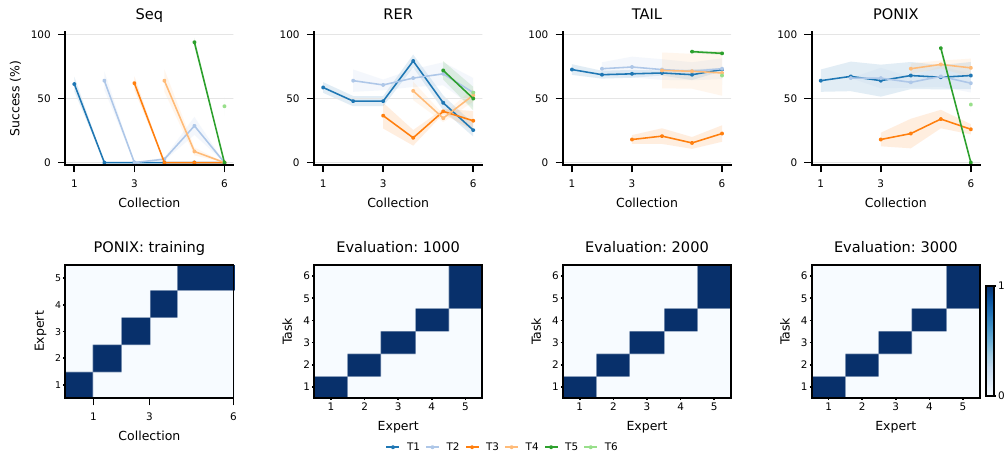}
\caption{\textbf{$\pi_0$ on Meta-World Hard.}}\label{fig:app-main-pi0-hard}
\end{figure}

\begin{figure}[!htbp]
\centering
\includegraphics[width=\linewidth,height=0.255\textheight,keepaspectratio]{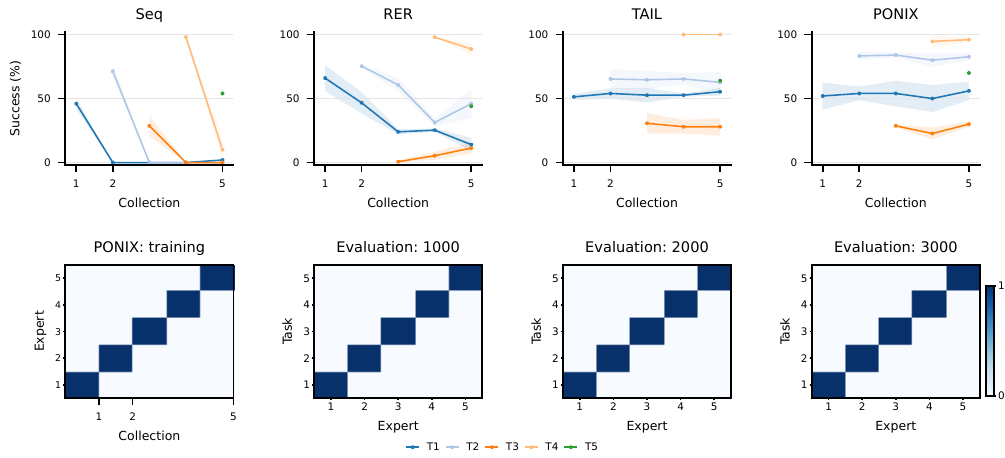}
\caption{\textbf{$\pi_0$ on Meta-World Very Hard.}}\label{fig:app-main-pi0-very_hard}
\end{figure}

\begin{figure}[!htbp]
\centering
\includegraphics[width=\linewidth,height=0.255\textheight,keepaspectratio]{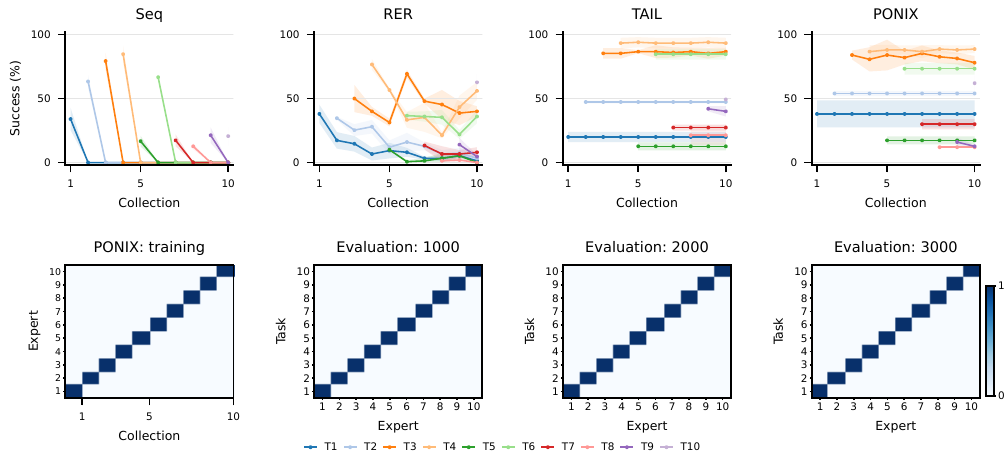}
\caption{\textbf{SmolVLA on LIBERO-10.}}\label{fig:app-main-smolvla-libero_10}
\end{figure}

\begin{figure}[!htbp]
\centering
\includegraphics[width=\linewidth,height=0.255\textheight,keepaspectratio]{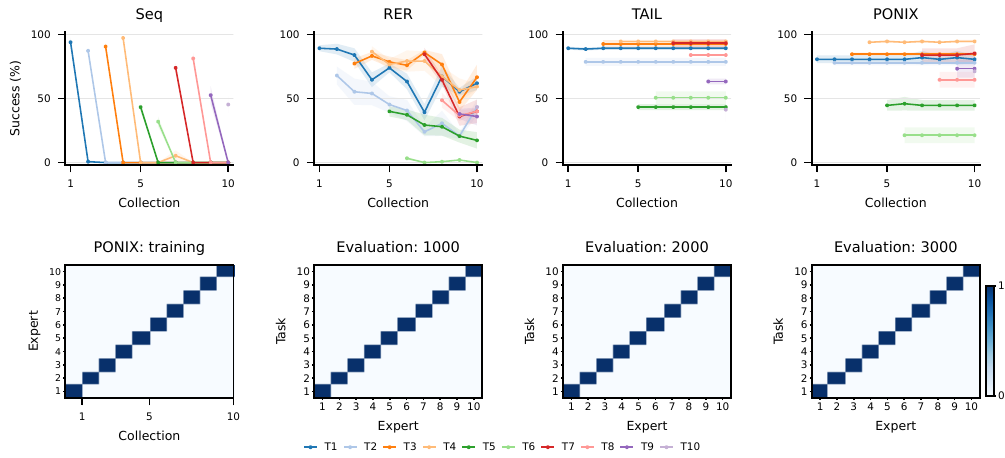}
\caption{\textbf{SmolVLA on LIBERO-Spatial.}}\label{fig:app-main-smolvla-libero_spatial}
\end{figure}

\begin{figure}[!htbp]
\centering
\includegraphics[width=\linewidth,height=0.255\textheight,keepaspectratio]{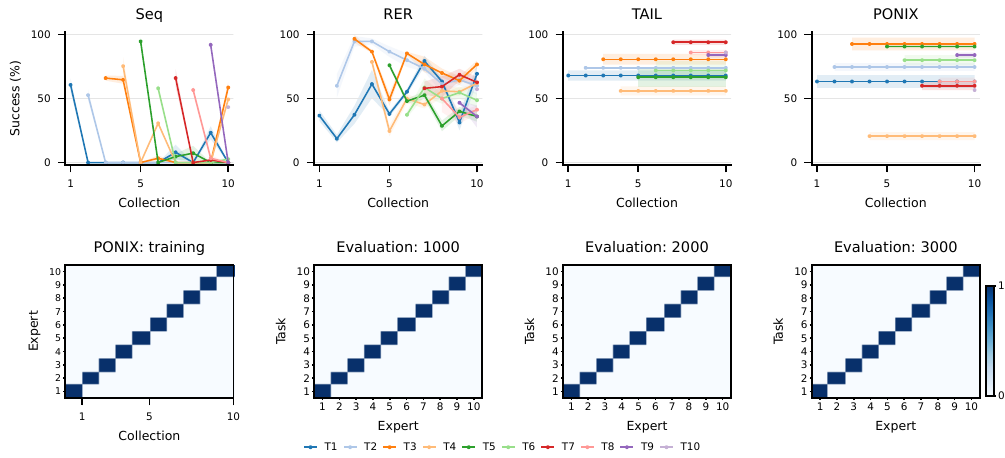}
\caption{\textbf{SmolVLA on LIBERO-Object.}}\label{fig:app-main-smolvla-libero_object}
\end{figure}

\begin{figure}[!htbp]
\centering
\includegraphics[width=\linewidth,height=0.255\textheight,keepaspectratio]{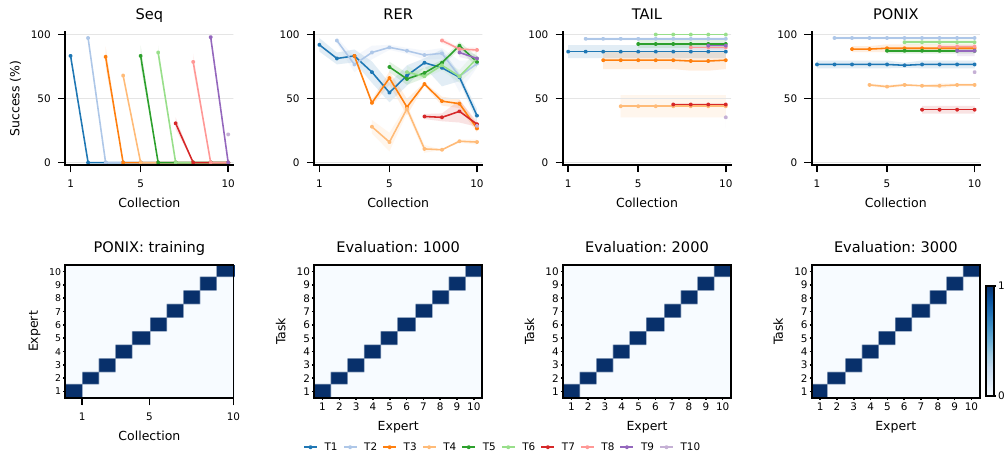}
\caption{\textbf{SmolVLA on LIBERO-Goal.}}\label{fig:app-main-smolvla-libero_goal}
\end{figure}

\begin{figure}[!htbp]
\centering
\includegraphics[width=\linewidth,height=0.255\textheight,keepaspectratio]{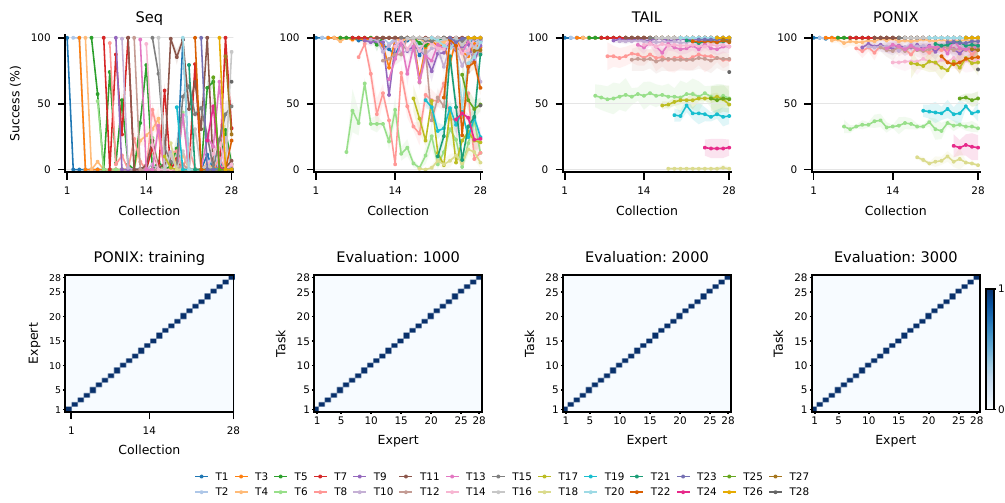}
\caption{\textbf{SmolVLA on Meta-World Easy.}}\label{fig:app-main-smolvla-easy}
\end{figure}

\begin{figure}[!htbp]
\centering
\includegraphics[width=\linewidth,height=0.255\textheight,keepaspectratio]{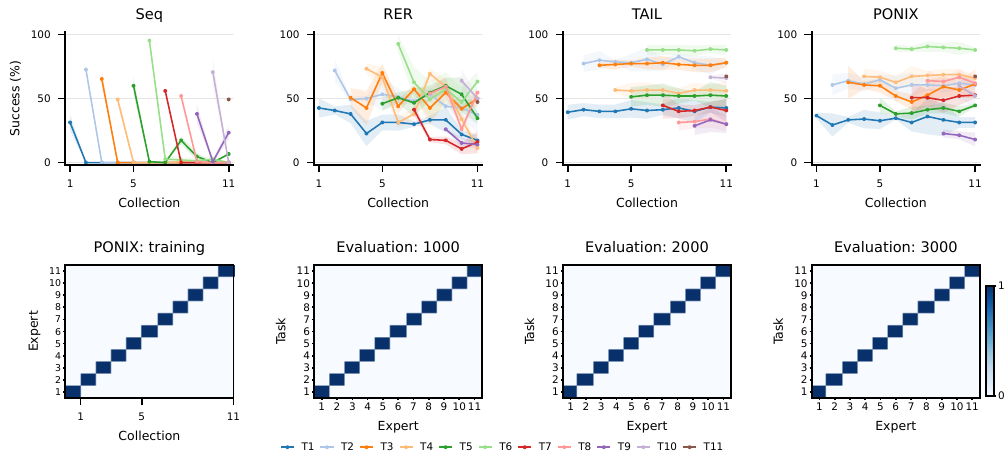}
\caption{\textbf{SmolVLA on Meta-World Medium.}}\label{fig:app-main-smolvla-medium}
\end{figure}

\begin{figure}[!htbp]
\centering
\includegraphics[width=\linewidth,height=0.255\textheight,keepaspectratio]{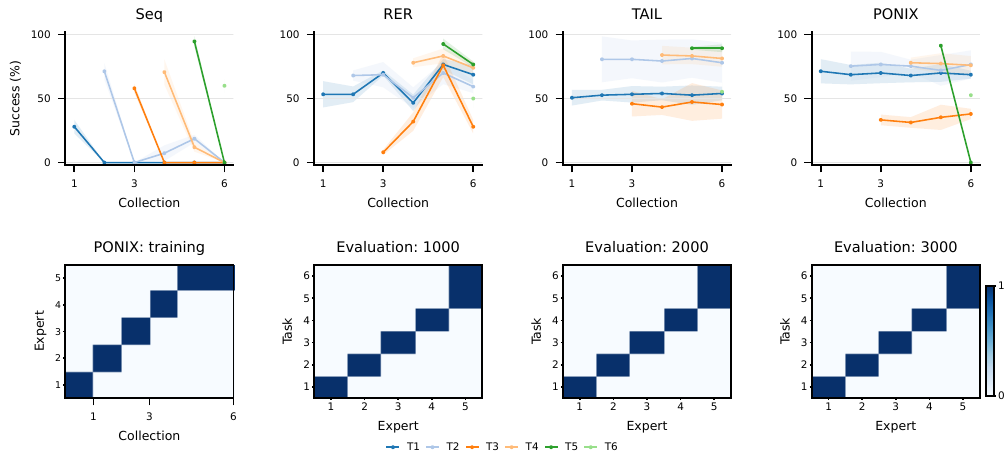}
\caption{\textbf{SmolVLA on Meta-World Hard.}}\label{fig:app-main-smolvla-hard}
\end{figure}

\begin{figure}[!htbp]
\centering
\includegraphics[width=\linewidth,height=0.255\textheight,keepaspectratio]{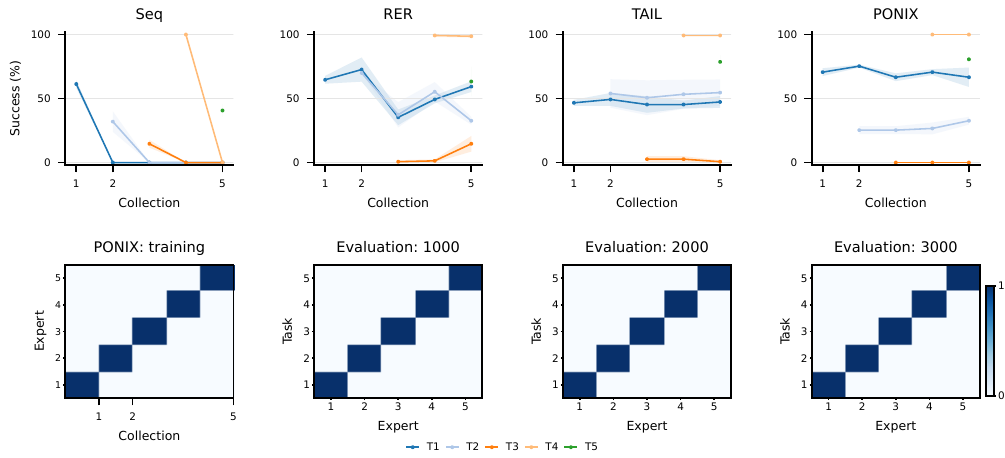}
\caption{\textbf{SmolVLA on Meta-World Very Hard.}}\label{fig:app-main-smolvla-very_hard}
\end{figure}

%% file: tables/main-results-final-sr.tex
\begin{table}[!ht]
\centering

\begingroup\small
\setlength{\tabcolsep}{3pt}
\renewcommand{\arraystretch}{1.25}
\setlength{\arrayrulewidth}{0.2pt}
\begin{adjustbox}{max width=\linewidth}
\begin{tabular}{@{}clc@{\hspace{8pt}}c@{\hspace{8pt}}c@{\hspace{8pt}}c@{}}
\toprule
\multirow[c]{3}{*}[-1.2ex]{Model} & \multicolumn{1}{c}{\multirow[c]{3}{*}[-1.2ex]{Method}} & \multicolumn{4}{c}{LIBERO} \\
\cmidrule(lr){3-6}
 & & \multicolumn{1}{c}{10} & \multicolumn{1}{c}{Spatial} & \multicolumn{1}{c}{Object} & \multicolumn{1}{c}{Goal} \\
\cmidrule(lr){3-3} \cmidrule(lr){4-4} \cmidrule(lr){5-5} \cmidrule(lr){6-6}
 & & Final SR $\uparrow$ & Final SR $\uparrow$ & Final SR $\uparrow$ & Final SR $\uparrow$ \\
\midrule
\multirow[c]{4}{*}[-0.6ex]{GR00T} & \textcolor[gray]{0.45}{TAIL} & \textcolor[gray]{0.45}{66.8 \textpm{} 2.6} & \textcolor[gray]{0.45}{82.4 \textpm{} 1.4} & \textcolor[gray]{0.45}{\textbf{95.4 \textpm{} 1.1}} & \textcolor[gray]{0.45}{91.3 \textpm{} 1.2} \\
\noalign{\vskip2pt}
\cdashline{2-6}[1pt/2pt]
\noalign{\vskip2pt}
 & RER & 68.4 \textpm{} 3.3 & 75.9 \textpm{} 1.3 & 80.7 \textpm{} 0.4 & 79.4 \textpm{} 0.8 \\
 & Seq & 8.0 \textpm{} 0.4 & 8.5 \textpm{} 0.5 & 18.1 \textpm{} 0.8 & 6.1 \textpm{} 0.1 \\
 & \PONIX{} & \textbf{70.9 \textpm{} 1.1} & \textbf{87.2 \textpm{} 1.2} & 94.0 \textpm{} 0.6 & \textbf{92.1 \textpm{} 1.4} \\
\midrule[0.25pt]
\addlinespace[2pt]
\multirow[c]{4}{*}[-0.6ex]{$\pi_0$} & \textcolor[gray]{0.45}{TAIL} & \textcolor[gray]{0.45}{\textbf{61.6 \textpm{} 1.4}} & \textcolor[gray]{0.45}{\textbf{74.5 \textpm{} 1.3}} & \textcolor[gray]{0.45}{86.1 \textpm{} 1.0} & \textcolor[gray]{0.45}{\textbf{91.8 \textpm{} 0.8}} \\
\noalign{\vskip2pt}
\cdashline{2-6}[1pt/2pt]
\noalign{\vskip2pt}
 & RER & 24.0 \textpm{} 2.3 & 51.8 \textpm{} 1.6 & 45.1 \textpm{} 1.4 & 66.1 \textpm{} 2.4 \\
 & Seq & 7.7 \textpm{} 0.3 & 6.0 \textpm{} 0.3 & 26.5 \textpm{} 1.1 & 7.7 \textpm{} 0.3 \\
 & \PONIX{} & 61.2 \textpm{} 2.3 & 73.0 \textpm{} 1.6 & \textbf{89.1 \textpm{} 0.6} & 88.5 \textpm{} 2.2 \\
\midrule[0.25pt]
\addlinespace[2pt]
\multirow[c]{4}{*}[-0.6ex]{SmolVLA} & \textcolor[gray]{0.45}{TAIL} & \textcolor[gray]{0.45}{\textbf{48.3 \textpm{} 0.7}} & \textcolor[gray]{0.45}{\textbf{73.1 \textpm{} 1.4}} & \textcolor[gray]{0.45}{\textbf{76.7 \textpm{} 1.4}} & \textcolor[gray]{0.45}{76.2 \textpm{} 1.7} \\
\noalign{\vskip2pt}
\cdashline{2-6}[1pt/2pt]
\noalign{\vskip2pt}
 & RER & 21.2 \textpm{} 0.2 & 40.8 \textpm{} 1.7 & 55.0 \textpm{} 1.4 & 54.5 \textpm{} 1.6 \\
 & Seq & 2.1 \textpm{} 0.7 & 4.5 \textpm{} 0.6 & 15.4 \textpm{} 0.5 & 2.2 \textpm{} 0.0 \\
 & \PONIX{} & 46.6 \textpm{} 2.1 & 69.9 \textpm{} 1.2 & 68.6 \textpm{} 1.2 & \textbf{79.5 \textpm{} 1.1} \\
\midrule
\addlinespace[3pt]
 & & \multicolumn{4}{c}{Meta-World} \\
\cmidrule(lr){3-6}
 & & \multicolumn{1}{c}{Easy} & \multicolumn{1}{c}{Medium} & \multicolumn{1}{c}{Hard} & \multicolumn{1}{c}{Very Hard} \\
\cmidrule(lr){3-3} \cmidrule(lr){4-4} \cmidrule(lr){5-5} \cmidrule(lr){6-6}
 & & Final SR $\uparrow$ & Final SR $\uparrow$ & Final SR $\uparrow$ & Final SR $\uparrow$ \\
\midrule
\multirow[c]{4}{*}[-0.6ex]{GR00T} & \textcolor[gray]{0.45}{TAIL} & \textcolor[gray]{0.45}{59.0 \textpm{} 0.2} & \textcolor[gray]{0.45}{22.7 \textpm{} 1.0} & \textcolor[gray]{0.45}{\textbf{42.2 \textpm{} 2.7}} & \textcolor[gray]{0.45}{29.9 \textpm{} 1.4} \\
\noalign{\vskip2pt}
\cdashline{2-6}[1pt/2pt]
\noalign{\vskip2pt}
 & RER & 62.6 \textpm{} 2.0 & 17.2 \textpm{} 0.5 & 28.6 \textpm{} 1.6 & \textbf{54.9 \textpm{} 2.3} \\
 & Seq & 10.2 \textpm{} 0.3 & 4.5 \textpm{} 1.3 & 9.1 \textpm{} 0.2 & 21.1 \textpm{} 0.8 \\
 & \PONIX{} & \textbf{63.7 \textpm{} 0.5} & \textbf{33.7 \textpm{} 2.4} & 35.6 \textpm{} 2.5 & 35.5 \textpm{} 2.7 \\
\midrule[0.25pt]
\addlinespace[2pt]
\multirow[c]{4}{*}[-0.6ex]{$\pi_0$} & \textcolor[gray]{0.45}{TAIL} & \textcolor[gray]{0.45}{81.2 \textpm{} 0.9} & \textcolor[gray]{0.45}{44.0 \textpm{} 4.0} & \textcolor[gray]{0.45}{\textbf{65.3 \textpm{} 4.4}} & \textcolor[gray]{0.45}{62.0 \textpm{} 2.1} \\
\noalign{\vskip2pt}
\cdashline{2-6}[1pt/2pt]
\noalign{\vskip2pt}
 & RER & 56.0 \textpm{} 0.6 & 30.8 \textpm{} 3.4 & 45.0 \textpm{} 2.0 & 40.8 \textpm{} 3.2 \\
 & Seq & 9.7 \textpm{} 0.7 & 8.5 \textpm{} 1.1 & 7.3 \textpm{} 1.2 & 13.2 \textpm{} 0.4 \\
 & \PONIX{} & \textbf{82.4 \textpm{} 0.6} & \textbf{56.5 \textpm{} 3.3} & 45.9 \textpm{} 3.8 & \textbf{66.9 \textpm{} 3.0} \\
\midrule[0.25pt]
\addlinespace[2pt]
\multirow[c]{4}{*}[-0.6ex]{SmolVLA} & \textcolor[gray]{0.45}{TAIL} & \textcolor[gray]{0.45}{\textbf{83.2 \textpm{} 0.7}} & \textcolor[gray]{0.45}{\textbf{57.2 \textpm{} 2.6}} & \textcolor[gray]{0.45}{\textbf{67.2 \textpm{} 7.7}} & \textcolor[gray]{0.45}{\textbf{56.1 \textpm{} 2.4}} \\
\noalign{\vskip2pt}
\cdashline{2-6}[1pt/2pt]
\noalign{\vskip2pt}
 & RER & 73.7 \textpm{} 1.0 & 36.0 \textpm{} 1.2 & 59.4 \textpm{} 4.2 & 53.7 \textpm{} 3.7 \\
 & Seq & 10.9 \textpm{} 0.3 & 7.2 \textpm{} 0.9 & 10.0 \textpm{} 0.9 & 8.1 \textpm{} 1.0 \\
 & \PONIX{} & 82.8 \textpm{} 1.0 & 54.9 \textpm{} 1.6 & 52.0 \textpm{} 3.8 & 56.0 \textpm{} 1.6 \\
\bottomrule
\end{tabular}\end{adjustbox}
\endgroup

\caption{\textbf{Final success rate on LIBERO and Meta-World.} For each evaluation seed, final SR averages task success rates at the checkpoint after the last collection. Cells show mean $\pm$ sample standard deviation across evaluation seeds 1000, 2000, and 3000 using the same trained checkpoints, in percent. Gray rows denote oracle-task-ID TAIL. Bold indicates the best displayed mean within each backbone and suite, including ties.}
\label{tab:main-results-final-sr}
\end{table}

%% file: appendix/split.tex
\section{Paraphrased Task Revisitation}
\label{app:split}

\subsection{Protocol and Demonstrations}
We use SmolVLA and the same LIBERO task order as in the main experiment.
For each task, eligible trajectories are sorted and divided into two disjoint
contiguous groups, assigning an odd remainder to the first group.
We first present every task's first group with its original instruction,
then present every second group in the same order with a paraphrased
instruction. Each visit receives 2,500 updates: 20 collections and
50,000 total updates per suite. Table~\ref{tab:app-split-counts} gives
demonstration counts.

At every collection end, all previously encountered underlying tasks are
evaluated for 50 episodes with evaluation seed 1000. This gives
$50(55+100)=7,750$ evaluation episodes per suite and method. During the
second pass, all ten tasks are evaluated at each checkpoint.

TAIL uses the instruction as its adapter label. Each second-visit paraphrase
introduces a new label, so it initializes a new adapter and finishes with
20 adapters per suite. Seq and RER continue updating their shared adapter;
\PONIX{} infers reuse or expansion from the incoming batch.
\input{appendix/generated/split_counts}

\subsection{Per-Task Performance, Routing, and Expert Reuse}
Each figure shows task-wise success for all four methods (evaluation seed
1000) above \PONIX{} training activation in 200-update intervals, final
evaluation activation, and expert counts. Blue intensity indicates assignment
fractions from zero to one. Collection-end counts use the last available
\PONIX{} snapshot; baseline counts follow their allocation rules. The gray
line separates the two passes, between collections 10 and 11. \PONIX{}
finishes with ten experts on LIBERO-10, Spatial, and Object, and eleven on Goal.
\input{appendix/generated/split_figures}

%% file: appendix/generated/split_counts.tex
\begin{table}[!htbp]
\centering\small
\caption{Demonstration counts in the two visits. The final column lists first/second-visit counts in task order; no trajectory occurs in both visits.}\label{tab:app-split-counts}
\begin{tabular}{@{}lrrp{0.52\linewidth}@{}}\toprule
Suite & First & Second & Counts per task \\ \midrule
LIBERO-10 & 193 & 186 & 17/16, 25/24, 21/20, 18/17, 19/19, 21/20, 18/18, 22/21, 15/14, 17/17 \\
LIBERO-Spatial & 219 & 213 & 23/22, 23/22, 23/23, 22/21, 21/21, 20/19, 23/23, 18/17, 24/23, 22/22 \\
LIBERO-Object & 230 & 224 & 22/22, 23/22, 24/23, 23/23, 23/22, 21/21, 23/22, 23/22, 25/25, 23/22 \\
LIBERO-Goal & 216 & 212 & 22/21, 24/24, 24/23, 18/18, 23/23, 17/16, 20/20, 25/25, 25/24, 18/18 \\
\bottomrule\end{tabular}
\end{table}

%% file: appendix/generated/split_figures.tex
\begin{figure}[!htbp]
\centering
\includegraphics[width=\linewidth,height=0.255\textheight,keepaspectratio]{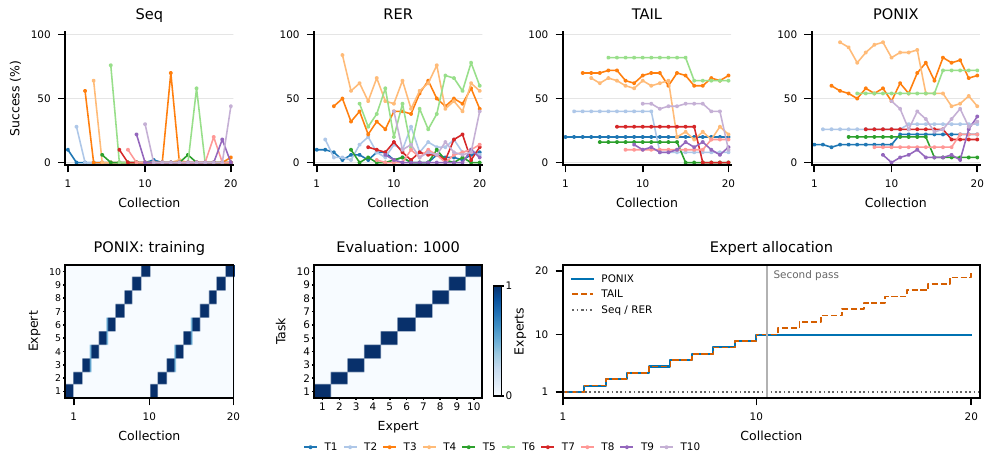}
\caption{\textbf{SmolVLA on LIBERO-10.}}\label{fig:app-split-smolvla-libero_10}
\end{figure}

\begin{figure}[!htbp]
\centering
\includegraphics[width=\linewidth,height=0.255\textheight,keepaspectratio]{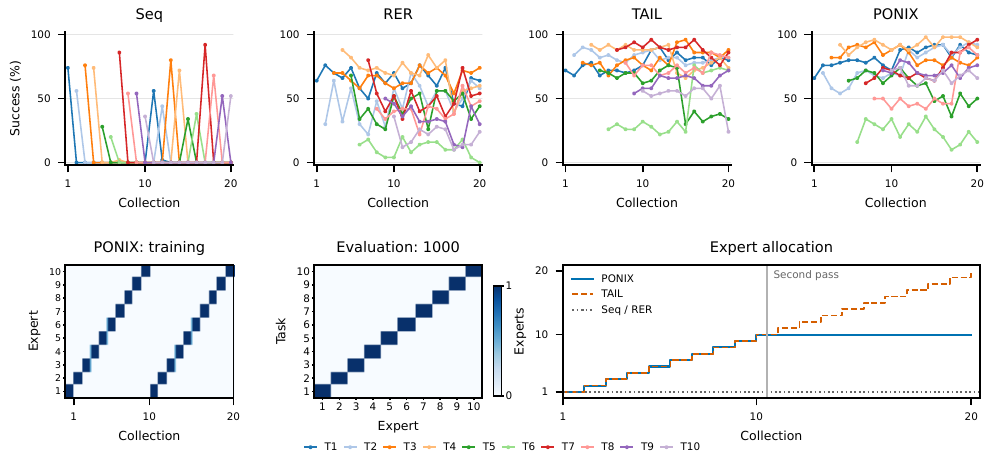}
\caption{\textbf{SmolVLA on LIBERO-Spatial.}}\label{fig:app-split-smolvla-libero_spatial}
\end{figure}

\begin{figure}[!htbp]
\centering
\includegraphics[width=\linewidth,height=0.255\textheight,keepaspectratio]{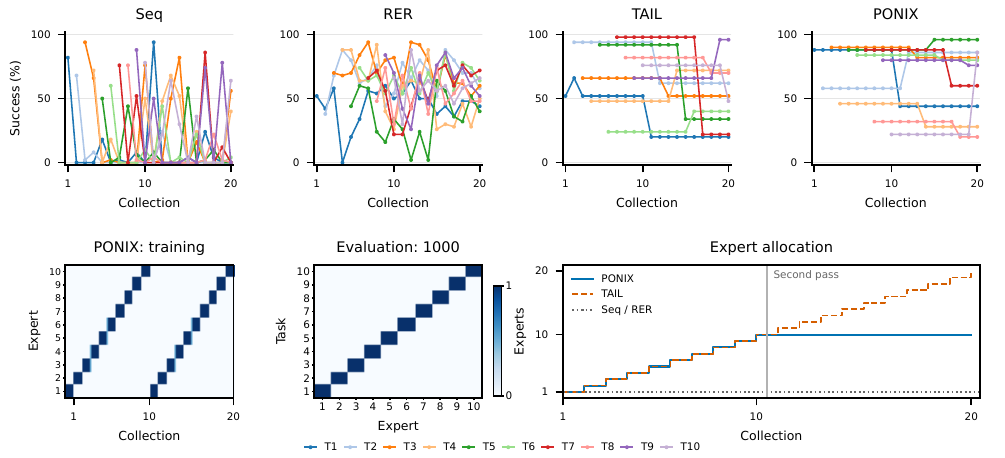}
\caption{\textbf{SmolVLA on LIBERO-Object.}}\label{fig:app-split-smolvla-libero_object}
\end{figure}

\begin{figure}[!htbp]
\centering
\includegraphics[width=\linewidth,height=0.255\textheight,keepaspectratio]{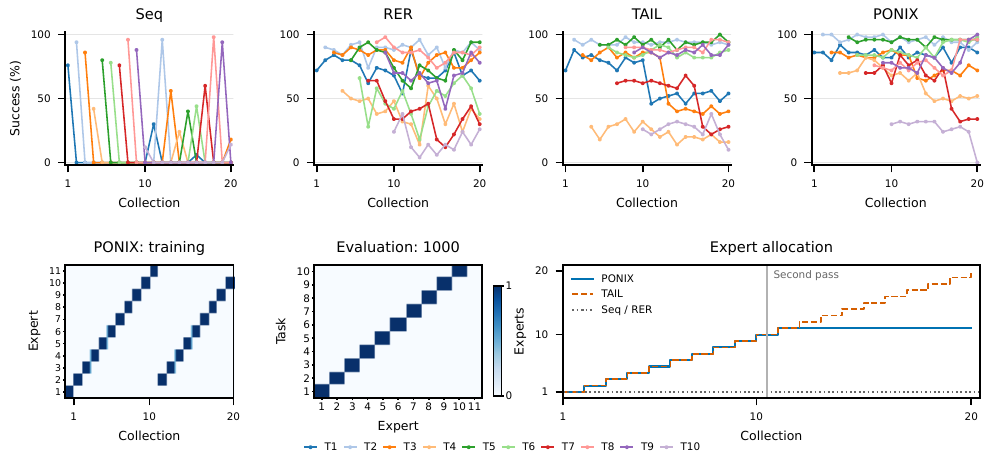}
\caption{\textbf{SmolVLA on LIBERO-Goal.}}\label{fig:app-split-smolvla-libero_goal}
\end{figure}

%% file: appendix/real.tex
\section{Real-Robot Experiments}
\label{app:real}

\subsection{Demonstrations and Execution Settings}
We train SmolVLA with \PONIX{} on 200 demonstrations covering four latent
tasks in six collections (Table~\ref{tab:app-real-tasks}). Collections 1 and 4
share the pen task with different instructions; collections 3 and 5 repeat
the orange task with the same instruction. Collections 2 and 6 share an
instruction but require different manipulation skills: placing a tape
dispenser into an open bowl (tape1), and opening a bowl lid before placing
a tape roll inside (tape2).
\input{appendix/generated/real_stream}

\begin{table}[!htbp]
\centering\small
\caption{Robot data, training, and asynchronous execution settings. The model's generated chunk size is distinct from the asynchronous execution configuration.}
\label{tab:app-real-settings}
\begin{tabular}{@{}p{.34\linewidth}p{.61\linewidth}@{}}\toprule
Setting & Value \\ \midrule
Robot / policy & SO-101 / SmolVLA with \PONIX{} \\
Training & 5,000 updates per collection; 30,000 total; learning rate $2\times10^{-3}$ \\
Cameras & Front and wrist RGB, $1280\times720$, 30 FPS \\
Policy image preprocessing & Resize with padding to $512\times512$ \\
State / action & Six joint-position channels, including the gripper \\
Routing input & Both camera views and language; first VLM layer; $\lambda=0.1$ \\
Model action generation & 50 actions per chunk, ten denoising steps throughout \\
Async execution: pen, tape1, orange & 10 actions; queue threshold 0.0 \\
Async execution: tape2 & 50 actions; queue threshold 0.5 \\
Evaluation & 20 physical trials per seen collection/checkpoint; 420 trials total \\
\bottomrule\end{tabular}
\end{table}

\input{appendix/generated/real_thumbnails}

\subsection{Success Criteria and Complete Outcomes}
Success requires releasing the object inside the target container. The
orange task additionally requires sliding the box open; tape2 requires
opening the bowl lid and placing the tape roll inside. Opening alone does
not count as success. Table~\ref{tab:app-real-sr} reports all collection-level
outcomes. The main-text curves pool successes and trials from seen
collections of the same latent task at each checkpoint. At the final
checkpoint, pen is 40/40, tape1 is 19/20, orange is 38/40, and tape2 is 20/20.
\input{appendix/generated/real_success}

\subsection{Training and Physical Evaluation Routing}
\begin{figure}[!htbp]
\centering
\includegraphics[width=\linewidth]{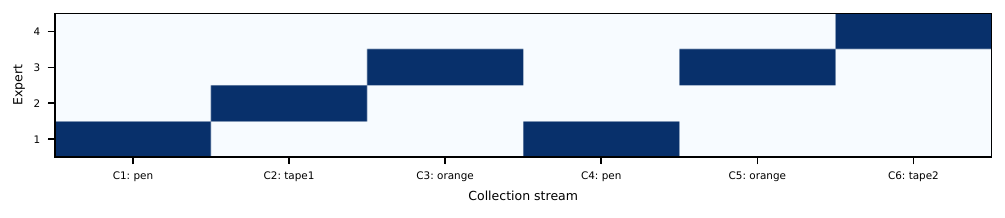}
\caption{Robot training activation in 200-update intervals. Pen and orange revisit their existing experts; tape1 and tape2 use separate experts despite sharing an instruction.}
\label{fig:app-real-training}
\end{figure}

Training uses four experts: E1 for pen, E2 for tape1, E3 for orange, and E4
for tape2 (Figure~\ref{fig:app-real-training}). All 420 trial records are
matched to physical inference logs by session, instruction, and checkpoint.
For each trial, we compute the fraction of generated chunks assigned to
each expert, then average those fractions equally across the 20 trials in
each evaluated cell (Table~\ref{tab:app-real-routes}). A routing event denotes
an inference call; it does not imply that the entire predicted chunk was
executed. These are physical evaluation logs, separate from the cached
embedding replays used in the modality ablation.
\input{appendix/generated/real_routes}

%% file: appendix/generated/real_stream.tex
\begin{table}[!htbp]
\centering\small
\caption{Six-collection robot curriculum: 200 demonstrations covering four latent tasks. Revisited tasks use disjoint demonstrations.}\label{tab:app-real-tasks}
\begin{tabular}{@{}clrp{.64\linewidth}@{}}\toprule
Collection & Task & Demos & Instruction \\ \midrule
1 & pen & 30 & pick up the pen and put it into the cup \\
2 & tape1 & 30 & put the tape into the bowl \\
3 & orange & 30 & open the box and put the orange inside \\
4 & pen & 30 & pick the pen up and put it into the cup \\
5 & orange & 30 & open the box and put the orange inside \\
6 & tape2 & 50 & put the tape into the bowl \\
\bottomrule\end{tabular}
\end{table}

%% file: appendix/generated/real_thumbnails.tex
\begin{figure}[!htbp]
\centering
\begin{minipage}[t]{.24\linewidth}\centering
\includegraphics[width=\linewidth,trim=160bp 0bp 160bp 0bp,clip]{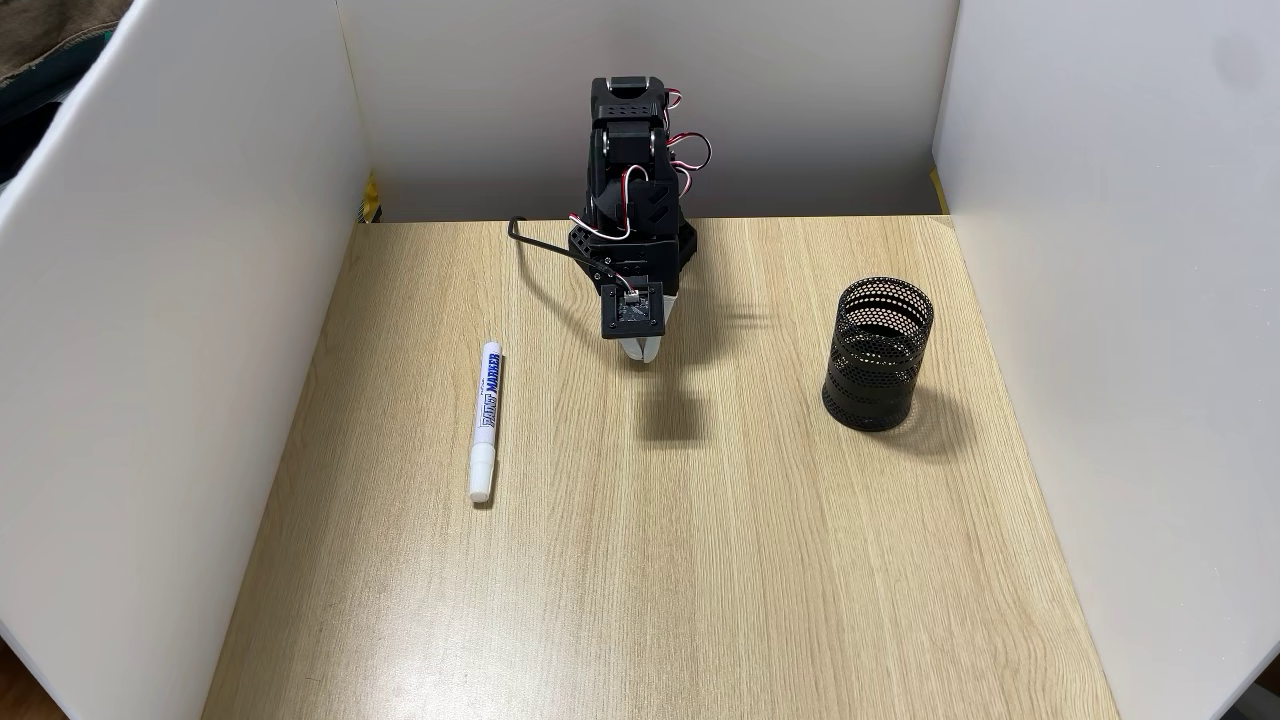}\\
\small Pen
\end{minipage}\hfill
\begin{minipage}[t]{.24\linewidth}\centering
\includegraphics[width=\linewidth,trim=160bp 0bp 160bp 0bp,clip]{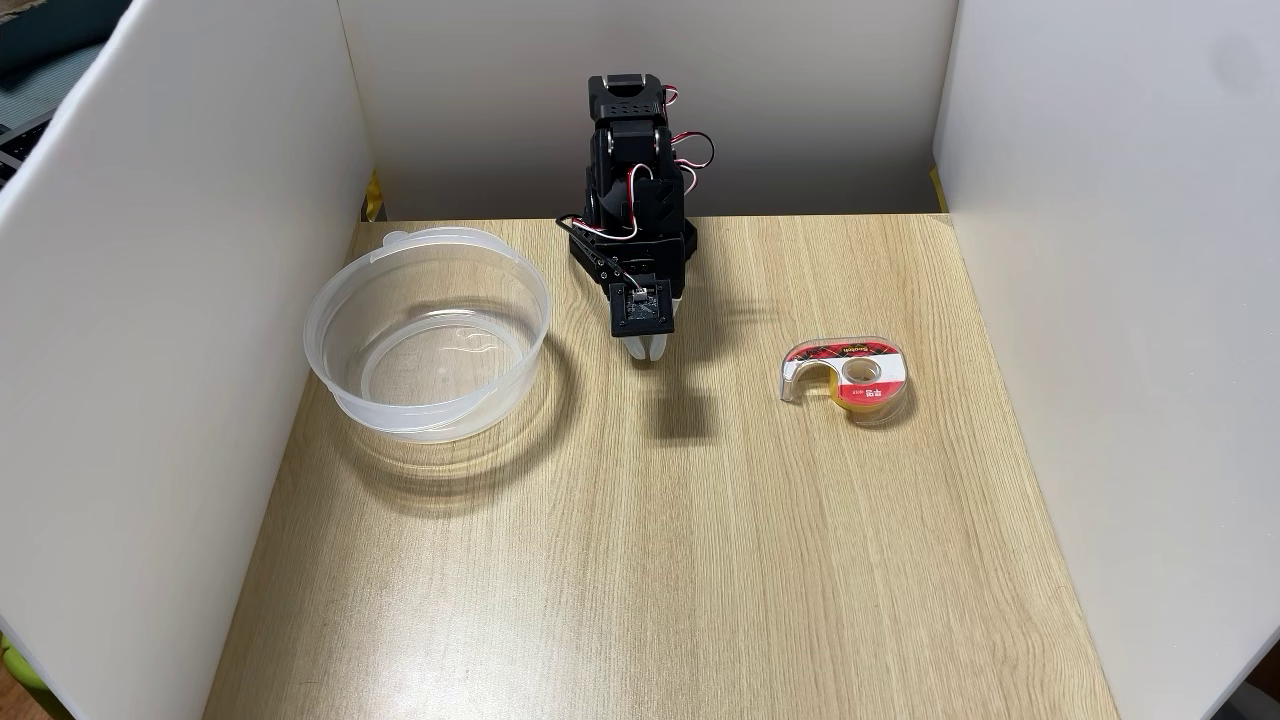}\\
\small Tape1: open bowl
\end{minipage}\hfill
\begin{minipage}[t]{.24\linewidth}\centering
\includegraphics[width=\linewidth,trim=160bp 0bp 160bp 0bp,clip]{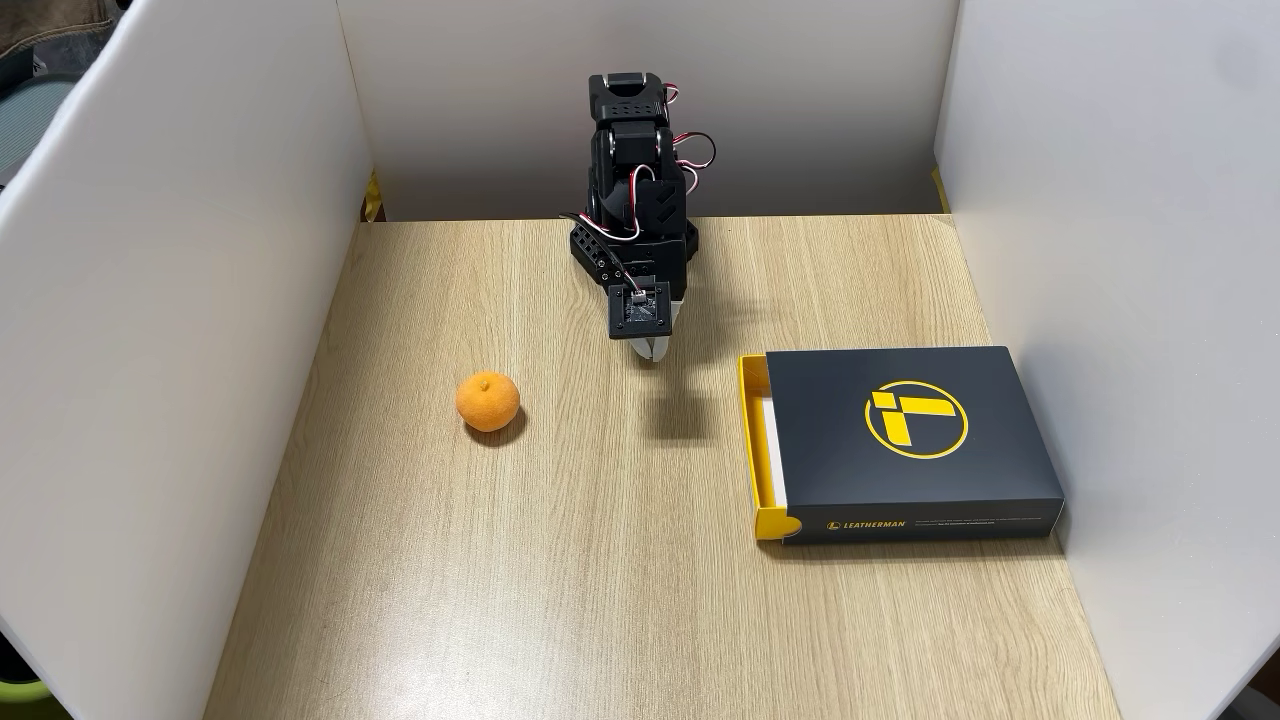}\\
\small Orange: sliding box
\end{minipage}\hfill
\begin{minipage}[t]{.24\linewidth}\centering
\includegraphics[width=\linewidth,trim=160bp 0bp 160bp 0bp,clip]{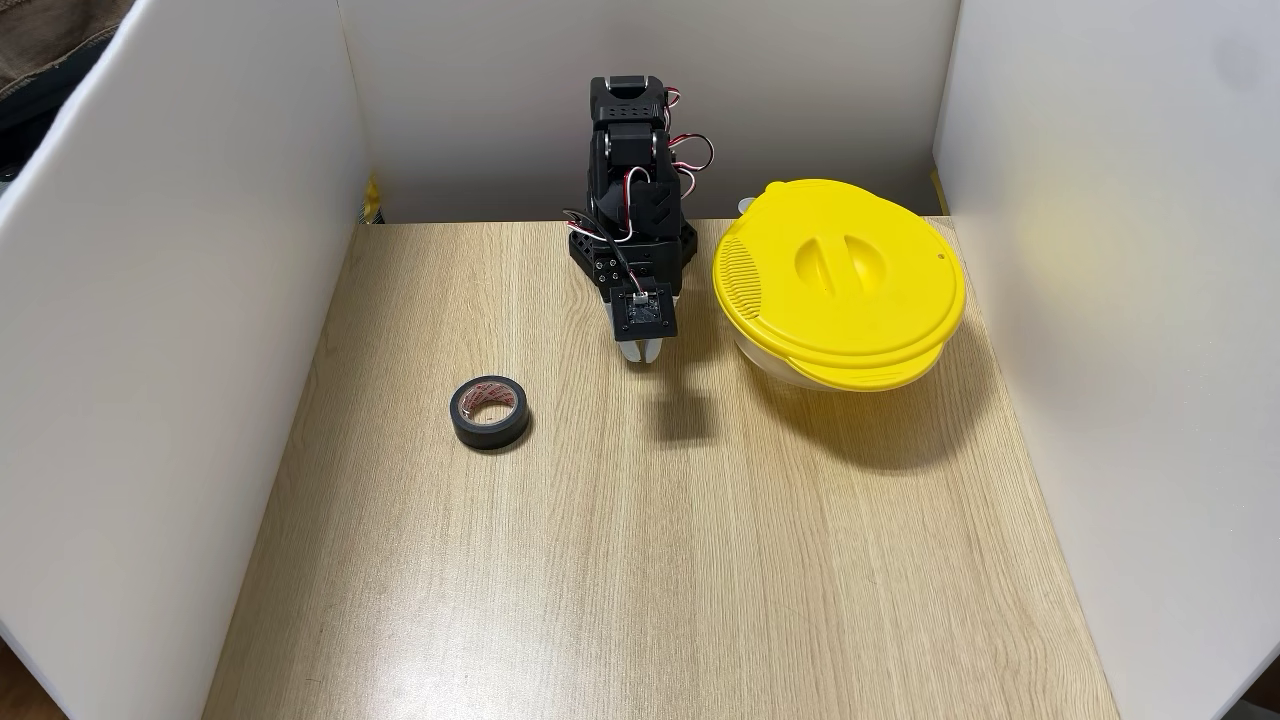}\\
\small Tape2: lidded bowl
\end{minipage}
\caption{Initial front-camera observations for the four robot tasks, center-cropped to 4:3. These are demonstration scenes, not evaluation outcomes.}
\label{fig:app-real-initial}
\end{figure}

%% file: appendix/generated/real_success.tex
\begin{table}[!htbp]
\centering\small
\caption{Physical successes / trials at every collection-end checkpoint. Each populated entry contains 20 trials (420 in total); dashes denote unseen collections.}\label{tab:app-real-sr}
\begin{tabular}{@{}lrrrrrr@{}}\toprule
Updates & C1 & C2 & C3 & C4 & C5 & C6 \\ \midrule
5,000 & 20/20 & --- & --- & --- & --- & --- \\
10,000 & 20/20 & 19/20 & --- & --- & --- & --- \\
15,000 & 20/20 & 17/20 & 16/20 & --- & --- & --- \\
20,000 & 20/20 & 18/20 & 15/20 & 20/20 & --- & --- \\
25,000 & 20/20 & 18/20 & 19/20 & 20/20 & 19/20 & --- \\
30,000 & 20/20 & 19/20 & 19/20 & 20/20 & 19/20 & 20/20 \\
\bottomrule\end{tabular}
\end{table}

%% file: appendix/generated/real_routes.tex
\begin{table}[!htbp]
\centering\small
\caption{Physical evaluation routing: mean percentage of generated chunks assigned to each expert, giving equal weight to the 20 trials in each cell. All 420 trials have matched routing logs.}\label{tab:app-real-routes}
\begin{tabular}{@{}rrrrrr@{}}\toprule
Checkpoint & Collection & E1 & E2 & E3 & E4 \\ \midrule
1 & 1 & 100.0 & 0.0 & 0.0 & 0.0 \\
2 & 1 & 100.0 & 0.0 & 0.0 & 0.0 \\
2 & 2 & 0.0 & 100.0 & 0.0 & 0.0 \\
3 & 1 & 100.0 & 0.0 & 0.0 & 0.0 \\
3 & 2 & 0.0 & 100.0 & 0.0 & 0.0 \\
3 & 3 & 0.0 & 0.0 & 100.0 & 0.0 \\
4 & 1 & 100.0 & 0.0 & 0.0 & 0.0 \\
4 & 2 & 0.0 & 100.0 & 0.0 & 0.0 \\
4 & 3 & 0.0 & 0.0 & 100.0 & 0.0 \\
4 & 4 & 100.0 & 0.0 & 0.0 & 0.0 \\
5 & 1 & 100.0 & 0.0 & 0.0 & 0.0 \\
5 & 2 & 0.0 & 100.0 & 0.0 & 0.0 \\
5 & 3 & 0.0 & 0.0 & 100.0 & 0.0 \\
5 & 4 & 100.0 & 0.0 & 0.0 & 0.0 \\
5 & 5 & 0.0 & 0.0 & 100.0 & 0.0 \\
6 & 1 & 100.0 & 0.0 & 0.0 & 0.0 \\
6 & 2 & 0.0 & 83.9 & 0.0 & 16.1 \\
6 & 3 & 0.0 & 0.0 & 100.0 & 0.0 \\
6 & 4 & 100.0 & 0.0 & 0.0 & 0.0 \\
6 & 5 & 0.0 & 0.0 & 100.0 & 0.0 \\
6 & 6 & 0.0 & 0.0 & 0.0 & 100.0 \\
\bottomrule\end{tabular}
\end{table}

%% file: appendix/routing_analysis.tex
\section{Routing Ablations and Sensitivity}
\label{app:routing-analysis}

\subsection{Replay Protocol and Conflict Score}
These studies isolate routing and expert allocation, keeping LoRA parameters
frozen. They replay fixed seed-1000 embedding caches with replay seeds 1000,
2000, and 3000; variability therefore reflects replay order rather than
independently trained policies. All reported modality and scatter-prior
results use the first retained VLM layer, batch size 128, and
$\lambda\in\{0.01,0.05,0.1,0.2\}$. Standard simulation runs use 5,000 updates
per task. Batch-size sensitivity uses vision and language, $\lambda=0.1$,
and batches of 64, 128, 256, and 512. With a fixed update budget, larger
batches process more input presentations.

An expert is assigned to the task contributing the most training inputs,
with ties resolved by the lowest task index. For task $t$, let $n_t$ be its
number of input presentations and $c_t$ the number routed to experts
dominated by another task. The training conflict score is
$C=\sum_t c_t/n_t$. It is a sum, not a percentage or task average, and can
exceed one. Expert counts alone do not measure separation: several experts
can represent the same task, and one expert can merge different tasks.

The main text calls this score task-normalized conflict: $C=1$ represents
one full task's worth of conflicting assignments. For GR00T on
LIBERO-Spatial at batch size 512, the three seeds give $C=0$, $0.0002$,
and $0.0006$, or $0.00027\pm0.00031$. These values round to zero in
Table~\ref{tab:main-batch}, where a dagger marks the exception.

\subsection{Modality and Scatter-Prior Sweeps}
Tables~\ref{tab:app-modality-groot_keep}--\ref{tab:app-modality-smolvla}
provide all backbone--suite results for vision, language, and their combination.
Each cell reports experts and conflicts as mean $\pm$ sample standard deviation.
The vision-and-language rows also supply the complete scatter-prior sweep
summarized in the main text.

\begin{table}[!htbp]
\centering
\caption{GR00T modality and scatter-prior ablation. Entries show initialized experts (training conflict score) over three replay seeds.}
\label{tab:app-modality-groot_keep}
\input{appendix/generated/modality-simulation-groot_keep}
\end{table}
\begin{table}[!htbp]
\centering
\caption{$\pi_0$ modality and scatter-prior ablation, using the same metrics and seeds.}
\label{tab:app-modality-pi0}
\input{appendix/generated/modality-simulation-pi0}
\end{table}
\begin{table}[!htbp]
\centering
\caption{SmolVLA modality and scatter-prior ablation, using the same metrics and seeds.}
\label{tab:app-modality-smolvla}
\input{appendix/generated/modality-simulation-smolvla}
\end{table}

\paragraph{Robot modality analysis.}
The robot replay uses the same six collections and 200 demonstrations as
the physical experiment, with SmolVLA, batch size 128, and $\lambda=0.1$.
Vision, language, and vision+language yield four, three, and four experts,
respectively, identically across replay seeds. Language merges tape1 and
tape2; the other modalities separate them and reuse pen/orange experts.
We assess assignments against the four latent tasks, because treating all
six collections as distinct would incorrectly count intended reuse as conflict.

\subsection{Batch-Size Sensitivity}
All 24 backbone--suite settings preserve their expert counts across batch
sizes 64--512. Conflict scores also agree, except for GR00T on LIBERO-Spatial
at batch size 512, where the score is $0.00027\pm0.00031$.
All backbones allocate five experts for the six Meta-World Hard tasks, with
conflict score one; other settings retain one expert per task. The study
measures routing stability, without optimizing policy weights.

\subsection{Euclidean-Distance Routing}
ED routing selects the nearest centroid and creates a new expert when the
full Euclidean distance is at least $\tau$, without variance scaling.
Tables~\ref{tab:app-ed-libero} and~\ref{tab:app-ed-metaworld} retain the full
threshold sweep at the first VLM layer, matching the representation layer
used by \PONIX{}. The thresholds are
$\tau\in\{0.005,0.01,0.025,0.05,0.1,0.2,0.5,1\}$.
ED uses replay seed 1000, batch size 128, and 10,000 updates per task;
GR00T retains incomplete episode chunks. ED and scatter-prior sweeps therefore
characterize routing sensitivity under different update budgets.
\input{appendix/generated/ed-libero}
\input{appendix/generated/ed-metaworld}

%% file: appendix/generated/modality-simulation-groot_keep.tex
\begingroup\small
\setlength{\tabcolsep}{3pt}
\begin{adjustbox}{max width=\linewidth}
\begin{tabular}{@{}llrrrrrrrr@{}}
\toprule
Modality & $\lambda$ & \multicolumn{4}{c}{LIBERO} & \multicolumn{4}{c}{Meta-World} \\
\cmidrule(lr){3-6}\cmidrule(lr){7-10}
 & & 10 & Spatial & Object & Goal & Easy & Medium & Hard & Very Hard \\
\midrule
Vision & 0.01 & $8\pm0$ ($2.01\pm0.01$) & $1\pm0$ ($9\pm0$) & $4\pm0$ ($6.00\pm0.01$) & $2\pm0$ ($8\pm0$) & $20\pm0$ ($8.02\pm0.01$) & $10\pm0$ ($1.00\pm0.00104$) & $4\pm0$ ($2\pm0$) & $4\pm0$ ($1\pm0$) \\
Vision & 0.05 & $7.67\pm0.58$ ($2.35\pm0.57$) & $1\pm0$ ($9\pm0$) & $4.33\pm0.58$ ($5.69\pm0.56$) & $2\pm0$ ($8\pm0$) & $20\pm0$ ($8.03\pm0.02$) & $10\pm0$ ($1.00\pm0.00012$) & $4\pm0$ ($2\pm0$) & $4\pm0$ ($1.00\pm0.00012$) \\
Vision & 0.1 & $7.33\pm0.58$ ($2.67\pm0.57$) & $1\pm0$ ($9\pm0$) & $4\pm0$ ($6.01\pm0.01$) & $2\pm0$ ($8\pm0$) & $19.33\pm0.58$ ($8.69\pm0.57$) & $10\pm0$ ($1.00\pm0.00139$) & $4\pm0$ ($2\pm0$) & $4\pm0$ ($1\pm0$) \\
Vision & 0.2 & $7\pm0$ ($3.00\pm0.00117$) & $1\pm0$ ($9\pm0$) & $4\pm0$ ($6.01\pm0.00319$) & $2\pm0$ ($8\pm0$) & $18\pm1$ ($10.04\pm0.98$) & $10\pm0$ ($1.00\pm0.00087$) & $4\pm0$ ($2\pm0$) & $4\pm0$ ($1.00\pm0.00012$) \\
\midrule
Language & 0.01 & $10\pm0$ ($0\pm0$) & $10\pm0$ ($0\pm0$) & $10\pm0$ ($0\pm0$) & $10\pm0$ ($0\pm0$) & $28\pm0$ ($0\pm0$) & $11\pm0$ ($0\pm0$) & $5\pm0$ ($1\pm0$) & $5\pm0$ ($0\pm0$) \\
Language & 0.05 & $10\pm0$ ($0\pm0$) & $10\pm0$ ($0\pm0$) & $10\pm0$ ($0\pm0$) & $10\pm0$ ($0\pm0$) & $28\pm0$ ($0\pm0$) & $11\pm0$ ($0\pm0$) & $5\pm0$ ($1\pm0$) & $5\pm0$ ($0\pm0$) \\
Language & 0.1 & $10\pm0$ ($0\pm0$) & $10\pm0$ ($0\pm0$) & $10\pm0$ ($0\pm0$) & $10\pm0$ ($0\pm0$) & $28\pm0$ ($0\pm0$) & $11\pm0$ ($0\pm0$) & $5\pm0$ ($1\pm0$) & $5\pm0$ ($0\pm0$) \\
Language & 0.2 & $10\pm0$ ($0\pm0$) & $10\pm0$ ($0\pm0$) & $10\pm0$ ($0\pm0$) & $10\pm0$ ($0\pm0$) & $28\pm0$ ($0\pm0$) & $11\pm0$ ($0\pm0$) & $5\pm0$ ($1\pm0$) & $5\pm0$ ($0\pm0$) \\
\midrule
Vision + Language & 0.01 & $10\pm0$ ($0\pm0$) & $10\pm0$ ($0\pm0$) & $10\pm0$ ($0\pm0$) & $10\pm0$ ($0\pm0$) & $28\pm0$ ($0\pm0$) & $11\pm0$ ($0\pm0$) & $5\pm0$ ($1\pm0$) & $5\pm0$ ($0\pm0$) \\
Vision + Language & 0.05 & $10\pm0$ ($0\pm0$) & $10\pm0$ ($0\pm0$) & $10\pm0$ ($0\pm0$) & $10\pm0$ ($0\pm0$) & $28\pm0$ ($0\pm0$) & $11\pm0$ ($0\pm0$) & $5\pm0$ ($1\pm0$) & $5\pm0$ ($0\pm0$) \\
Vision + Language & 0.1 & $10\pm0$ ($0\pm0$) & $10\pm0$ ($0\pm0$) & $10\pm0$ ($0\pm0$) & $10\pm0$ ($0\pm0$) & $28\pm0$ ($0\pm0$) & $11\pm0$ ($0\pm0$) & $5\pm0$ ($1\pm0$) & $5\pm0$ ($0\pm0$) \\
Vision + Language & 0.2 & $10\pm0$ ($0\pm0$) & $10\pm0$ ($0\pm0$) & $10\pm0$ ($0\pm0$) & $10\pm0$ ($0\pm0$) & $28\pm0$ ($0\pm0$) & $11\pm0$ ($0\pm0$) & $5\pm0$ ($1\pm0$) & $5\pm0$ ($0\pm0$) \\
\bottomrule
\end{tabular}
\end{adjustbox}
\endgroup

%% file: appendix/generated/modality-simulation-pi0.tex
\begingroup\small
\setlength{\tabcolsep}{3pt}
\begin{adjustbox}{max width=\linewidth}
\begin{tabular}{@{}llrrrrrrrr@{}}
\toprule
Modality & $\lambda$ & \multicolumn{4}{c}{LIBERO} & \multicolumn{4}{c}{Meta-World} \\
\cmidrule(lr){3-6}\cmidrule(lr){7-10}
 & & 10 & Spatial & Object & Goal & Easy & Medium & Hard & Very Hard \\
\midrule
Vision & 0.01 & $7\pm0$ ($3.00\pm0.00231$) & $3\pm0$ ($7.02\pm0.01$) & $1\pm0$ ($9\pm0$) & $1.33\pm0.58$ ($8.68\pm0.56$) & $18.33\pm0.58$ ($9.67\pm0.58$) & $8\pm0$ ($3.00\pm0.00122$) & $3\pm0$ ($3.00\pm0.00023$) & $4\pm0$ ($1\pm0$) \\
Vision & 0.05 & $5\pm0$ ($5.00\pm0.00277$) & $1.33\pm0.58$ ($8.72\pm0.49$) & $1\pm0$ ($9\pm0$) & $1\pm0$ ($9\pm0$) & $7.67\pm0.58$ ($20.65\pm0.44$) & $7\pm0$ ($4.00\pm0.002$) & $2\pm0$ ($4\pm0$) & $3\pm0$ ($2\pm0$) \\
Vision & 0.1 & $3\pm0$ ($7.00\pm0.00012$) & $1\pm0$ ($9\pm0$) & $1\pm0$ ($9\pm0$) & $1\pm0$ ($9\pm0$) & $7.67\pm2.08$ ($20.78\pm1.98$) & $3\pm0$ ($8.02\pm0.01$) & $1\pm0$ ($5\pm0$) & $1\pm0$ ($4\pm0$) \\
Vision & 0.2 & $2\pm1$ ($8.03\pm0.96$) & $1\pm0$ ($9\pm0$) & $1\pm0$ ($9\pm0$) & $1\pm0$ ($9\pm0$) & $6.33\pm0.58$ ($21.80\pm0.67$) & $1.33\pm0.58$ ($9.67\pm0.57$) & $1\pm0$ ($5\pm0$) & $1\pm0$ ($4\pm0$) \\
\midrule
Language & 0.01 & $10\pm0$ ($0\pm0$) & $10\pm0$ ($0\pm0$) & $10\pm0$ ($0\pm0$) & $10\pm0$ ($0\pm0$) & $28\pm0$ ($0\pm0$) & $11\pm0$ ($0\pm0$) & $5\pm0$ ($1\pm0$) & $5\pm0$ ($0\pm0$) \\
Language & 0.05 & $10\pm0$ ($0\pm0$) & $10\pm0$ ($0\pm0$) & $10\pm0$ ($0\pm0$) & $10\pm0$ ($0\pm0$) & $28\pm0$ ($0\pm0$) & $11\pm0$ ($0\pm0$) & $5\pm0$ ($1\pm0$) & $5\pm0$ ($0\pm0$) \\
Language & 0.1 & $10\pm0$ ($0\pm0$) & $10\pm0$ ($0\pm0$) & $10\pm0$ ($0\pm0$) & $10\pm0$ ($0\pm0$) & $28\pm0$ ($0\pm0$) & $11\pm0$ ($0\pm0$) & $5\pm0$ ($1\pm0$) & $5\pm0$ ($0\pm0$) \\
Language & 0.2 & $10\pm0$ ($0\pm0$) & $10\pm0$ ($0\pm0$) & $10\pm0$ ($0\pm0$) & $10\pm0$ ($0\pm0$) & $28\pm0$ ($0\pm0$) & $11\pm0$ ($0\pm0$) & $5\pm0$ ($1\pm0$) & $5\pm0$ ($0\pm0$) \\
\midrule
Vision + Language & 0.01 & $10\pm0$ ($0\pm0$) & $10\pm0$ ($0\pm0$) & $10\pm0$ ($0\pm0$) & $10\pm0$ ($0\pm0$) & $28\pm0$ ($0\pm0$) & $11\pm0$ ($0\pm0$) & $5\pm0$ ($1\pm0$) & $5\pm0$ ($0\pm0$) \\
Vision + Language & 0.05 & $10\pm0$ ($0\pm0$) & $10\pm0$ ($0\pm0$) & $10\pm0$ ($0\pm0$) & $10\pm0$ ($0\pm0$) & $28\pm0$ ($0\pm0$) & $11\pm0$ ($0\pm0$) & $5\pm0$ ($1\pm0$) & $5\pm0$ ($0\pm0$) \\
Vision + Language & 0.1 & $10\pm0$ ($0\pm0$) & $10\pm0$ ($0\pm0$) & $10\pm0$ ($0\pm0$) & $10\pm0$ ($0\pm0$) & $28\pm0$ ($0\pm0$) & $11\pm0$ ($0\pm0$) & $5\pm0$ ($1\pm0$) & $5\pm0$ ($0\pm0$) \\
Vision + Language & 0.2 & $10\pm0$ ($0\pm0$) & $10\pm0$ ($0\pm0$) & $10\pm0$ ($0\pm0$) & $10\pm0$ ($0\pm0$) & $28\pm0$ ($0\pm0$) & $11\pm0$ ($0\pm0$) & $5\pm0$ ($1\pm0$) & $5\pm0$ ($0\pm0$) \\
\bottomrule
\end{tabular}
\end{adjustbox}
\endgroup

%% file: appendix/generated/modality-simulation-smolvla.tex
\begingroup\small
\setlength{\tabcolsep}{3pt}
\begin{adjustbox}{max width=\linewidth}
\begin{tabular}{@{}llrrrrrrrr@{}}
\toprule
Modality & $\lambda$ & \multicolumn{4}{c}{LIBERO} & \multicolumn{4}{c}{Meta-World} \\
\cmidrule(lr){3-6}\cmidrule(lr){7-10}
 & & 10 & Spatial & Object & Goal & Easy & Medium & Hard & Very Hard \\
\midrule
Vision & 0.01 & $8\pm0$ ($2.01\pm0.00468$) & $1\pm0$ ($9\pm0$) & $2\pm0$ ($8\pm0$) & $1.33\pm0.58$ ($8.76\pm0.41$) & $16\pm0$ ($12.00\pm0.0031$) & $10\pm0$ ($1.01\pm0.00433$) & $5\pm0$ ($1.00\pm0.00064$) & $4\pm0$ ($1\pm0$) \\
Vision & 0.05 & $8\pm0$ ($2.02\pm0.01$) & $1\pm0$ ($9\pm0$) & $2\pm0$ ($8\pm0$) & $1\pm0$ ($9\pm0$) & $16\pm0$ ($12.01\pm0.01$) & $10\pm0$ ($1.00\pm0.00261$) & $5\pm0$ ($1.00\pm0.00053$) & $4\pm0$ ($1\pm0$) \\
Vision & 0.1 & $8\pm0$ ($2.03\pm0.03$) & $1\pm0$ ($9\pm0$) & $2\pm0$ ($8\pm0$) & $1\pm0$ ($9\pm0$) & $16\pm0$ ($12.00\pm0.00225$) & $10\pm0$ ($1.00\pm0.00081$) & $4.67\pm0.58$ ($1.33\pm0.58$) & $4\pm0$ ($1\pm0$) \\
Vision & 0.2 & $8\pm0$ ($2.03\pm0.02$) & $1\pm0$ ($9\pm0$) & $2\pm0$ ($8\pm0$) & $1\pm0$ ($9\pm0$) & $16\pm0$ ($12.01\pm0.01$) & $10\pm0$ ($1.00\pm0.00175$) & $4.33\pm0.58$ ($1.67\pm0.58$) & $4\pm0$ ($1\pm0$) \\
\midrule
Language & 0.01 & $10\pm0$ ($0\pm0$) & $10\pm0$ ($0\pm0$) & $10\pm0$ ($0\pm0$) & $10\pm0$ ($0\pm0$) & $28\pm0$ ($0\pm0$) & $11\pm0$ ($0\pm0$) & $5\pm0$ ($1\pm0$) & $5\pm0$ ($0\pm0$) \\
Language & 0.05 & $10\pm0$ ($0\pm0$) & $10\pm0$ ($0\pm0$) & $10\pm0$ ($0\pm0$) & $10\pm0$ ($0\pm0$) & $28\pm0$ ($0\pm0$) & $11\pm0$ ($0\pm0$) & $5\pm0$ ($1\pm0$) & $5\pm0$ ($0\pm0$) \\
Language & 0.1 & $10\pm0$ ($0\pm0$) & $10\pm0$ ($0\pm0$) & $10\pm0$ ($0\pm0$) & $10\pm0$ ($0\pm0$) & $28\pm0$ ($0\pm0$) & $11\pm0$ ($0\pm0$) & $5\pm0$ ($1\pm0$) & $5\pm0$ ($0\pm0$) \\
Language & 0.2 & $10\pm0$ ($0\pm0$) & $10\pm0$ ($0\pm0$) & $10\pm0$ ($0\pm0$) & $10\pm0$ ($0\pm0$) & $28\pm0$ ($0\pm0$) & $11\pm0$ ($0\pm0$) & $5\pm0$ ($1\pm0$) & $5\pm0$ ($0\pm0$) \\
\midrule
Vision + Language & 0.01 & $10\pm0$ ($0\pm0$) & $10\pm0$ ($0\pm0$) & $10\pm0$ ($0\pm0$) & $10\pm0$ ($0\pm0$) & $28\pm0$ ($0\pm0$) & $11\pm0$ ($0\pm0$) & $5\pm0$ ($1\pm0$) & $5\pm0$ ($0\pm0$) \\
Vision + Language & 0.05 & $10\pm0$ ($0\pm0$) & $10\pm0$ ($0\pm0$) & $10\pm0$ ($0\pm0$) & $10\pm0$ ($0\pm0$) & $28\pm0$ ($0\pm0$) & $11\pm0$ ($0\pm0$) & $5\pm0$ ($1\pm0$) & $5\pm0$ ($0\pm0$) \\
Vision + Language & 0.1 & $10\pm0$ ($0\pm0$) & $10\pm0$ ($0\pm0$) & $10\pm0$ ($0\pm0$) & $10\pm0$ ($0\pm0$) & $28\pm0$ ($0\pm0$) & $11\pm0$ ($0\pm0$) & $5\pm0$ ($1\pm0$) & $5\pm0$ ($0\pm0$) \\
Vision + Language & 0.2 & $10\pm0$ ($0\pm0$) & $10\pm0$ ($0\pm0$) & $10\pm0$ ($0\pm0$) & $10\pm0$ ($0\pm0$) & $28\pm0$ ($0\pm0$) & $11\pm0$ ($0\pm0$) & $5\pm0$ ($1\pm0$) & $5\pm0$ ($0\pm0$) \\
\bottomrule
\end{tabular}
\end{adjustbox}
\endgroup

%% file: appendix/generated/ed-libero.tex
\begin{table}[!htbp]
\centering\scriptsize
\caption{First-layer Euclidean routing on LIBERO. Cells show initialized experts (training conflict score). A lower bound marks a run stopped at the 100-expert limit; conflicts are rounded to two decimals.}\label{tab:app-ed-libero}
\begin{tabular}{@{}llrrrrrrrr@{}}\toprule
Backbone & Suite & 0.005 & 0.01 & 0.025 & 0.05 & 0.1 & 0.2 & 0.5 & 1.0 \\ \midrule
GR00T & 10 & $\geq100$ & $\geq100$ & 31 (0.00) & 10 (0.00) & 10 (0.00) & 10 (0.00) & 1 (9.00) & 1 (9.00) \\
GR00T & Spatial & $\geq100$ & $\geq100$ & 29 (0.00) & 10 (0.00) & 10 (0.00) & 4 (6.00) & 1 (9.00) & 1 (9.00) \\
GR00T & Object & $\geq100$ & $\geq100$ & 23 (0.00) & 10 (0.00) & 10 (0.00) & 9 (1.00) & 1 (9.00) & 1 (9.00) \\
GR00T & Goal & $\geq100$ & $\geq100$ & 25 (0.00) & 10 (0.00) & 10 (0.00) & 9 (1.00) & 1 (9.00) & 1 (9.00) \\
$\pi_0$ & 10 & 10 (0.00) & 10 (0.00) & 10 (0.00) & 10 (0.00) & 6 (4.00) & 1 (9.00) & 1 (9.00) & 1 (9.00) \\
$\pi_0$ & Spatial & 10 (0.00) & 10 (0.00) & 10 (0.00) & 6 (4.00) & 1 (9.00) & 1 (9.00) & 1 (9.00) & 1 (9.00) \\
$\pi_0$ & Object & 10 (0.00) & 10 (0.00) & 10 (0.00) & 10 (0.00) & 1 (9.00) & 1 (9.00) & 1 (9.00) & 1 (9.00) \\
$\pi_0$ & Goal & 10 (0.00) & 10 (0.00) & 10 (0.00) & 10 (0.00) & 8 (2.00) & 2 (8.00) & 1 (9.00) & 1 (9.00) \\
SmolVLA & 10 & $\geq100$ & $\geq100$ & 11 (0.00) & 10 (0.00) & 10 (0.00) & 10 (0.00) & 5 (5.00) & 1 (9.00) \\
SmolVLA & Spatial & $\geq100$ & $\geq100$ & 10 (0.00) & 10 (0.00) & 10 (0.00) & 8 (2.00) & 1 (9.00) & 1 (9.00) \\
SmolVLA & Object & $\geq100$ & $\geq100$ & 10 (0.00) & 10 (0.00) & 10 (0.00) & 10 (0.00) & 1 (9.00) & 1 (9.00) \\
SmolVLA & Goal & $\geq100$ & $\geq100$ & 10 (0.00) & 10 (0.00) & 10 (0.00) & 10 (0.00) & 3 (7.00) & 1 (9.00) \\
\bottomrule\end{tabular}
\end{table}

%% file: appendix/generated/ed-metaworld.tex
\begin{table}[!htbp]
\centering\scriptsize
\caption{First-layer Euclidean routing on Meta-World. Cells show initialized experts (training conflict score). A lower bound marks a run stopped at the 100-expert limit; conflicts are rounded to two decimals.}\label{tab:app-ed-metaworld}
\begin{tabular}{@{}llrrrrrrrr@{}}\toprule
Backbone & Suite & 0.005 & 0.01 & 0.025 & 0.05 & 0.1 & 0.2 & 0.5 & 1.0 \\ \midrule
GR00T & Easy & $\geq100$ & $\geq100$ & 36 (0.00) & 28 (0.00) & 28 (0.00) & 28 (0.00) & 1 (27.00) & 1 (27.00) \\
GR00T & Medium & $\geq100$ & $\geq100$ & 21 (0.00) & 11 (0.00) & 11 (0.00) & 11 (0.00) & 1 (10.00) & 1 (10.00) \\
GR00T & Hard & $\geq100$ & $\geq100$ & 6 (0.00) & 6 (0.00) & 5 (1.00) & 5 (1.00) & 1 (5.00) & 1 (5.00) \\
GR00T & Very Hard & $\geq100$ & $\geq100$ & 7 (0.00) & 5 (0.00) & 5 (0.00) & 4 (1.00) & 1 (4.00) & 1 (4.00) \\
$\pi_0$ & Easy & 28 (0.00) & 28 (0.00) & 28 (0.00) & 28 (0.00) & 23 (5.00) & 3 (25.00) & 1 (27.00) & 1 (27.00) \\
$\pi_0$ & Medium & 11 (0.00) & 11 (0.00) & 11 (0.00) & 11 (0.00) & 10 (1.00) & 3 (8.00) & 1 (10.00) & 1 (10.00) \\
$\pi_0$ & Hard & 6 (0.00) & 6 (0.00) & 5 (1.00) & 5 (1.00) & 5 (1.00) & 1 (5.00) & 1 (5.00) & 1 (5.00) \\
$\pi_0$ & Very Hard & 5 (0.00) & 5 (0.00) & 5 (0.00) & 5 (0.00) & 4 (1.00) & 1 (4.00) & 1 (4.00) & 1 (4.00) \\
SmolVLA & Easy & $\geq100$ & $\geq100$ & 28 (0.00) & 28 (0.00) & 28 (0.00) & 28 (0.00) & 17 (11.00) & 1 (27.00) \\
SmolVLA & Medium & $\geq100$ & 90 (0.00) & 13 (0.00) & 11 (0.00) & 11 (0.00) & 11 (0.00) & 9 (2.00) & 1 (10.00) \\
SmolVLA & Hard & $\geq100$ & 25 (0.00) & 6 (0.00) & 6 (0.00) & 5 (1.00) & 5 (1.00) & 4 (2.00) & 1 (5.00) \\
SmolVLA & Very Hard & $\geq100$ & 21 (0.00) & 5 (0.00) & 5 (0.00) & 5 (0.00) & 5 (0.00) & 3 (2.00) & 1 (4.00) \\
\bottomrule\end{tabular}
\end{table}

%% file: appendix/compute.tex
\section{Computational Measurements}
\label{app:compute}
\subsection{Persistent Continual-Learning Storage}
Table~\ref{tab:app-memory-comparison} compares the persistent tensors required
by the final expert pool with the estimated storage of RER's 5,000-example
buffer and shared adapter. The comparison excludes the shared frozen backbone
and temporary execution memory. Averaging the 24 backbone--suite settings
equally gives 177.3~MiB for \PONIX{} and 10,363.3~MiB for RER; the four LIBERO
suites each contribute a setting even though their storage values coincide.
These are persistent-storage estimates, not peak device-memory measurements.
\input{tables/memory-comparison}
\clearpage

\subsection{Training and Inference Latency}
We benchmark SmolVLA and $\pi_0$ on an NVIDIA RTX PRO 6000 Blackwell Server
Edition GPU, with three repetitions per condition. Jobs execute sequentially,
with rotated total-latency comparison order. Each run restarts the process
and model, and every reported timing window is complete. Results are the
mean $\pm$ sample standard deviation of the three per-run means; this
variability is distinct from variation among updates or predictions within
a run. These are timing repetitions, not independent policy-training seeds.

We compare against a single-LoRA baseline with routing disabled, labeled
\emph{Single LoRA (no routing)}.
Training uses LIBERO-Spatial inputs, batch size 128, 50 warmup updates,
and 200 measured updates. \PONIX{} uses checkpoints with one or ten experts
from the first or last task, respectively. The baseline uses a freshly
initialized adapter on the corresponding task, and optimizer states are
fresh. Inference reuses identical recorded task-0 inputs for all conditions
and repetitions within each backbone, with batch size one, 100 warmup
predictions, and 1,000 measured predictions. Checkpoint precision is
retained; each prediction produces a 50-action chunk with ten denoising
steps. The timed scope is action-chunk prediction, excluding preprocessing
and input transfer; latency is per chunk, not per executed action.

\begin{table}[htbp]
\centering\small
\caption{Training latency per update (ms), as mean $\pm$ sample standard
deviation across three repetitions. Baseline inputs match the first/last
task for one/ten initialized experts. Percentage changes are computed
within each repetition before aggregation. Execution paths differ.}
\label{tab:compute-results}
\label{tab:app-compute}
\input{appendix/generated/compute-training}
\end{table}

\begin{table}[htbp]
\centering\small
\caption{Inference latency per 50-action chunk (ms), as mean $\pm$ sample
standard deviation across three repetitions. Percentage changes are
computed within each repetition before aggregation.}
\label{tab:compute-inference}
\input{appendix/generated/compute-inference}
\end{table}

Training latency is consistently lower with \PONIX{}: 20--21\% on SmolVLA
and 3.6--3.9\% on $\pi_0$ (Table~\ref{tab:app-compute}). These comparisons
retain the original production execution paths. The split computation
changes the backward graph relative to the baseline, so the speedup is
an execution-path benefit rather than a benefit of routing itself.

Inference totals vary more across repetitions (Table~\ref{tab:compute-inference}).
The mean relative changes for one/ten experts are
$-1.45\pm5.65\%$ / $2.38\pm4.48\%$ on SmolVLA and
$4.29\pm4.25\%$ / $10.25\pm10.60\%$ on $\pi_0$.
Table~\ref{tab:compute-inference-repetitions} exposes this variation:
SmolVLA's baseline reaches 189.21\,ms in repetition 3, while $\pi_0$'s
ten-expert condition reaches 208.26\,ms in repetition 1.
All repetitions are retained; the total-latency measurements do not
establish a consistent inference speedup.

\begin{table}[htbp]
\centering\small
\caption{Per-repetition mean inference latency (ms per 50-action chunk).
All three repetitions contribute to Table~\ref{tab:compute-inference}.}
\label{tab:compute-inference-repetitions}
\begin{adjustbox}{max width=\linewidth}
\input{appendix/generated/compute-inference-repetitions}
\end{adjustbox}
\end{table}

\paragraph{Routing profiles.}
Routing costs are measured in separate instrumented runs. The routing sum
includes embedding pooling, routing decisions and statistics where
applicable, and adapter activation. These spans are not an exact
decomposition of the separately measured total latency.
Routing cost is stable across repetitions (Table~\ref{tab:compute-routing}):
2.57--5.70\,ms per inference chunk on SmolVLA and 2.99--6.52\,ms on $\pi_0$.
Training routing costs range from 4.00 to 10.92\,ms per update.
The measurements cover existing expert pools and exclude the one-time
cost of creating new experts.

\begin{table}[htbp]
\centering\small
\caption{Separately profiled routing cost (ms), as mean $\pm$ sample
standard deviation across three repetitions.}
\label{tab:compute-routing}
\begin{adjustbox}{max width=\linewidth}
\input{appendix/generated/compute-routing}
\end{adjustbox}
\end{table}

\subsection{Controlled Execution-Path Comparison}
We isolate the execution-path effect using one fresh model per backbone
with a single LoRA adapter, after five optimizer updates. Ordinary and split
passes use identical weights, inputs, and random states, with routing
disabled through a no-op callback. Each backbone uses a separate GPU.
We alternate path order and measure twenty pairs after ten warmup pairs,
without optimizer updates between measured passes. CUDA is synchronized
between forward and backward; timings exclude optimizer steps and data
loading. This diagnostic is separate from the three-repetition benchmark.

Table~\ref{tab:compute-path} shows that the speedup persists with routing
disabled. On SmolVLA, forward latency is nearly identical while backward
latency falls from 175.76 to 41.14\,ms. Ordinary joint attention concatenates
frozen prefix and trainable suffix tensors, causing autograd to track
prefix operations; the split path avoids this graph.
For $\pi_0$, the ordinary path already computes the frozen prefix without
gradients, but retains additional full-sequence concatenations and slices
around rotary embeddings. Its backward graph has 54 more concatenation
and 54 more slice nodes than the split path, and backward latency falls
from 167.05 to 97.70\,ms. These diagnostics isolate the overall path effect,
without assigning per-kernel costs to individual operations.
An isolated end-to-end routing-overhead comparison would require the
baseline and \PONIX{} to use the same split path.

Trainable gradient names match across paths. Relative gradient L2
differences are $9.47\times10^{-4}$ for SmolVLA and $1.00\times10^{-3}$ for
$\pi_0$. The absolute loss difference is $7.8\times10^{-5}$ for SmolVLA;
$\pi_0$'s scalar loss matches exactly. These are numerical checks on one
batch, rather than proofs of exact equivalence across inputs.

\begin{table}[htbp]
\centering\small
\caption{Controlled execution-path comparison with routing disabled.
Means over twenty paired passes. Peak memory is allocated GPU memory;
optimizer steps and data loading are excluded.}
\label{tab:compute-path}
\begin{adjustbox}{max width=\linewidth}
\begin{tabular}{@{}llrrrr@{}}
\toprule
Backbone & Path & Forward (ms) & Backward (ms) & Total (ms) & Peak memory (GB) \\
\midrule
SmolVLA & Ordinary & 403.69 & 175.76 & 579.45 & 27.34 \\
 & Split & 403.73 & 41.14 & 444.87 & 10.26 \\
\midrule
$\pi_0$ & Ordinary & 1818.25 & 167.05 & 1985.31 & 45.71 \\
 & Split & 1800.09 & 97.70 & 1897.79 & 33.64 \\
\bottomrule
\end{tabular}
\end{adjustbox}
\end{table}

%% file: tables/memory-comparison.tex
\begin{table}[!ht]
\centering
\begingroup\small
\setlength{\tabcolsep}{5pt}
\renewcommand{\arraystretch}{1.25}
\setlength{\arrayrulewidth}{0.2pt}
\begin{adjustbox}{max width=\linewidth}
\begin{tabular}{@{}lrrr@{\hspace{12pt}}rrr@{}}
\toprule
\multicolumn{7}{c}{GR00T} \\
\cmidrule(lr){1-7}
\multirow[c]{2}{*}[-0.6ex]{Benchmark / suite} & \multicolumn{3}{c}{\PONIX{}} & \multicolumn{3}{c}{RER} \\
\cmidrule(lr){2-4} \cmidrule(lr){5-7}
 & Adapter & Router & Total & Exemplar & Adapter & Total \\
\midrule
LIBERO (all suites) & 397.50 & 0.313 & 397.81 & 7,505.68 & 39.75 & 7,545.43 \\
Meta-World Easy & 1,113.00 & 0.875 & 1,113.88 & 13,187.68 & 39.75 & 13,227.43 \\
Meta-World Medium & 437.25 & 0.344 & 437.59 & 13,187.68 & 39.75 & 13,227.43 \\
Meta-World Hard & 198.75 & 0.156 & 198.91 & 13,187.68 & 39.75 & 13,227.43 \\
Meta-World Very Hard & 198.75 & 0.156 & 198.91 & 13,187.68 & 39.75 & 13,227.43 \\
\midrule
\addlinespace[3pt]
\multicolumn{7}{c}{$\pi_0$} \\
\cmidrule(lr){1-7}
\multirow[c]{2}{*}[-0.6ex]{Benchmark / suite} & \multicolumn{3}{c}{\PONIX{}} & \multicolumn{3}{c}{RER} \\
\cmidrule(lr){2-4} \cmidrule(lr){5-7}
 & Adapter & Router & Total & Exemplar & Adapter & Total \\
\midrule
LIBERO (all suites) & 52.23 & 0.313 & 52.54 & 7,507.07 & 5.22 & 7,512.29 \\
Meta-World Easy & 146.23 & 0.875 & 147.11 & 13,188.49 & 5.22 & 13,193.71 \\
Meta-World Medium & 57.45 & 0.344 & 57.79 & 13,188.49 & 5.22 & 13,193.71 \\
Meta-World Hard & 26.11 & 0.156 & 26.27 & 13,188.49 & 5.22 & 13,193.71 \\
Meta-World Very Hard & 26.11 & 0.156 & 26.27 & 13,188.49 & 5.22 & 13,193.71 \\
\midrule
\addlinespace[3pt]
\multicolumn{7}{c}{SmolVLA} \\
\cmidrule(lr){1-7}
\multirow[c]{2}{*}[-0.6ex]{Benchmark / suite} & \multicolumn{3}{c}{\PONIX{}} & \multicolumn{3}{c}{RER} \\
\cmidrule(lr){2-4} \cmidrule(lr){5-7}
 & Adapter & Router & Total & Exemplar & Adapter & Total \\
\midrule
LIBERO (all suites) & 27.72 & 0.147 & 27.87 & 7,507.08 & 2.77 & 7,509.85 \\
Meta-World Easy & 77.63 & 0.410 & 78.04 & 13,188.51 & 2.77 & 13,191.28 \\
Meta-World Medium & 30.50 & 0.161 & 30.66 & 13,188.51 & 2.77 & 13,191.28 \\
Meta-World Hard & 13.86 & 0.073 & 13.94 & 13,188.51 & 2.77 & 13,191.28 \\
Meta-World Very Hard & 13.86 & 0.073 & 13.94 & 13,188.51 & 2.77 & 13,191.28 \\
\bottomrule
\end{tabular}\end{adjustbox}
\endgroup
\caption{\textbf{Persistent continual-learning tensor storage (MiB).} \PONIX{} includes all final LoRA experts and router statistics; RER includes one LoRA and an estimated 5,000-example replay buffer. Adapter and router sizes are calculated from checkpoint tensor shapes and dtypes. Replay estimates use the saved run configurations and dataset dimensions, including float32 images before policy resizing, action chunks, state, auxiliary tensors, and padding masks. LIBERO stores two $256\times256$ RGB views per example; Meta-World stores one $480\times480$ view. The shared frozen backbone, optimizer states, temporary allocations, Python containers, instruction strings, and logging metadata are excluded. The replay buffer resides on CPU; these totals do not measure peak RAM or GPU memory. \PONIX{} stores no exemplars, and RER has no router statistics. Totals are computed before rounding. One MiB is $2^{20}$ bytes.}
\label{tab:app-memory-comparison}
\end{table}

%% file: appendix/generated/compute-training.tex
\begin{adjustbox}{max width=\linewidth}
\begin{tabular}{@{}llrrr@{}}
\toprule
Backbone & Initialized experts & Single LoRA (no routing) & \PONIX{} & Change (\%) \\
\midrule
SmolVLA & 1 & $584.77\pm2.22$ & $459.63\pm3.86$ & $-21.40\pm0.82$ \\
SmolVLA & 10 & $584.59\pm0.50$ & $467.22\pm4.55$ & $-20.08\pm0.72$ \\
$\pi_0$ & 1 & $1990.49\pm0.30$ & $1913.18\pm1.02$ & $-3.88\pm0.06$ \\
$\pi_0$ & 10 & $1990.24\pm0.18$ & $1918.25\pm0.31$ & $-3.62\pm0.02$ \\
\bottomrule
\end{tabular}
\end{adjustbox}

%% file: appendix/generated/compute-inference.tex
\begin{adjustbox}{max width=\linewidth}
\begin{tabular}{@{}llrrr@{}}
\toprule
Backbone & Initialized experts & Single LoRA (no routing) & \PONIX{} & Change (\%) \\
\midrule
SmolVLA & 1 & $178.39\pm9.45$ & $175.45\pm2.31$ & $-1.45\pm5.65$ \\
SmolVLA & 10 & $178.39\pm9.45$ & $182.35\pm1.47$ & $2.38\pm4.48$ \\
$\pi_0$ & 1 & $170.34\pm0.66$ & $177.64\pm7.01$ & $4.29\pm4.25$ \\
$\pi_0$ & 10 & $170.34\pm0.66$ & $187.78\pm17.75$ & $10.25\pm10.60$ \\
\bottomrule
\end{tabular}
\end{adjustbox}

%% file: appendix/generated/compute-inference-repetitions.tex
\begin{tabular}{@{}llrrr@{}}
\toprule
Backbone & Repetition & Single LoRA (no routing) & \PONIX{}, 1 expert & \PONIX{}, 10 experts \\
\midrule
SmolVLA & 1 & 171.75 & 174.10 & 181.17 \\
SmolVLA & 2 & 174.22 & 178.11 & 181.89 \\
SmolVLA & 3 & 189.21 & 174.14 & 183.99 \\
$\pi_0$ & 1 & 170.03 & 185.67 & 208.26 \\
$\pi_0$ & 2 & 169.90 & 172.72 & 176.90 \\
$\pi_0$ & 3 & 171.10 & 174.54 & 178.17 \\
\bottomrule
\end{tabular}

%% file: appendix/generated/compute-routing.tex
\begin{tabular}{@{}lrrrr@{}}
\toprule
 & \multicolumn{2}{c}{Training update} & \multicolumn{2}{c}{Inference chunk} \\
\cmidrule(lr){2-3}\cmidrule(lr){4-5}
Backbone & 1 expert & 10 experts & 1 expert & 10 experts \\
\midrule
SmolVLA & $4.00\pm0.23$ & $8.30\pm0.16$ & $2.57\pm0.02$ & $5.70\pm0.04$ \\
$\pi_0$ & $7.09\pm0.12$ & $10.92\pm0.15$ & $2.99\pm0.01$ & $6.52\pm0.11$ \\
\bottomrule
\end{tabular}

%% file: appendix/clare.tex
\section{Comparison with CLARE}
\label{app:clare}

\paragraph{Implementation.}
We implement CLARE~\citep{clare} on frozen SmolVLA using rank-16 LoRA
branches with scaling factor $\alpha=16$ and no adapter dropout.
CLARE targets 33 of the 36 modules adapted by \PONIX{}, a difference of
only three modules (8.3\%): both adapt query and value projections in the
16 action-expert layers and the action-output projection, while CLARE
excludes the action-input projection and two action--timestep fusion
projections. These exclusions avoid reconstruction-based routing directly
on noisy-action and timestep-fusion inputs, although the retained action-side
modules can still depend on the denoising timestep. This is a SmolVLA
adaptation of CLARE; the original paper's preferred simulation configuration
expands observation-encoding modules on a different backbone.
At each task boundary, CLARE uses 32 calibration batches and a standardized
reconstruction-error threshold of 2.5 to select or expand adapters separately
at each targeted module. If no module expands, it adds an adapter at the
shallowest target. Policy training uses fixed module--adapter links and
updates only newly initialized adapters. Each visit also adds a reconstruction
discriminator per targeted module, including modules that reuse adapters.
We configure the discriminators to match the original CLARE setup as closely
as possible within our SmolVLA adaptation~\citep{clare}.
They have hidden dimension 256 and bottleneck dimension 128, and retain
the original fitting budget of 2,000 steps and learning rate $5\times10^{-4}$,
with error-statistics momentum 0.1. These steps are additional to the matched
policy-update budget. At inference, CLARE selects adapters per input by
minimum reconstruction error. In contrast,
\PONIX{} routes the whole adaptation expert using VLM representations.

\subsection{Continual Adaptation on LIBERO}
\label{app:clare-standard}

\paragraph{Protocol.}
We compare CLARE and \PONIX{} on the four LIBERO suites, each containing
ten tasks presented once in the same order. Both methods use SmolVLA,
batch size 128, and 5,000 adapter-training updates per task, for 50,000
policy updates per suite. CLARE then receives 2,000 additional
discriminator-update steps per task, preserving the full 5,000-step
adapter-training budget. Its total budget is therefore 7,000 optimization
steps per task: 5,000 for adapters + 2,000 for discriminators.
Other benchmark and evaluation settings follow Appendix~\ref{app:main}.
The routing analysis below uses one training run per method and suite
(seed 1000); no training-seed variability is estimated.

\paragraph{Policy performance.}
Table~\ref{tab:clare-performance} compares completed evaluations on
LIBERO-10, Spatial, Object, and Goal. Each suite contains all 55 evaluations
of seen tasks at collection boundaries, with 50 rollouts per evaluation.
We use evaluation seed 1000 for both methods, selecting the corresponding
\PONIX{} results from the main experiment rather than its three-seed
average. Metrics follow Appendix~\ref{app:metrics}; SR measures acquisition,
while final SR averages all ten tasks after the final collection.
Both methods' means weight the four completed suites equally.

\begin{table}[htbp]
\centering\small
\input{appendix/generated/clare-performance}
\caption{\textbf{Continual policy performance on LIBERO with SmolVLA.}
SR, AUC, and final SR are percentages; NBT is in percentage points.
Both methods use evaluation seed 1000 and 50 rollouts per task and
checkpoint. Means weight all four suites equally; no variability across
seeds is estimated in this comparison.}
\label{tab:clare-performance}
\end{table}

Across the four suites, \PONIX{} achieves 66.2\% acquisition SR and
66.2\% AUC, compared with CLARE's 60.6\% and 60.5\%, respectively.
Mean final SR is 66.2\% for \PONIX{} and 60.4\% for CLARE.
CLARE performs better on Spatial, reaching 73.4\% AUC versus 71.0\%,
while \PONIX{} performs better on LIBERO-10, Object, and Goal.
On LIBERO-10, \PONIX{} achieves 45.7\% AUC and 45.4\% final SR,
compared with CLARE's 39.0\% and 38.8\%.
CLARE retains its acquisition performance on LIBERO-10, Spatial, and
Object, but exhibits 2.7 percentage
points of NBT on Goal, where \PONIX{} has approximately zero NBT.
Thus, the completed evaluations favor \PONIX{} on average while showing
that CLARE remains competitive on Spatial.


\paragraph{Training allocation.}
We reconstruct CLARE's training assignments from the adapter-link histories
in its completed checkpoints and use \PONIX{}'s complete training routing
logs. A CLARE adapter is identified by its target module and local adapter
index. We group all adapters initialized during one task visit into an
\emph{origin group}, treated as one expert for allocation analysis.
A visit may select adapters from several groups; we retain these fractions
rather than replacing them with a majority label. CLARE fractions weight
its 33 target modules equally, while \PONIX{} fractions weight training
inputs within a visit. These units describe allocation patterns, not equal
parameter counts. Resource comparisons use measured storage below.

Let $A_{v,g}$ denote the fraction of assignments at visit $v$ to origin
group $g$, with $\sum_g A_{v,g}=1$. Current-task allocation is the mean
of $A_{v,v}$; its complement measures sharing with earlier groups.
To quantify isolation, let $B_{t,g}$ sum the rows of $A$ belonging to
underlying task $t$, and define assignment-weighted group purity as
\begin{equation}
 P=\frac{\sum_g\max_t B_{t,g}}{\sum_{t,g}B_{t,g}}.
 \label{eq:clare-group-purity}
\end{equation}
For the standard stream, $B=A$ because every task appears once.
Higher purity indicates less sharing across distinct tasks; it does not
establish better policy performance and can remain high under excessive
expansion. CLARE's fixed training links also differ from its dynamic
inference router, so these measurements are not inference-routing accuracy.

\input{appendix/assets/clare_standard/table}

\begin{figure}[htbp]
\centering
\includegraphics[width=\linewidth]{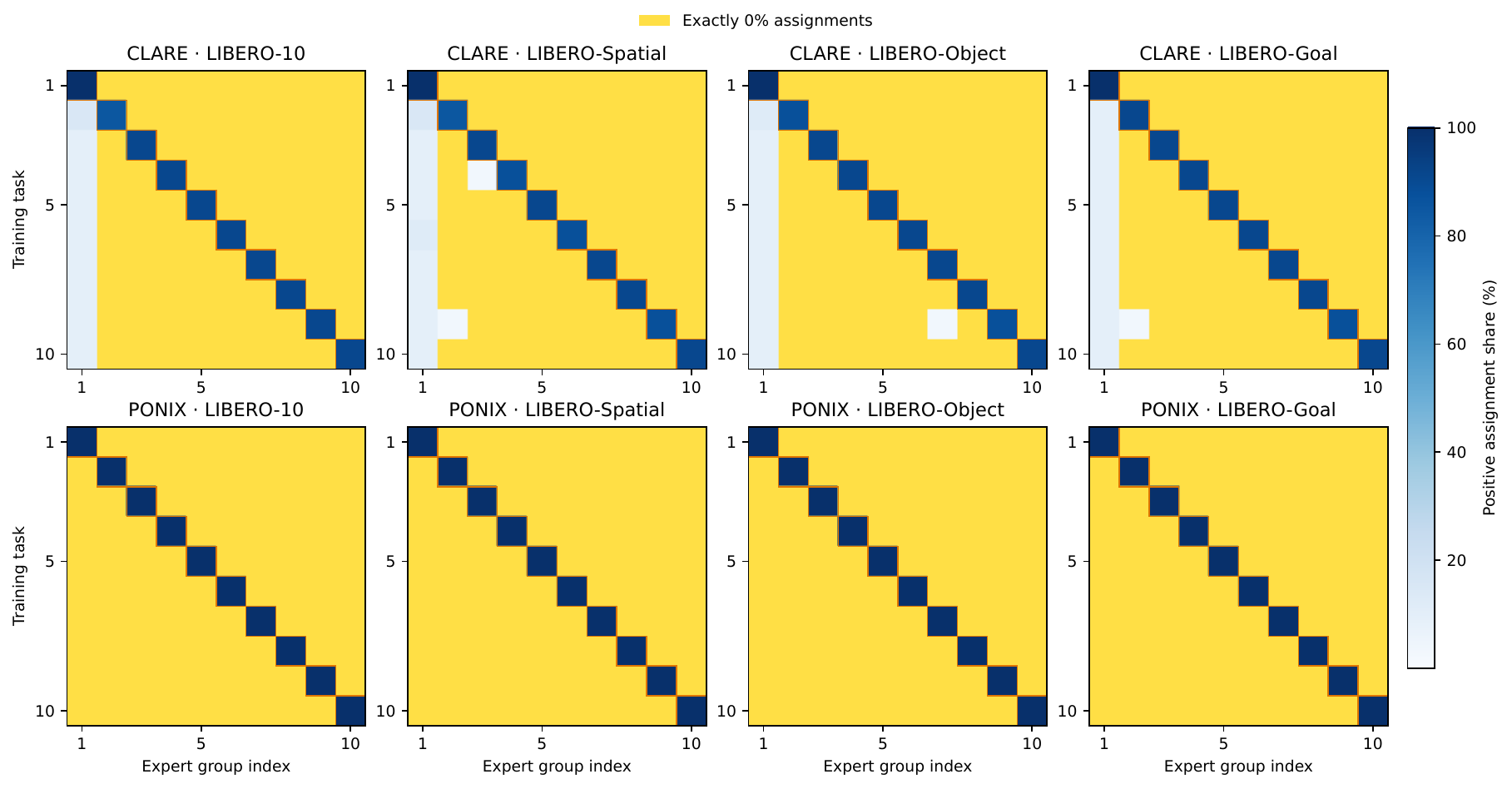}
\caption{\textbf{Training allocation on the standard LIBERO stream.}
Rows identify the current task and columns identify the task that
initialized the selected adapters. Yellow denotes exactly zero assignments;
blue intensity gives positive shares. Orange outlines mark each task's
own group. CLARE shares a fraction of its targeted modules with earlier
tasks, whereas \PONIX{} selects a separate expert for every task.}
\label{fig:clare-standard-origins}
\end{figure}

Table~\ref{tab:clare-standard-routing} and
Figure~\ref{fig:clare-standard-origins} show that CLARE predominantly
allocates task-specific adapters while sharing some modules.
Averaging the four suites equally, 91.1\% of its assignments select the
current task's group and 8.9\% select earlier groups; group purity is
91.1\%. \PONIX{} assigns all training inputs to their task's group on
these four suites, with 100\% purity. Sharing is an intended capability
of CLARE and should not itself be interpreted as a policy failure.

\paragraph{Storage overhead.}

We report cumulative tensor storage for adapters, discriminators or
router, and routing statistics after each completed task visit, using
$1\,\mathrm{MiB}=2^{20}$ bytes, consistent with the main storage comparison.
We exclude the shared frozen backbone,
optimizer state, demonstrations, historical checkpoint copies, logging
history, JSON configuration metadata, and serialization headers.
Local checkpoint tensor sizes are read from their shapes and dtypes.
This is persistent learned-module storage, not peak GPU memory.

\begin{figure}[htbp]
\centering
\includegraphics[width=\linewidth]{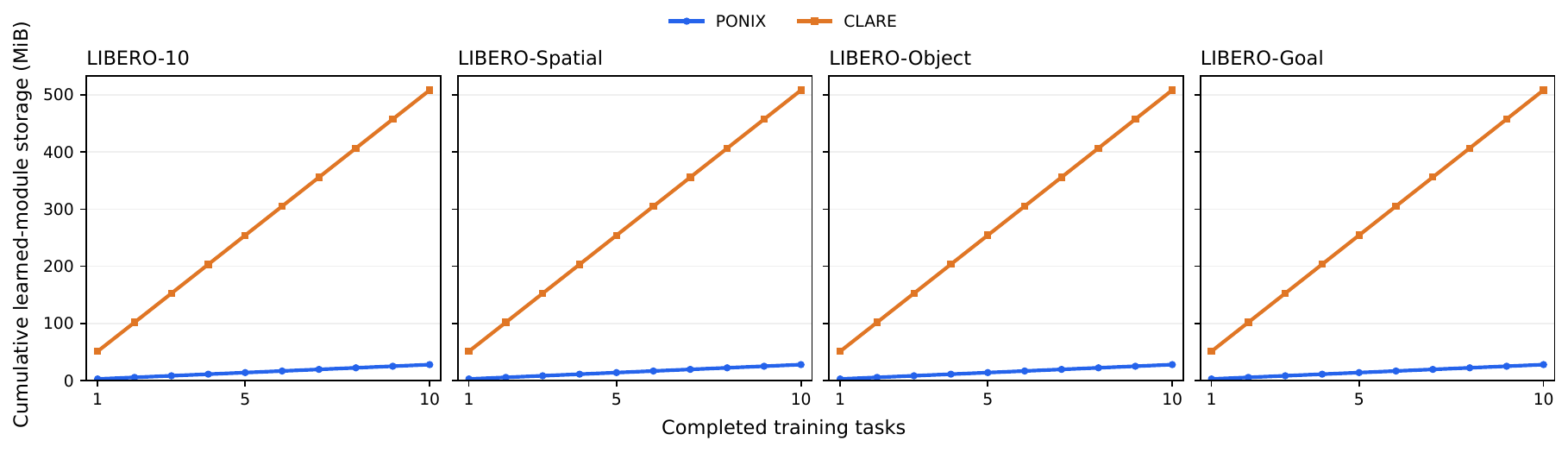}
\caption{\textbf{Persistent storage over the standard task stream.}
Learned-tensor storage for CLARE and \PONIX{} after each
of ten LIBERO tasks, including adapters, discriminators/router, and routing
statistics. Logging metadata and file headers are excluded.
All panels use the same storage scale.}
\label{fig:clare-standard-storage}
\end{figure}

Figure~\ref{fig:clare-standard-storage} shows storage growth over ten
tasks. Mean final storage across the four suites is 508.2~MiB for CLARE
and 27.9~MiB for \PONIX{}. Table~\ref{tab:clare-standard-storage}
separates adapter storage from discriminator/router storage.
CLARE's greater total storage in this implementation
primarily reflects its reconstruction discriminators, despite using
slightly fewer adaptation targets and sharing some adapters.

\begin{table}[htbp]
\centering\small
\begin{tabular}{@{}lrrr@{}}
\toprule
Method & Adapters & Discriminators/router & Total \\
\midrule
CLARE & 22.5 & 485.7 & 508.2 \\
\PONIX{} & 27.7 & 0.15 & 27.9 \\
\bottomrule
\end{tabular}
\caption{\textbf{Final storage breakdown on LIBERO (MiB).}
Values average the four suites after ten tasks. Discriminator/router
storage includes routing statistics. Totals are computed before rounding;
the shared backbone, training state, logging metadata, and file headers
are excluded.}
\label{tab:clare-standard-storage}
\end{table}

\subsection{Task Revisitation under Paraphrased Instructions}
\label{app:clare-revisit}

\paragraph{Protocol and routing analysis.}
We use the two-pass protocol from Section~\ref{sec:exp-revisit} and
Appendix~\ref{app:split}: each task's demonstrations are divided into
two disjoint trajectory groups, and the second visit uses a paraphrased
instruction. Each visit receives 2,500 policy updates. All four suites
use completed update-50,000 checkpoints, with 20 calibrated CLARE links
per target module, and complete \PONIX{} training routing logs.
We retain separate origin groups for first visits and revisits, even when
they represent the same underlying task, to distinguish reuse from expansion.

Visits $t$ and $t+10$ correspond to the same task for $t=1,\ldots,10$.
\emph{First own} averages $A_{t,t}$; \emph{revisit own} averages
$A_{t+10,t}$. On revisits, \emph{other old} sums assignments to first-pass
groups other than $t$, and \emph{revisit-created} sums assignments to all
second-pass groups. The three revisit fractions sum to 100\%.
Revisit-created includes both fresh allocation and reuse of a group
initialized earlier in the second pass.
\emph{Same path} measures the fraction of CLARE modules selecting the exact
same physical adapter on both visits; for \PONIX{}, it measures second-visit
assignment to the dominant first-visit expert. It credits retained sharing
even if the adapter originated from a different task. Purity uses
$B_{t,g}=A_{t,g}+A_{t+10,g}$ in Eq.~\eqref{eq:clare-group-purity}.

\input{appendix/assets/clare_revisit/table}

\begin{figure}[htbp]
\centering
\includegraphics[width=\linewidth]{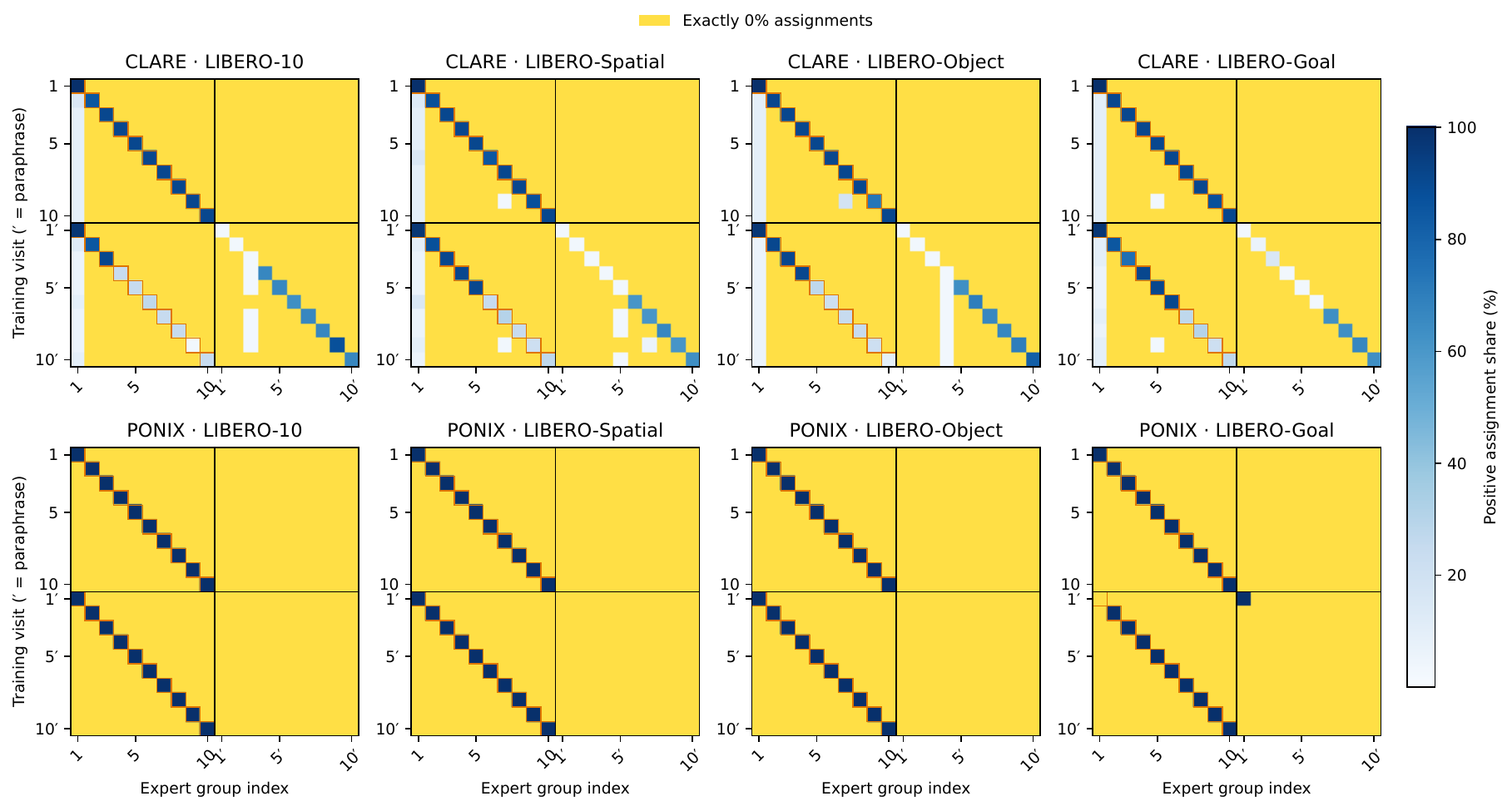}
\caption{\textbf{Training assignments by adapter initialization visit.}
Rows are training visits and columns are origin groups; primes mark the
paraphrased second pass. Yellow marks exactly zero assignments; blue
intensity gives positive assignment shares. Shares refer to targeted modules for
CLARE and training inputs for \PONIX{}. Orange outlines mark the original
task's group, including on revisits. Bottom-left mass indicates reuse of
first-pass groups, while bottom-right mass indicates allocation to groups
created during the second pass. CLARE's mixed rows remain visible rather
than being reduced to a single expert label.}
\label{fig:clare-revisit-origins}
\end{figure}

\begin{figure}[htbp]
\centering
\includegraphics[width=\linewidth]{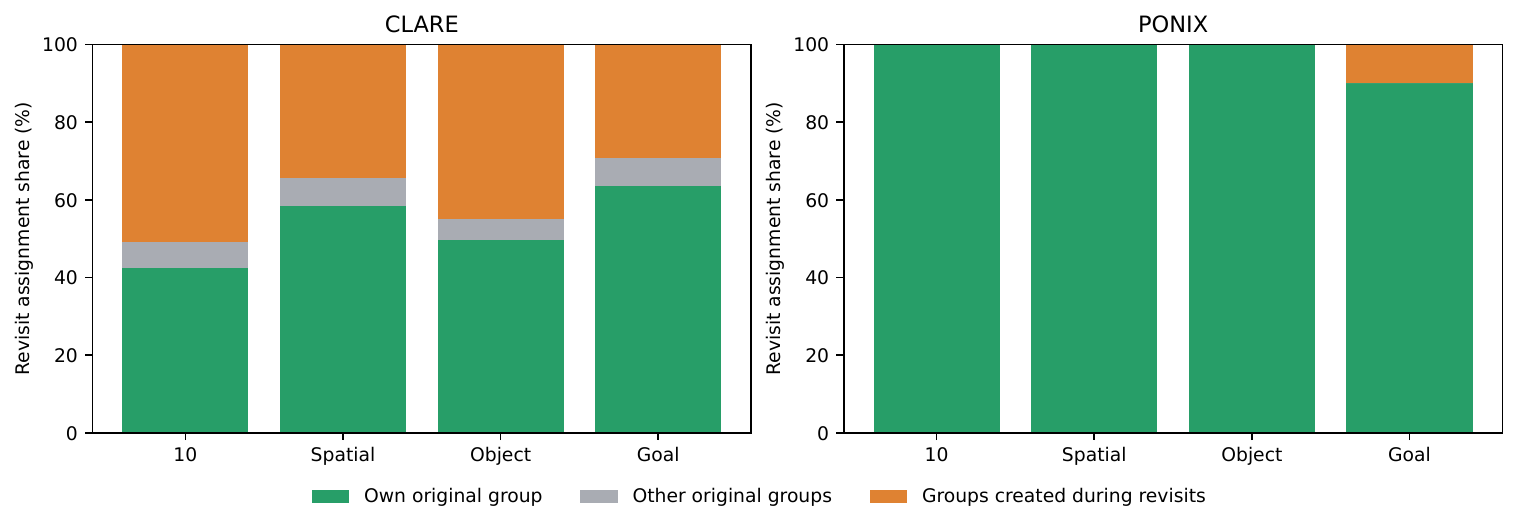}
\caption{\textbf{Where assignments go on paraphrased revisits.}
Each bar averages ten revisits, separating the task's own original group,
other first-pass groups, and groups created during revisitation.
CLARE uses a mixture of retained and new module adapters; \PONIX{} returns
to the original group for all inputs on three suites and 90\% on Goal.}
\label{fig:clare-revisit-breakdown}
\end{figure}

\paragraph{Expert reuse.}
Averaging the four suites equally, CLARE assigns 53.6\% of revisit modules
to their task's original group, 6.7\% to other first-pass groups, and
39.8\% to groups created during revisitation. Its exact per-module path
agreement is 60.2\%, and group purity is 91.5\%.
\PONIX{} reuses the original group for 97.5\% of training inputs, with
the remaining 2.5\% assigned to a new group on LIBERO-Goal; purity remains
100\%. Figures~\ref{fig:clare-revisit-origins}
and~\ref{fig:clare-revisit-breakdown} show that CLARE exhibits substantial
partial reuse but does not consistently recover its original task-specific
allocation. Because CLARE always adds some capacity at each visit, expansion
alone cannot diagnose a failure to recognize recurrence. Both instruction
wording and trajectory subsets change on revisitation; an unchanged-instruction
control would be needed to isolate the effect of paraphrasing. These
training assignments do not establish relative execution success.

\begin{figure}[htbp]
\centering
\includegraphics[width=\linewidth]{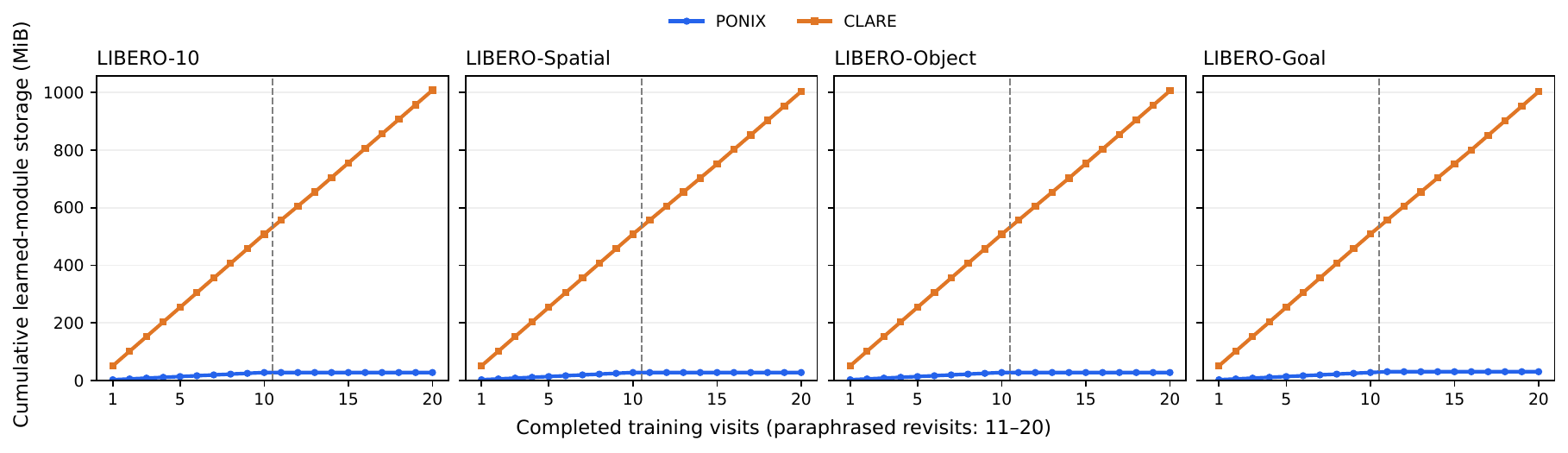}
\caption{\textbf{Persistent storage under paraphrased revisitation.}
Cumulative learned-tensor storage after each of twenty visits.
The dashed line marks the start of paraphrased revisits. Accounting is
identical to Figure~\ref{fig:clare-standard-storage}.}
\label{fig:clare-revisit-storage}
\end{figure}

\paragraph{Storage overhead.}
We use the same tensor-storage accounting as in the standard experiment.
CLARE sizes are reconstructed from saved adapter-link histories and matching
per-module tensor sizes, with one discriminator per module per visit.
Figure~\ref{fig:clare-revisit-storage} extends the comparison to twenty
visits. Mean storage increases from 508.1 to 1,004.9~MiB for CLARE
between the first and second pass, compared with 27.9 to 28.6~MiB for
\PONIX{}. CLARE adds a discriminator at each target module on every
visit, including when it reuses an adapter. Its growth therefore reflects
both discriminator accumulation and adapter expansion, and cannot be
interpreted as a direct measure of failed adapter reuse.

Table~\ref{tab:clare-revisit-round-storage} compares total learned-tensor
storage after the first and second rounds (visits 10 and 20).
It includes adapters and discriminators/router, but excludes metadata and
serialization headers so that changes in bookkeeping do not count as
model growth. \PONIX{} has exactly zero storage growth on LIBERO-10,
Spatial, and Object, and 10.0\% growth on Goal. CLARE's total tensor
storage grows by 97.2--98.3\%, including the discriminators added on
every revisit even when adapters are reused.

\begin{table}[htbp]
\centering\small
\input{appendix/assets/clare_revisit/round_storage}
\caption{\textbf{Total learned-tensor storage across revisitation rounds.}
Round 1 ends at visit 10 and round 2 at visit 20. Storage includes adapters,
discriminators/router, and routing statistics; it excludes the shared
backbone, training state, metadata, and file headers, following the same
accounting as Figure~\ref{fig:clare-revisit-storage}.
Growth is $100(S_2/S_1-1)$, computed before rounding.
Mean storage weights suites equally; mean growth is computed from the
two mean storage values. One MiB is $2^{20}$ bytes.}
\label{tab:clare-revisit-round-storage}
\end{table}

\subsection{Inference Computational Overhead}
\label{app:clare-inference}

We compare total action-chunk prediction latency for CLARE and \PONIX{}
using SmolVLA checkpoints after one and ten LIBERO-Spatial tasks.
The benchmark uses an NVIDIA RTX PRO 6000 Blackwell Server Edition GPU,
batch size one, ten denoising steps, and 50-action chunks, retaining
checkpoint precision. Both methods receive the same recorded input corpus.
Each repetition uses 100 warm-up predictions followed by 1,000 measured
predictions; CLARE measurements include discriminator-based adapter
selection. Preprocessing and input transfer are outside the timed scope.
The comparison uses three repetitions per condition, all with complete
timing windows. We report mean latency and sample standard deviation
across repetition means, together with the mean and sample standard
deviation of the three per-run 95th-percentile (P95) latencies.
Relative latency is the ratio of the methods' mean latencies at the same
number of learned tasks. We reuse the \PONIX{} measurements from
Appendix~\ref{app:compute}; the two methods were benchmarked in separate
sessions on the same GPU, rather than as interleaved paired runs.
This measures inference cost; CLARE's additional discriminator-fitting
steps are not included.

\begin{table}[htbp]
\centering\small
\input{appendix/generated/clare-inference}
\caption{\textbf{Inference latency for CLARE and \PONIX{}.}
Latency is measured per 50-action chunk. Entries report mean $\pm$ sample
standard deviation across three repetitions; P95 summarizes per-run tail
latency. Relative latency is normalized to \PONIX{} at the same task count.
Tasks learned denotes stream progress, not CLARE's number of adapters.}
\label{tab:clare-inference}
\end{table}

Table~\ref{tab:clare-inference} shows that CLARE takes 415.05\,ms per chunk
after one task and 809.19\,ms after ten tasks, compared with 175.45\,ms and
182.35\,ms for \PONIX{}. CLARE's total latency is therefore $2.37\times$
and $4.44\times$ that of \PONIX{}, respectively. From one to ten tasks,
CLARE's latency increases by approximately 95\%, while \PONIX{} increases
by 3.9\%. Mean per-run P95 latency also rises for CLARE, from 491.14\,ms
to 908.35\,ms. This growth is consistent with evaluating an increasing
bank of reconstruction discriminators at each targeted module. These
measurements characterize the complete SmolVLA implementations; they do
not isolate discriminator evaluation from other execution-path differences.


%% file: appendix/generated/clare-performance.tex
\begin{tabular}{@{}llrrrr@{}}
\toprule
Suite & Method & SR $\uparrow$ & NBT $\downarrow$ & AUC $\uparrow$ & Final SR $\uparrow$ \\
\midrule
10 & CLARE & 38.0 & -0.9 & 39.0 & 38.8 \\
10 & \PONIX{} & 46.0 & 0.4 & 45.7 & 45.4 \\
Spatial & CLARE & 72.6 & -1.1 & 73.4 & 73.8 \\
Spatial & \PONIX{} & 70.8 & -0.2 & 71.0 & 71.2 \\
Object & CLARE & 62.6 & 0.0 & 62.6 & 62.6 \\
Object & \PONIX{} & 69.8 & 0.0 & 69.8 & 69.8 \\
Goal & CLARE & 69.4 & 2.7 & 66.8 & 66.2 \\
Goal & \PONIX{} & 78.4 & 0.0 & 78.4 & 78.4 \\
\midrule
Mean (4 suites) & CLARE & 60.6 & 0.2 & 60.5 & 60.4 \\
Mean (4 suites) & \PONIX{} & 66.2 & 0.0 & 66.2 & 66.2 \\
\bottomrule
\end{tabular}

%% file: appendix/assets/clare_standard/table.tex
\begin{table}[htbp]
\centering\small
\begin{tabular}{@{}llrrr@{}}
\toprule
Suite & Method & Current-task group (\%) & Earlier groups (\%) & Purity (\%) \\
\midrule
10 & CLARE & 91.2 & 8.8 & 91.2 \\
10 & \PONIX{} & 100.0 & 0.0 & 100.0 \\
Spatial & CLARE & 90.3 & 9.7 & 90.3 \\
Spatial & \PONIX{} & 100.0 & 0.0 & 100.0 \\
Object & CLARE & 91.2 & 8.8 & 91.2 \\
Object & \PONIX{} & 100.0 & 0.0 & 100.0 \\
Goal & CLARE & 91.5 & 8.5 & 91.5 \\
Goal & \PONIX{} & 100.0 & 0.0 & 100.0 \\
\midrule
Mean & CLARE & 91.1 & 8.9 & 91.1 \\
Mean & \PONIX{} & 100.0 & 0.0 & 100.0 \\
\bottomrule
\end{tabular}
\caption{Training allocation on the standard LIBERO stream. Assignments are averaged over tasks, then suites. CLARE fractions weight targeted modules equally; PONIX fractions weight inputs within each task. Earlier-group assignments denote sharing, not measured policy failures.}
\label{tab:clare-standard-routing}
\end{table}

%% file: appendix/assets/clare_revisit/table.tex
\begin{table}[htbp]
\centering\small
\setlength{\tabcolsep}{4pt}
\begin{tabular}{@{}llrrrrrrr@{}}
\toprule
Suite & Method & First own & Revisit own & Other old & Revisit-created & Same path & Purity & MiB \\
\midrule
10 & CLARE & 91.2 & 42.4 & 6.7 & 50.9 & 49.1 & 91.5 & 1007.8 \\
10 & \PONIX{} & 100.0 & 100.0 & 0.0 & 0.0 & 100.0 & 100.0 & 27.9 \\
Spatial & CLARE & 90.6 & 58.5 & 7.3 & 34.2 & 65.8 & 90.9 & 1003.4 \\
Spatial & \PONIX{} & 100.0 & 100.0 & 0.0 & 0.0 & 100.0 & 100.0 & 27.9 \\
Object & CLARE & 90.0 & 49.7 & 5.5 & 44.8 & 55.2 & 91.4 & 1005.6 \\
Object & \PONIX{} & 100.0 & 100.0 & 0.0 & 0.0 & 100.0 & 100.0 & 27.9 \\
Goal & CLARE & 91.5 & 63.6 & 7.3 & 29.1 & 70.9 & 92.1 & 1002.5 \\
Goal & \PONIX{} & 100.0 & 90.0 & 0.0 & 10.0 & 90.0 & 100.0 & 30.7 \\
\midrule
Mean & CLARE & 90.8 & 53.6 & 6.7 & 39.8 & 60.2 & 91.5 & 1004.9 \\
Mean & \PONIX{} & 100.0 & 97.5 & 0.0 & 2.5 & 97.5 & 100.0 & 28.6 \\
\bottomrule
\end{tabular}
\caption{Training allocation under paraphrased revisitation. All assignment metrics are percentages; MiB reports final learned-tensor storage, including adapters and discriminators/router; the shared backbone, training state, logging metadata, and file headers are excluded. Definitions and coverage are given in the text. Means weight suites equally.}
\label{tab:clare-revisit-routing}
\end{table}

%% file: appendix/assets/clare_revisit/round_storage.tex
\begin{tabular}{@{}llrrr@{}}
\toprule
Suite & Method & After round 1 (MiB) & After round 2 (MiB) & Growth (\%) \\
\midrule
10 & CLARE & 508.2 & 1007.8 & +98.3 \\
10 & \PONIX{} & 27.9 & 27.9 & +0.0 \\
Spatial & CLARE & 508.1 & 1003.4 & +97.5 \\
Spatial & \PONIX{} & 27.9 & 27.9 & +0.0 \\
Object & CLARE & 507.8 & 1005.6 & +98.0 \\
Object & \PONIX{} & 27.9 & 27.9 & +0.0 \\
Goal & CLARE & 508.3 & 1002.5 & +97.2 \\
Goal & \PONIX{} & 27.9 & 30.7 & +10.0 \\
\midrule
Mean & CLARE & 508.1 & 1004.9 & +97.8 \\
Mean & \PONIX{} & 27.9 & 28.6 & +2.5 \\
\bottomrule
\end{tabular}

%% file: appendix/generated/clare-inference.tex
\begin{tabular}{@{}llrrr@{}}
\toprule
Tasks learned & Method & Mean latency (ms) & P95 latency (ms) & Relative latency \\
\midrule
1 & \PONIX{} & $175.45\pm2.31$ & $194.49\pm28.27$ & $1.00\times$ \\
1 & CLARE & $415.05\pm18.59$ & $491.14\pm47.95$ & $2.37\times$ \\
10 & \PONIX{} & $182.35\pm1.47$ & $187.73\pm2.73$ & $1.00\times$ \\
10 & CLARE & $809.19\pm15.99$ & $908.35\pm51.49$ & $4.44\times$ \\
\bottomrule
\end{tabular}

%% file: ref/benchmark.bib
@inproceedings{libero,
  author    = {Liu, Bo and Zhu, Yifeng and Gao, Chongkai and Feng, Yihao and Liu, Qiang and Zhu, Yuke and Stone, Peter},
  booktitle = {Advances in Neural Information Processing Systems},
  doi       = {10.52202/075280-1939},
  editor    = {A. Oh and T. Naumann and A. Globerson and K. Saenko and M. Hardt and S. Levine},
  pages     = {44776--44791},
  publisher = {Curran Associates, Inc.},
  title     = {LIBERO: Benchmarking Knowledge Transfer for Lifelong Robot Learning},
  url       = {https://proceedings.neurips.cc/paper_files/paper/2023/file/8c3c666820ea055a77726d66fc7d447f-Paper-Datasets_and_Benchmarks.pdf},
  volume    = {36},
  year      = {2023}
}

@inproceedings{metaworld,
  title     = {Meta-World: A Benchmark and Evaluation for Multi-Task and Meta Reinforcement Learning},
  author    = {Yu, Tianhe and Quillen, Deirdre and He, Zhanpeng and Julian, Ryan and Hausman, Karol and Finn, Chelsea and Levine, Sergey},
  booktitle = {Proceedings of the Conference on Robot Learning},
  pages     = {1094--1100},
  year      = {2020},
  editor    = {Kaelbling, Leslie Pack and Kragic, Danica and Sugiura, Komei},
  volume    = {100},
  series    = {Proceedings of Machine Learning Research},
  month     = {30 Oct--01 Nov},
  publisher = {PMLR},
  url       = {https://proceedings.mlr.press/v100/yu20a.html}
}


%% file: ref/others.bib
@article{ewc,
  author  = {James Kirkpatrick  and Razvan Pascanu  and Neil Rabinowitz  and Joel Veness  and Guillaume Desjardins  and Andrei A. Rusu  and Kieran Milan  and John Quan  and Tiago Ramalho  and Agnieszka Grabska-Barwinska  and Demis Hassabis  and Claudia Clopath  and Dharshan Kumaran  and Raia Hadsell },
  title   = {Overcoming catastrophic forgetting in neural networks},
  journal = {Proceedings of the National Academy of Sciences},
  volume  = {114},
  number  = {13},
  pages   = {3521-3526},
  year    = {2017},
  doi     = {10.1073/pnas.1611835114},
  url     = {https://www.pnas.org/doi/abs/10.1073/pnas.1611835114},
  eprint  = {https://www.pnas.org/doi/pdf/10.1073/pnas.1611835114}
}

@inproceedings{si,
  title     = {Continual Learning Through Synaptic Intelligence},
  author    = {Friedemann Zenke and Ben Poole and Surya Ganguli},
  booktitle = {Proceedings of the 34th International Conference on Machine Learning},
  pages     = {3987--3995},
  year      = {2017},
  editor    = {Precup, Doina and Teh, Yee Whye},
  volume    = {70},
  series    = {Proceedings of Machine Learning Research},
  month     = {06--11 Aug},
  publisher = {PMLR},
  url       = {https://proceedings.mlr.press/v70/zenke17a.html}
}

@inproceedings{lora,
  title     = {Lo{RA}: Low-Rank Adaptation of Large Language Models},
  author    = {Edward J Hu and Yelong Shen and Phillip Wallis and Zeyuan Allen-Zhu and Yuanzhi Li and Shean Wang and Lu Wang and Weizhu Chen},
  booktitle = {International Conference on Learning Representations},
  year      = {2022},
  url       = {https://openreview.net/forum?id=nZeVKeeFYf9}
}

@article{welford,
  author    = {B. P. Welford},
  title     = {Note on a Method for Calculating Corrected Sums of Squares and Products},
  journal   = {Technometrics},
  volume    = {4},
  number    = {3},
  pages     = {419--420},
  year      = {1962},
  publisher = {Taylor \& Francis},
  doi       = {10.1080/00401706.1962.10490022},
  url       = {https://www.tandfonline.com/doi/abs/10.1080/00401706.1962.10490022},
  eprint    = {https://www.tandfonline.com/doi/pdf/10.1080/00401706.1962.10490022}
}

@inproceedings{chan1982,
  author    = {Chan, T. F.
               and Golub, G. H.
               and LeVeque, R. J.},
  editor    = {Caussinus, H.
               and Ettinger, P.
               and Tomassone, R.},
  title     = {Updating Formulae and a Pairwise Algorithm for Computing Sample Variances},
  booktitle = {COMPSTAT 1982 5th Symposium held at Toulouse 1982},
  year      = {1982},
  publisher = {Physica-Verlag HD},
  address   = {Heidelberg},
  pages     = {30--41},
  isbn      = {978-3-642-51461-6}
}

@inproceedings{sparsemoe,
  title     = {Outrageously Large Neural Networks: The Sparsely-Gated Mixture-of-Experts Layer},
  author    = {Noam Shazeer and *Azalia Mirhoseini and *Krzysztof Maziarz and Andy Davis and Quoc Le and Geoffrey Hinton and Jeff Dean},
  booktitle = {International Conference on Learning Representations},
  year      = {2017},
  url       = {https://openreview.net/forum?id=B1ckMDqlg}
}

@article{switch,
  author  = {William Fedus and Barret Zoph and Noam Shazeer},
  title   = {Switch Transformers: Scaling to Trillion Parameter Models with Simple and Efficient Sparsity},
  journal = {Journal of Machine Learning Research},
  year    = {2022},
  volume  = {23},
  number  = {120},
  pages   = {1--39},
  url     = {http://jmlr.org/papers/v23/21-0998.html}
}

@inproceedings{moecltheory,
  title     = {Theory on Mixture-of-Experts in Continual Learning},
  author    = {Hongbo Li and Sen Lin and Lingjie Duan and Yingbin Liang and Ness Shroff},
  booktitle = {The Thirteenth International Conference on Learning Representations},
  year      = {2025},
  url       = {https://openreview.net/forum?id=7XgKAabsPp}
}

@inproceedings{sema,
  author    = {Wang, Huiyi and Lu, Haodong and Yao, Lina and Gong, Dong},
  title     = {Self-Expansion of Pre-trained Models with Mixture of Adapters for Continual Learning},
  booktitle = {Proceedings of the IEEE/CVF Conference on Computer Vision and Pattern Recognition (CVPR)},
  month     = {June},
  year      = {2025},
  pages     = {10087-10098}
}

@inproceedings{slao,
  title     = {Merge before Forget: A Single Lo{RA} Continual Learning via Continual Merging},
  author    = {Fuli Qiao and Mehrdad Mahdavi},
  booktitle = {The Fourteenth International Conference on Learning Representations},
  year      = {2026},
  url       = {https://openreview.net/forum?id=i1Rj7yU6eF}
}


%% file: ref/robot_cl.bib
@inproceedings{lotus,
  author    = {Wan, Weikang and Zhu, Yifeng and Shah, Rutav and Zhu, Yuke},
  booktitle = {2024 IEEE International Conference on Robotics and Automation (ICRA)},
  title     = {LOTUS: Continual Imitation Learning for Robot Manipulation Through Unsupervised Skill Discovery},
  year      = {2024},
  volume    = {},
  number    = {},
  pages     = {537-544},
  doi       = {10.1109/ICRA57147.2024.10611129}
}

@inproceedings{tail,
  title     = {{TAIL}: Task-specific Adapters for Imitation Learning with Large Pretrained Models},
  author    = {Zuxin Liu and Jesse Zhang and Kavosh Asadi and Yao Liu and Ding Zhao and Shoham Sabach and Rasool Fakoor},
  booktitle = {The Twelfth International Conference on Learning Representations},
  year      = {2024},
  url       = {https://openreview.net/forum?id=RRayv1ZPN3}
}

@article{simplerecipeworks,
  title   = {Simple Recipe Works: Vision-Language-Action Models are Natural Continual Learners with Reinforcement Learning},
  author  = {Jiaheng Hu and Jay Shim and Chen Tang and Yoonchang Sung and Bo Liu and Peter Stone and Roberto Martín-Martín},
  journal = {Reinforcement Learning Journal},
  volume  = {7},
  pages   = {},
  year    = {2026}
}

@inproceedings{forgetmenot,
  title     = {Pretrained Vision-Language-Action Models are Surprisingly Resistant to Forgetting in Continual Learning},
  author    = {Huihan Liu and Changyeon Kim and Bo Liu and Minghuan Liu and Yuke Zhu},
  booktitle = {Forty-third International Conference on Machine Learning},
  year      = {2026},
  url       = {https://openreview.net/forum?id=VzdSHEab4G}
}

@article{dmpel,
  title   = {Dynamic Mixture of Progressive Parameter-Efficient Expert Library for Lifelong Robot Learning},
  author  = {Yuheng Lei and Sitong Mao and Shunbo Zhou and Hongyuan Zhang and Xuelong Li and Ping Luo},
  journal = {Transactions on Machine Learning Research},
  issn    = {2835-8856},
  year    = {2026},
  url     = {https://openreview.net/forum?id=MHVBrjS8cG},
  note    = {}
}

@article{clare,
  author   = {Römer, Ralf and Zhang, Yi and Li, Yuming and Schoellig, Angela P.},
  journal  = {IEEE Robotics and Automation Letters},
  title    = {CLARE: Continual Learning for Vision-Language-Action Models via Autonomous Adapter Routing and Expansion},
  year     = {2026},
  volume   = {11},
  number   = {7},
  pages    = {8331-8338},
  doi      = {10.1109/LRA.2026.3693992}
}

@inproceedings{sdp,
  title     = {Sparse Diffusion Policy:  A Sparse, Reusable, and Flexible Policy for Robot Learning},
  author    = {Yixiao Wang and Yifei Zhang and Mingxiao Huo and Thomas Tian and Xiang Zhang and Yichen Xie and Chenfeng Xu and Pengliang Ji and Wei Zhan and Mingyu Ding and Masayoshi Tomizuka},
  booktitle = {8th Annual Conference on Robot Learning},
  year      = {2024},
  url       = {https://openreview.net/forum?id=zeYaLS2tw5}
}

@inproceedings{skillscrafter,
  title     = {Lifelong Language-Conditioned Robotic Manipulation Learning},
  author    = {Wang, Xudong and Han, Zebin and Liu, Zhiyu and Li, Gan and Dong, Jiahua and Liu, Baichen and Liu, Lianqing and Han, Zhi},
  booktitle = {Proceedings of the AAAI Conference on Artificial Intelligence},
  volume    = {40},
  number    = {22},
  pages     = {18629--18637},
  year      = {2026},
  doi       = {10.1609/aaai.v40i22.38930},
  url       = {https://ojs.aaai.org/index.php/AAAI/article/view/38930}
}

@inproceedings{iscil,
  author    = {Lee, Daehee and Yoo, Minjong and Kim, Woo Kyung and Choi, Wonje and Woo, Honguk},
  booktitle = {Advances in Neural Information Processing Systems},
  doi       = {10.52202/079017-0549},
  editor    = {A. Globerson and L. Mackey and D. Belgrave and A. Fan and U. Paquet and J. Tomczak and C. Zhang},
  pages     = {17286--17312},
  publisher = {Curran Associates, Inc.},
  title     = {Incremental Learning of Retrievable Skills For Efficient Continual Task Adaptation},
  url       = {https://proceedings.neurips.cc/paper_files/paper/2024/file/1f0832859514e53a0e4f229fc9b3a4a2-Paper-Conference.pdf},
  volume    = {37},
  year      = {2024}
}

@inproceedings{mlr,
  author    = {Yu, Fanqi and Tiezzi, Matteo and Apicella, Tommaso and Beyan, Cigdem and Murino, Vittorio},
  title     = {Lifelong Imitation Learning with Multimodal Latent Replay and Incremental Adjustment},
  booktitle = {Proceedings of the IEEE/CVF Conference on Computer Vision and Pattern Recognition (CVPR)},
  month     = {June},
  year      = {2026},
  pages     = {6740-6749}
}

@inproceedings{orthoskillvla,
  title     = {Continual Skill Learning via Gradient-Informed Skill Subspace Adaptation},
  author    = {Jiaqi Wang, Zhou Fang, Qiongfeng Shi and Yi Zhou},
  booktitle = {Proceedings of the Chinese Conference on Pattern Recognition and Computer Vision (PRCV)},
  year      = {2026}
}

@misc{crlvla,
  title         = {CRL-VLA: Continual Vision-Language-Action Learning},
  author        = {Qixin Zeng and Shuo Zhang and Hongyin Zhang and Renjie Wang and Han Zhao and Libang Zhao and Runze Li and Donglin Wang and Chao Huang},
  year          = {2026},
  eprint        = {2602.03445},
  archiveprefix = {arXiv},
  primaryclass  = {cs.AI},
  url           = {https://arxiv.org/abs/2602.03445}
}

@misc{lifelongrft,
  title         = {Towards Long-Lived Robots: Continual Learning VLA Models via Reinforcement Fine-Tuning},
  author        = {Yuan Liu and Haoran Li and Shuai Tian and Yuxing Qin and Yuhui Chen and Yupeng Zheng and Yongzhen Huang and Dongbin Zhao},
  year          = {2026},
  eprint        = {2602.10503},
  archiveprefix = {arXiv},
  primaryclass  = {cs.RO},
  url           = {https://arxiv.org/abs/2602.10503}
}


%% file: ref/robot_other.bib
@inproceedings{roboannotatorx,
  author    = {Kou, Longxin and Ni, Fei and Zheng, Yan and Han, Peilong and Liu, Jinyi and Cui, Haiqin and Liu, Rui and Hao, Jianye},
  title     = {RoboAnnotatorX: A Comprehensive and Universal Annotation Framework for Accurate Understanding of Long-horizon Robot Demonstration},
  booktitle = {Proceedings of the IEEE/CVF International Conference on Computer Vision (ICCV)},
  month     = {October},
  year      = {2025},
  pages     = {10353-10363}
}

@inproceedings{nils,
  title     = {Scaling Robot Policy Learning via Zero-Shot Labeling with Foundation Models},
  author    = {Nils Blank and Moritz Reuss and Marcel R{\"u}hle and {\"O}mer Erdin{\c{c}} Ya{\u{g}}murlu and Fabian Wenzel and Oier Mees and Rudolf Lioutikov},
  booktitle = {8th Annual Conference on Robot Learning},
  year      = {2024},
  url       = {https://openreview.net/forum?id=EdVNB2kHv1}
}

@inproceedings{droid,
  author    = {Alexander Khazatsky AND Karl Pertsch AND Suraj Nair AND Ashwin Balakrishna AND Sudeep Dasari AND Siddharth Karamcheti AND Soroush Nasiriany AND Mohan Kumar Srirama AND Lawrence Yunliang Chen AND Kirsty Ellis AND Peter David Fagan AND Joey Hejna AND Masha Itkina AND Marion Lepert AND Yecheng Jason Ma AND Patrick Tree Miller AND Jimmy Wu AND Suneel Belkhale AND Shivin Dass AND Huy Ha AND Arhan Jain AND Abraham Lee AND Youngwoon Lee AND Marius Memmel AND Sungjae Park AND Ilija Radosavovic AND Kaiyuan Wang AND Albert Zhan AND Kevin Black AND Cheng Chi AND Kyle Beltran Hatch AND Shan Lin AND Jingpei Lu AND Jean Mercat AND Abdul Rehman AND Pannag R Sanketi AND Archit Sharma AND Cody Simpson AND Quan Vuong AND Homer Rich Walke AND Blake Wulfe AND Ted Xiao AND Jonathan Heewon Yang AND Arefeh Yavary AND Tony Z. Zhao AND Christopher Agia AND Rohan Baijal AND Mateo Guaman Castro AND Daphne Chen AND Qiuyu Chen AND Trinity Chung AND Jaimyn Drake AND Ethan Paul Foster AND Jensen Gao AND David Antonio Herrera AND Minho Heo AND Kyle Hsu AND Jiaheng Hu AND Donovon Jackson AND Charlotte Le AND Yunshuang Li AND Roy Lin AND Zehan Ma AND Abhiram Maddukuri AND Suvir Mirchandani AND Daniel Morton AND Tony Nguyen AND Abigail O'Neill AND Rosario Scalise AND Derick Seale AND Victor Son AND Stephen Tian AND Emi Tran AND Andrew E. Wang AND Yilin Wu AND Annie Xie AND Jingyun Yang AND Patrick Yin AND Yunchu Zhang AND Osbert Bastani AND Glen Berseth AND Jeannette Bohg AND Ken Goldberg AND Abhinav Gupta AND Abhishek Gupta AND Dinesh Jayaraman AND Joseph J Lim AND Jitendra Malik AND Roberto Martín-Martín AND Subramanian Ramamoorthy AND Dorsa Sadigh AND Shuran Song AND Jiajun Wu AND Michael C. Yip AND Yuke Zhu AND Thomas Kollar AND Sergey Levine AND Chelsea Finn},
  title     = {{DROID: A Large-Scale In-The-Wild Robot Manipulation Dataset}},
  booktitle = {Proceedings of Robotics: Science and Systems},
  year      = {2024},
  address   = {Delft, Netherlands},
  month     = {July},
  doi       = {10.15607/RSS.2024.XX.120}
}


%% file: ref/tfcl.bib
@inproceedings{der,
  author    = {Buzzega, Pietro and Boschini, Matteo and Porrello, Angelo and Abati, Davide and CALDERARA, SIMONE},
  booktitle = {Advances in Neural Information Processing Systems},
  editor    = {H. Larochelle and M. Ranzato and R. Hadsell and M.F. Balcan and H. Lin},
  pages     = {15920--15930},
  publisher = {Curran Associates, Inc.},
  title     = {Dark Experience for General Continual Learning: a Strong, Simple Baseline},
  url       = {https://proceedings.neurips.cc/paper_files/paper/2020/file/b704ea2c39778f07c617f6b7ce480e9e-Paper.pdf},
  volume    = {33},
  year      = {2020}
}

@inproceedings{cn-dpm,
  title     = {A Neural Dirichlet Process Mixture Model for Task-Free Continual Learning},
  author    = {Soochan Lee and Junsoo Ha and Dongsu Zhang and Gunhee Kim},
  booktitle = {International Conference on Learning Representations},
  year      = {2020},
  url       = {https://openreview.net/forum?id=SJxSOJStPr}
}

@inproceedings{oddl,
  author    = {Ye, Fei and Bors, Adrian G.},
  booktitle = {Advances in Neural Information Processing Systems},
  doi       = {10.52202/068431-1720},
  editor    = {S. Koyejo and S. Mohamed and A. Agarwal and D. Belgrave and K. Cho and A. Oh},
  pages     = {23675--23688},
  publisher = {Curran Associates, Inc.},
  title     = {Task-Free Continual Learning via Online Discrepancy Distance Learning},
  url       = {https://proceedings.neurips.cc/paper_files/paper/2022/file/95c6ae3f3393786203a4b6dcb9df1036-Paper-Conference.pdf},
  volume    = {35},
  year      = {2022}
}

@inproceedings{tfcl,
  author    = {Aljundi, Rahaf and Kelchtermans, Klaas and Tuytelaars, Tinne},
  title     = {Task-Free Continual Learning},
  booktitle = {Proceedings of the IEEE/CVF Conference on Computer Vision and Pattern Recognition (CVPR)},
  month     = {June},
  year      = {2019}
}

@article{foovb,
  author  = {Zeno, Chen and Golan, Itay and Hoffer, Elad and Soudry, Daniel},
  title   = {Task-Agnostic Continual Learning Using Online Variational Bayes With Fixed-Point Updates},
  journal = {Neural Computation},
  volume  = {33},
  number  = {11},
  pages   = {3139--3177},
  year    = {2021},
  doi     = {10.1162/neco_a_01430},
  url     = {https://doi.org/10.1162/neco_a_01430}
}

@inproceedings{upgd,
  author    = {Elsayed, Mohamed and Mahmood, A. Rupam},
  title     = {Addressing Loss of Plasticity and Catastrophic Forgetting in Continual Learning},
  booktitle = {International Conference on Learning Representations},
  year      = {2024},
  url       = {https://openreview.net/forum?id=sKPzAXoylB}
}

@inproceedings{mir,
  author    = {Aljundi, Rahaf and Caccia, Lucas and Belilovsky, Eugene and Caccia, Massimo and Lin, Min and Charlin, Laurent and Tuytelaars, Tinne},
  title     = {Online Continual Learning with Maximally Interfered Retrieval},
  booktitle = {Advances in Neural Information Processing Systems},
  volume    = {32},
  year      = {2019},
  url       = {https://papers.neurips.cc/paper/9357-online-continual-learning-with-maximal-interfered-retrieval.pdf}
}


%% file: ref/vla.bib
@inproceedings{openvla,
  title     = {Open{VLA}: An Open-Source Vision-Language-Action Model},
  author    = {Moo Jin Kim and Karl Pertsch and Siddharth Karamcheti and Ted Xiao and Ashwin Balakrishna and Suraj Nair and Rafael Rafailov and Ethan P Foster and Pannag R Sanketi and Quan Vuong and Thomas Kollar and Benjamin Burchfiel and Russ Tedrake and Dorsa Sadigh and Sergey Levine and Percy Liang and Chelsea Finn},
  booktitle = {8th Annual Conference on Robot Learning},
  year      = {2024},
  url       = {https://openreview.net/forum?id=ZMnD6QZAE6}
}

@inproceedings{pi0,
  author    = {Kevin Black AND Noah Brown AND Danny Driess AND Adnan Esmail AND Michael Robert Equi AND Chelsea Finn AND Niccolo Fusai AND Lachy Groom AND Karol Hausman AND Brian Ichter AND Szymon Jakubczak AND Tim Jones AND Liyiming Ke AND Sergey Levine AND Adrian Li-Bell AND Mohith Mothukuri AND Suraj Nair AND Karl Pertsch AND Lucy Xiaoyang Shi AND Laura Smith AND James Tanner AND Quan Vuong AND Anna Walling AND Haohuan Wang AND Ury Zhilinsky},
  title     = {$\pi_0$: A Vision-Language-Action Flow Model for General Robot Control},
  booktitle = {Proceedings of Robotics: Science and Systems},
  year      = {2025},
  address   = {LosAngeles, CA, USA},
  month     = {June},
  doi       = {10.15607/RSS.2025.XXI.010}
}

@misc{groot,
  title         = {GR00T N1: An Open Foundation Model for Generalist Humanoid Robots},
  author        = {NVIDIA and : and Johan Bjorck and Fernando Castañeda and Nikita Cherniadev and Xingye Da and Runyu Ding and Linxi "Jim" Fan and Yu Fang and Dieter Fox and Fengyuan Hu and Spencer Huang and Joel Jang and Zhenyu Jiang and Jan Kautz and Kaushil Kundalia and Lawrence Lao and Zhiqi Li and Zongyu Lin and Kevin Lin and Guilin Liu and Edith Llontop and Loic Magne and Ajay Mandlekar and Avnish Narayan and Soroush Nasiriany and Scott Reed and You Liang Tan and Guanzhi Wang and Zu Wang and Jing Wang and Qi Wang and Jiannan Xiang and Yuqi Xie and Yinzhen Xu and Zhenjia Xu and Seonghyeon Ye and Zhiding Yu and Ao Zhang and Hao Zhang and Yizhou Zhao and Ruijie Zheng and Yuke Zhu},
  year          = {2025},
  eprint        = {2503.14734},
  archiveprefix = {arXiv},
  primaryclass  = {cs.RO},
  url           = {https://arxiv.org/abs/2503.14734}
}

@misc{smolvla,
  title         = {SmolVLA: A Vision-Language-Action Model for Affordable and Efficient Robotics},
  author        = {Mustafa Shukor and Dana Aubakirova and Francesco Capuano and Pepijn Kooijmans and Steven Palma and Adil Zouitine and Michel Aractingi and Caroline Pascal and Martino Russi and Andres Marafioti and Simon Alibert and Matthieu Cord and Thomas Wolf and Remi Cadene},
  year          = {2025},
  eprint        = {2506.01844},
  archiveprefix = {arXiv},
  primaryclass  = {cs.LG},
  url           = {https://arxiv.org/abs/2506.01844}
}
